\documentclass{article} %
\usepackage{iclr2027_conference,times}
\usepackage{amsthm}
\usepackage{amsmath}
\usepackage{amssymb}
\usepackage{verbatim}
\usepackage{graphicx}
\usepackage{caption}
\usepackage{adjustbox}
\usepackage{booktabs}
\usepackage{multirow}
\usepackage{wrapfig}
\usepackage{subcaption}
\usepackage{pifont}
\usepackage{booktabs}
\usepackage{tabularx}
\usepackage{threeparttable}
\usepackage{bbm}
\usepackage{xspace}
\usepackage{etoc}
\usepackage{arydshln}
\newcolumntype{Y}{>{\centering\arraybackslash}X}

\usepackage{amsmath,amsfonts,bm}

\def\eqref#1{equation~\ref{#1}}

\def\1{\bm{1}}

\DeclareMathAlphabet{\mathsfit}{\encodingdefault}{\sfdefault}{m}{sl}
\SetMathAlphabet{\mathsfit}{bold}{\encodingdefault}{\sfdefault}{bx}{n}

\usepackage{fontawesome5}
\usepackage[most]{tcolorbox}
\usepackage{hyperref} %

\newcommand{\websiteurl}{https://simple-robotics.github.io/publications/kerl/} 
\newcommand{\codeurl}{https://github.com/Simple-Robotics/kerl}      
\definecolor{linkbtnbg}{HTML}{F7F7F7}
\definecolor{linkbtnfg}{HTML}{8A8A8A}
\definecolor{kerlcolor}{HTML}{045A8D} %

\makeatletter
\newcommand{\linkbutton}[3]{{%
  \hypersetup{pdfborder={0 0 0}}%
  \def\Hy@colorlink##1{\begingroup}%
  \def\Hy@endcolorlink{\endgroup}%
  \def\@urlcolor{}%
  \href{#1}{\tcbox[on line, enhanced, frame hidden, boxrule=0pt, arc=3pt,
    colback=linkbtnbg, boxsep=0pt, left=6pt, right=6pt, top=3pt, bottom=3pt]%
    {\color{linkbtnfg}\small\strut\raisebox{-0.15ex}{#2}\hspace{0.5em}%
     {\fontencoding{T1}\fontfamily{DejaVuSansMono-TLF}\fontsize{8}{9}\selectfont#3}}}}}
\makeatother

\makeatletter
\newcommand{\paperlinks}{%
  \@ifundefined{ificlrfinal}{\paperlinks@show}{%
    \csname ificlrfinal\endcsname\paperlinks@show\fi}}
\newcommand{\paperlinks@show}{%
  {\vspace{-1.8em}\centering
   \linkbutton{\websiteurl}{\faGlobe}{Website}\hspace{0.4em}%
   \linkbutton{\codeurl}{\faGithub}{Code}\par\vspace{0.2em}}}

\newcommand{\codeavailable}{%
  \@ifundefined{ificlrfinal}{\codeavailable@show}{%
    \csname ificlrfinal\endcsname\codeavailable@show\fi}}
\newcommand{\codeavailable@show}{%
  Code \href{\codeurl}{\textcolor{kerlcolor}{here}}.}
\makeatother

\usepackage{tikz}
\usetikzlibrary{arrows}
\usetikzlibrary{matrix}
\usetikzlibrary{fit}
\usetikzlibrary{trees}
\usetikzlibrary{backgrounds}
\usetikzlibrary{patterns}
\usetikzlibrary{spy, calc}
\usetikzlibrary{positioning}
\usetikzlibrary{decorations.pathreplacing}
\usetikzlibrary{arrows.meta, positioning}
\usetikzlibrary{shapes.misc}
\usetikzlibrary{patterns, patterns.meta}

\usepackage{hyperref}
\usepackage{url}

\newcounter{plotnum}

\newtheorem{theorem}{Theorem}[section]
\newtheorem{proposition}{Proposition}[section]
\theoremstyle{definition}
\newcommand{\sgn}{\operatorname{sign}}

\newcommand{\kerl}{\textsc{Kerl}\xspace}
\newcommand*{\rhopig}[1]{$\rho^\pi(#1 \!\mid \! s,a)$\xspace}
\newcommand*{\rhopi}{\rhopig{\cdot}}
\newcommand*{\mupi}{$\mu^\pi(s,a)$\xspace}
\newcommand*{\calt}{\ensuremath{\mathcal{T}}}

\newcommand*{\z}{$\mathbf{z}$\xspace}
\newcommand*{\sincos}{sine--cosine\xspace}

\newcommand{\est}[1]{$\sim$#1}

\newcommand{\nr}{--}

\usepackage[linesnumbered,ruled,vlined]{algorithm2e}

\title{What goals are ahead?\\ Kerl: Kernel Mean Embedding to scale RL \vspace{-0.4cm}}

\iclrfinalcopy

\author{\begin{minipage}[t]{\dimexpr\textwidth-2\tabcolsep}\normalfont
\textbf{Franki Nguimatsia Tiofack}\hfill\textbf{Theotime Le Hellard}\hfill\textbf{Fabian Schramm}\hfill\textbf{Justin Carpentier}\\[5pt]
Inria \& DI-ENS, PSL Research University, Paris, France\\
Correspondence to: \texttt{franki.nguimatsia-tiofack@inria.fr}
\end{minipage}}

\begin{document}
\etocdepthtag.toc{mtchapter}

\maketitle
\paperlinks

\begin{abstract}
Goal-conditioned reinforcement learning commonly uses hindsight relabeling to connect state-action pairs in a replay buffer with goals reached later in the same trajectory.
By mixing experience from different commanded goals, this implicitly samples from a distribution over goals that is rarely made explicit.
We formalize it as the \emph{posterior-averaged goal occupancy measure} and introduce \kerl, an actor-critic method grounded in its kernel mean embedding.
\kerl approximates this embedding in finite dimensions by regressing the critic onto random Fourier features of the relabeled goals. These approximations converge uniformly to their true counterparts and preserve the ranking of actions with high probability.
Being explicit, the \kerl embedding can be decoded into the goals the critic expects to follow a \emph{single} state--action pair, showing that deeper networks encode goals farther ahead, along the structure of the environment.
This longer-range foresight yields up to $100\times$ gains over shallow \kerl and unlocks new behaviors in deeper \kerl agents.
\kerl outperforms scaled baselines on 7 of the 10 hardest JaxGCRL tasks and, unlike all baselines, successfully navigates \texttt{humanoid-hardest-maze}, where it keeps scaling with compute. \codeavailable

\end{abstract}

\newlength{\teasercornersize}
\setlength{\teasercornersize}{0.02cm}
\newsavebox{\teaserimgbox}

\newcommand{\teaserimgtext}[3]{%
    \begin{tikzpicture}
        \node[
            inner sep=0pt,
            outer sep=0pt,
            minimum width=#2,
            minimum height=#3,
            draw=black!30,
            line width=0.02cm,
            rounded corners=5*\teasercornersize,
            path picture={%
                \node at (path picture bounding box.center)
                    {\includegraphics[width=#2, height=#3, keepaspectratio=false]{#1}};%
            }
        ] (box) at (0,0) {};
    \end{tikzpicture}%
}

\newcommand*{\teaserimg}[1]{
    \sbox{\teaserimgbox}{\includegraphics[height=\teaserheight]{#1}}
    \begin{tikzpicture}
        \node[inner sep=0pt, outer sep=0pt,
            minimum width=\wd\teaserimgbox,
            minimum height=\dimexpr\ht\teaserimgbox+\dp\teaserimgbox\relax,
            rounded corners=5*\teasercornersize,
            draw=black!30, line width=\teasercornersize,
            path picture={%
                    \node at (path picture bounding box.center) {\usebox{\teaserimgbox}};%
                }] (image) at (0,0) {};
    \end{tikzpicture}
}
\vspace{-0.4cm}

\definecolor{embadge}{RGB}{239,233,218}\definecolor{embadgeline}{RGB}{201,193,174}
\newcommand{\emcap}[3]{\begin{tikzpicture}
  \node[inner sep=0pt,outer sep=0pt,minimum width=1.3171in,minimum height=0.8165in,draw=black!30,line width=0.02cm,
    rounded corners=0.1cm,path picture={\node at (path picture bounding box.center)
    {\includegraphics[width=1.3171in,height=0.8165in]{#1}};}] (box) at (0,0) {};
  \node[anchor=north east,inner sep=1.2pt,fill=embadge,draw=embadgeline,line width=0.3pt,rounded corners=0.04cm,
    font=\sffamily\bfseries\fontsize{6}{7}\selectfont] (b) at ([shift={(-0.035in,-0.035in)}]box.north east) {#2};
  \node[anchor=north east,inner sep=0.8pt,align=right,font=\sffamily\itshape\fontsize{5.5}{6.2}\selectfont]
    at (b.south east) {#3};
\end{tikzpicture}}
\begin{figure}[h!]
  \centering
  \setlength{\tabcolsep}{0pt}%
  \begin{tabular}{@{}c@{\hspace{0.04in}}c@{\hspace{0.12in}}c@{\hspace{0.04in}}c@{}}
    \emcap{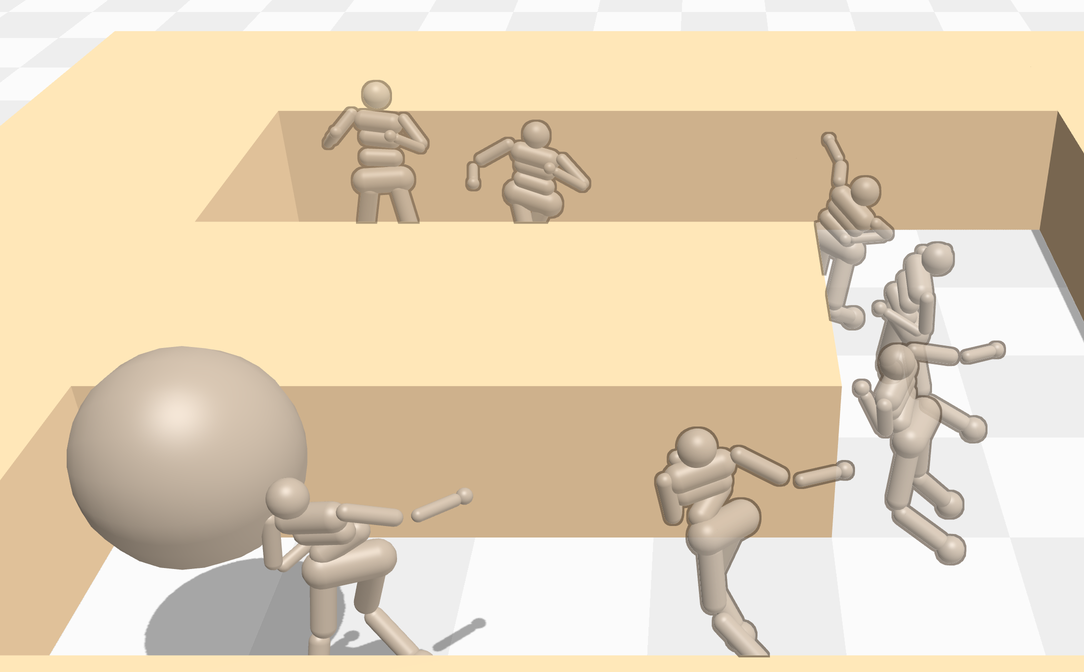}{Depth 16}{} &
    \emcap{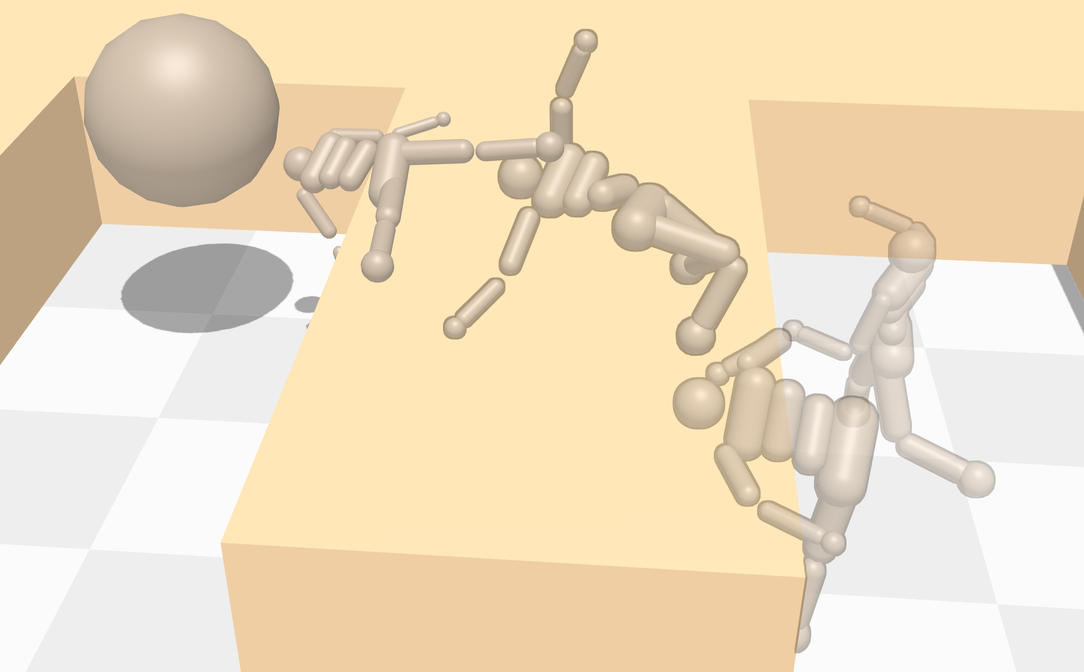}{Depth 64}{} &
    \emcap{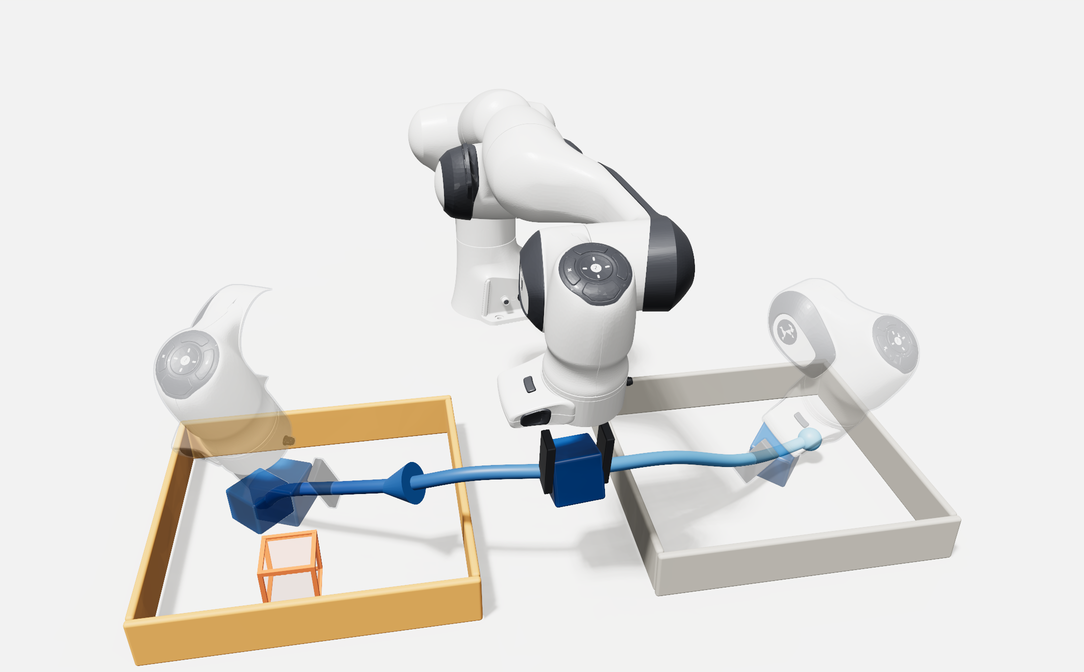}{Depth 64}{grasp, carry,\\release} &
    \emcap{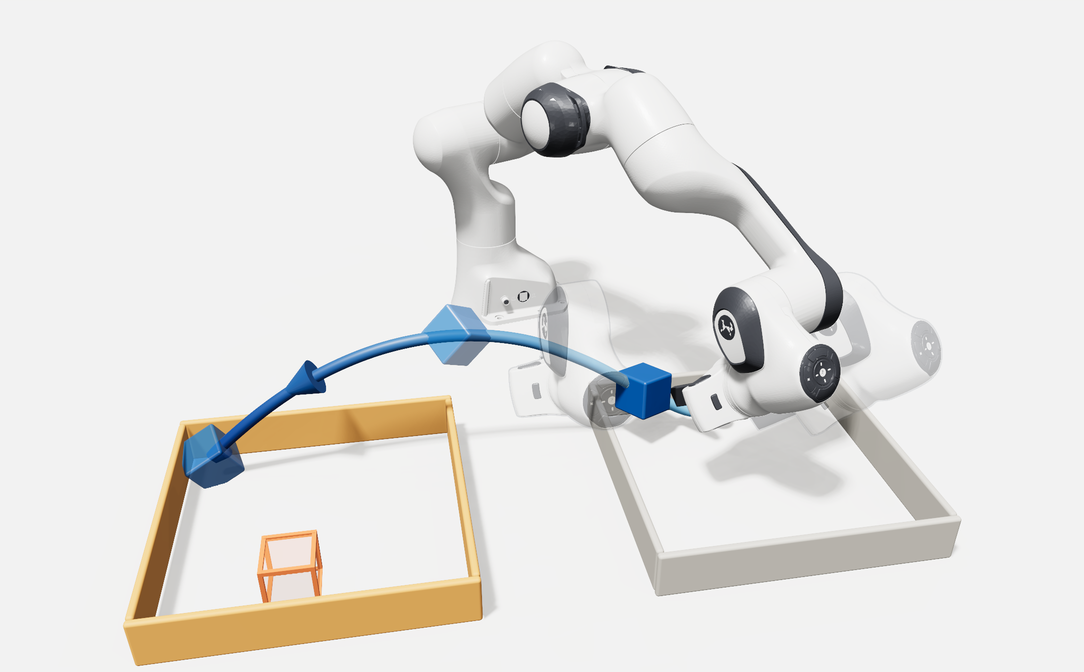}{Depth 64}{bat}
  \end{tabular}
 \vspace{-10pt}
  \caption{\textbf{New behaviors emerge as \kerl{} networks get deeper.} \emph{Left:} the humanoid walks around the wall at depth~16, but along its top at depth~64, in a three-point gait like a \textit{Fosbury flop}. \emph{Right:} two depth-64 runs solve Binpick differently: one carries the cube over the walls, the other bats it in.}
  \label{fig:emergent_teaser}
\end{figure}

\vspace{-1.1em}

\section{Introduction}
\vspace{-0.2cm}
\label{sec:introduction}
Goal-Conditioned Reinforcement Learning (GCRL) specifies tasks by goals to reach rather than by task-specific reward functions. 
This opens a path toward general-purpose agents that master many tasks with less reward engineering, as recently pursued in pretraining or fine-tuning Vision-Language-Action models~\citep{intelligence2025pi,zhang2026prts}. 
The challenge here is that the agent receives no feedback until it reaches the goal, possibly after a long horizon.
Early approaches adapted RL recipes, borrowing from imitation learning~\citep{ghosh2019learning}, hierarchical RL~\citep{nachum2018data}, planning- or model-based methods~\citep{mendonca2021discovering}. 
A common component is \emph{hindsight relabeling}~\citep[HER]{andrychowicz2017hindsight}, which extracts supervision even from unsuccessful attempts by treating goals actually achieved as alternative objectives.

Recent methods use this supervision to learn directly from goals observed later in a trajectory.
Contrastive RL (CRL)~\citep{eysenbach2022contrastive} learns representations of state-action pairs and goals whose inner product serves as a critic, using a contrastive objective to associate each pair with its future goals.
Survival-based methods~\citep{tiofack2026svl} instead estimate goal-conditioned values from the distribution of reaching times.
Both approaches have shown promising gains from increasing network depth~\citep{wang20261000,nguimatsia2026survival}.
Despite their different objectives, both learn to associate state-action pairs with goals observed later along the same trajectories.
Because these trajectories are collected under different commanded goals, the resulting conditional distribution of future goals mixes the occupancies induced by those commands.
This distribution, which underlies hindsight relabeling, is rarely made explicit.

Our first contribution (see Sec.~\ref{sec:GCRL}) is to precisely characterize it as the \textbf{posterior-averaged goal occupancy measure}.
It averages the goal occupancies induced by the policy under different commanded goals, weighting each command by its posterior probability given the observed state-action pair.
The measure thus describes which goals are expected to follow that pair after averaging over possible commands.
To characterize the structure of this distribution, we illustrate on toy examples and use it to motivate evaluating actions by measuring, in the RKHS, how far the posterior-averaged goal occupancy measure is from a point mass at the desired goal.

Our second contribution (see Secs.~\ref{sec:kerl} and~\ref{sec:properties}) is to represent each state-action pair by the kernel mean embedding of the posterior-averaged goal occupancy measure the pair induces.
For a \emph{characteristic} kernel, this embedding uniquely determines the corresponding distribution~\citep{muandet2017kernel}.
This leads to \textbf{\kerl}\,(a contraction of Kernel and RL), a representation learning approach that approximates the infinite-dimensional feature map with fixed random Fourier features~\citep{rahimi2007random} and learns the mean embedding by least-squares regression.
We provide a theoretical analysis of these approximations in Sec.~\ref{subsec:bounds} and Apps.~\ref{misranking_cosine_bias}.
We also show that the random-feature embedding supports a reconstruction of the measure of interest that converges uniformly (Prop.~\ref{prop:recovering_rho}).
Applied to the learned representation over a discretized goal space, this reconstruction illustrates which goals the critic expects to follow a single state-action pair (Figs.~\ref{fig:teaser}, ~\ref{fig:what_does_kerl_learn_ant} and App.~\ref{app:subsec:reconstructions}).

As in ~\cite{eysenbach2022contrastive} and prior work on successor states~\citep{blier2021learning}, the actor is trained to select actions by comparing the critic's state-action representation with the representation of the desired goal.
We derive two formulations of the actor objective, based on similarity or distance between these representations.
Implementing \kerl requires only minor changes to CRL: the fixed goal features replace its learned goal encoder, and a squared regression loss replaces its contrastive objective.
Using one critic network instead of two cuts the cost per gradient step by a factor of 1.5.

Finally, our third contribution (see Sec.~\ref{sec:experiments}) is an empirical study across the JaxGCRL suite.
We show that \kerl scales with depth, as established by \citet{wang20261000}, and provide a comprehensive ablation study to support these findings.
Overall, \kerl outperforms scaled CRL and scaled SRL on 7 out of the 10 hardest JaxGCRL tasks, with large margins on the humanoid tasks (Fig.~\ref{fig:hardest-tasks} and~\ref{fig:all_perf_curves}).
While long-horizon control of a high-dimensional body has been a standing failure case for GCRL, \kerl makes substantial progress. 
For instance, on \texttt{humanoid-U-maze}, \kerl reaches a \emph{time-at-goal} of 516, more than triple the 159 reported by \citet{wang20261000} as headline evidence that CRL scales. 
On \texttt{humanoid-hardest-maze}, which no prior work reports, scaled CRL and SRL both score only 2, while \kerl reaches 340, and over 450 with longer training at depths 128 and 256.
Deep \kerl policies exhibit striking emergent behaviors, such as flinging objects, batting them into corners, climbing over walls (Figs.~\ref{fig:emergent_behaviours}, \ref{fig:app:behavior:huma}, \ref{fig:app:behavior:huma-big} and \ref{fig:app:behavior:arm}), or stitching (App.~\ref{app:subsec:stitching}).
As \textsc{Kerl} connects several lines of work, from contrastive and successor-based representations to kernel methods in RL, we provide an extended discussion of related work in App.~\ref{sec:app:related}.

\vspace{-0.2cm}

\newlength{\teaserheight}\setlength{\teaserheight}{2.0cm}
\newsavebox{\teaserrowbox}
\newlength{\teaserleftw}\newlength{\teaserfixw}\newlength{\teaserslope}

\begin{figure}[t]
\setlength{\teaserheight}{\dimexpr 1.32in-\teasercornersize\relax}%
\noindent
\begin{minipage}[t]{2.2914in}\vspace{0pt}
  \vspace{0.10in}%
  \teaserimg{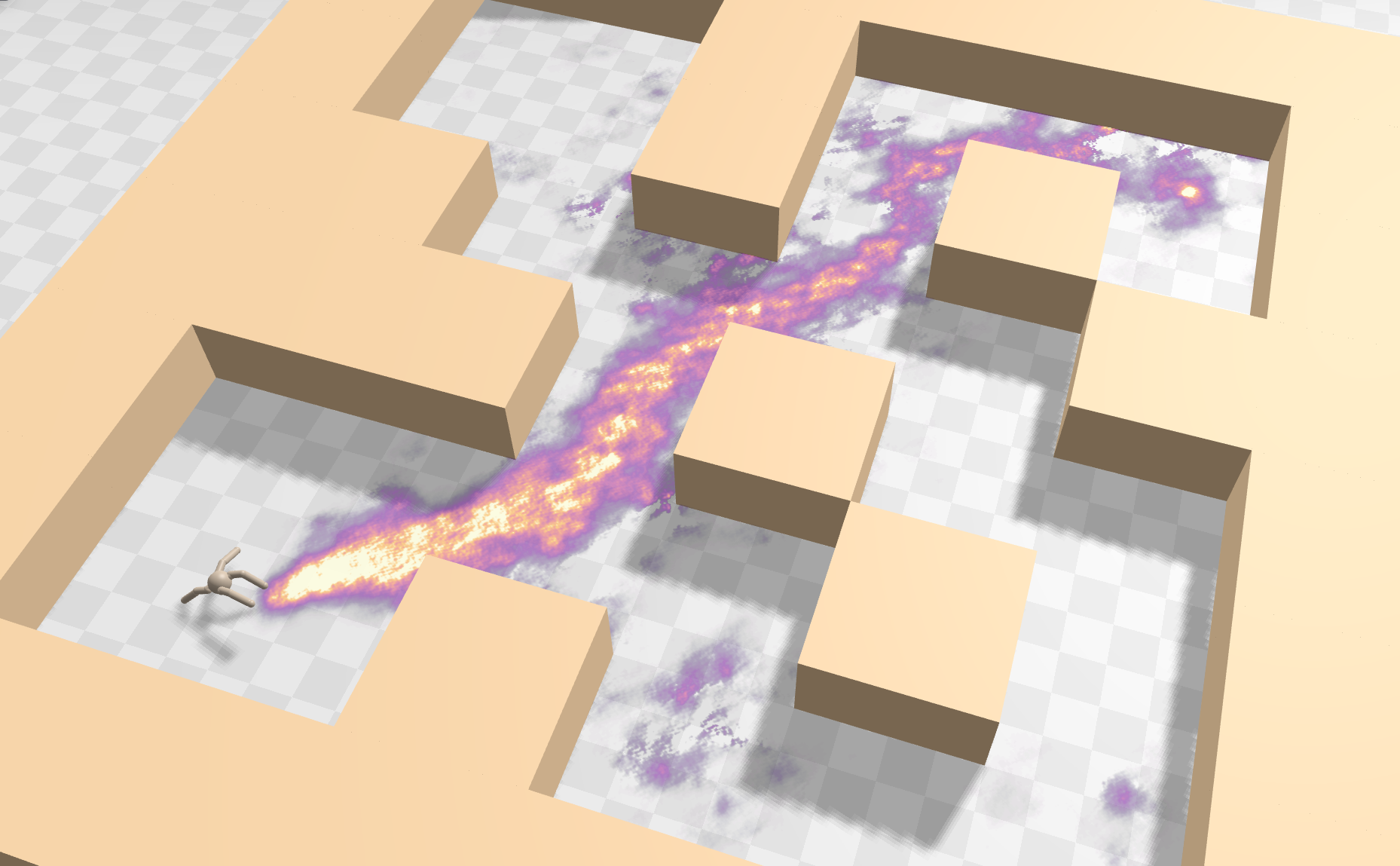}\unskip\par
  \vspace{-6pt}
  \captionof{figure}[Posterior-averaged goal occupancy from \kerl{}'s representation.]{\small\raggedright\hyphenpenalty=10000 \textbf{What goals are ahead?} Poste- rior-averaged goal occupancy $\rho^\pi(\cdot \mid s,a)$ from \kerl{}'s representation $\mu^\pi(s,a)$.}
  \label{fig:teaser}
\end{minipage}\hfill
\begin{minipage}[t]{3.08in}\vspace{0pt}
  \includegraphics[height=1.42in]{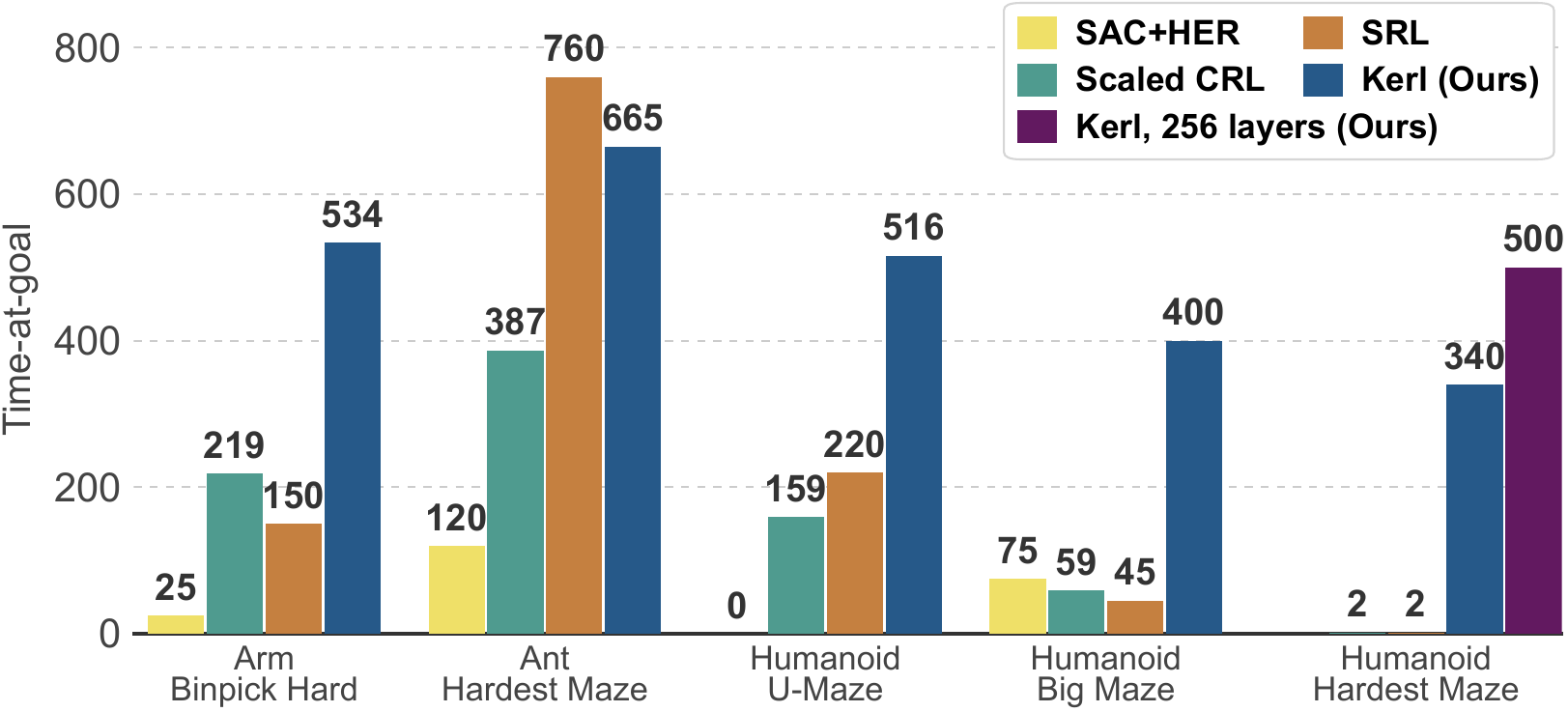}\par
  \vspace{-6pt}
  \captionof{figure}[\kerl{} on the hardest JaxGCRL tasks.]{\small\raggedright\hyphenpenalty=10000 \textbf{\kerl{} leads on the hardest JaxGCRL tasks.} Time-at-goal against SAC+HER, scaled CRL and SRL, see Fig.~\ref{fig:all_perf_curves_hardest_tasks} for the  learning curves (over 5 seeds), and Fig.~\ref{fig:hardest_maze_long_run}.}
  \label{fig:hardest-tasks}
\end{minipage}
\vspace{-0.6cm}
\end{figure}

\vspace{-0.2cm}
\section{Posterior-Averaged Goal Occupancy Measure}
\vspace{-0.2cm}
\label{sec:GCRL}
\vspace{-0.1cm}
This section introduces the posterior-averaged goal occupancy measure, the central quantity \kerl targets, in four steps.
We first review the value function of a policy conditioned on a commanded goal, then introduce the goal occupancy measure describing which goals that policy visits.
Next, we define the posterior distribution over commanded goals given an observed state--action pair.
Finally, we average the goal occupancy measures under this posterior to obtain our distribution of interest.
To illustrate the distinctions between these concepts, we accompany the definitions with a running example in Fig.~\ref{fig:illustration-gcrl}.
App.~\ref{sec:app:tabular} additionally provides a tabular example with analytically computed values (Figs.~\ref{fig:illustration-tabular} and~\ref{fig:illustration-tabular-stochastic}).
Figs.~\ref{fig:teaser}, \ref{fig:what_does_kerl_learn_ant}, \ref{fig:what_does_kerl_learn_appendix}, \ref{fig:what_does_kerl_learn_ant_u_maze_huma}, and \ref{fig:what_does_kerl_learn_huma_zoom} approximately illustrate \kerl's posterior-averaged goal occupancy measures, reconstructed from its learned embedding (see Sec.~\ref{sec:interpret}). 

\textbf{Problem setting.}
We consider the problem of GCRL~\citep{schaul2015universal}, defined by a reward-free goal-conditioned Markov Decision Process (MDP)
\mbox{$(\mathcal{S}, \mathcal{A}, \mathcal{G}, \mathcal{P}, \gamma)$}
with state space $\mathcal{S}$, action space $\mathcal{A}$, goal space $\mathcal{G}$, transition dynamics
\mbox{$\mathcal{P}: \mathcal{S}\times\mathcal{A}\to M_+^1(\mathcal{S})$},
and discount factor \mbox{$\gamma\in(0,1)$},~$M_+^1(\mathcal{X})$ denote the space of probability measures on $\mathcal{X}$.
Following prior works~\citep{huang2019mapping,zhang2021world}, we consider the setting where goals are defined from states using a state-to-goal mapping
$\varphi:\mathcal{S}\to\mathcal{G}$.
Desired goals are sampled from $p_g\in M_+^1(\mathcal{G})$ and initial states drawn from $p_0 \in M_+^1(\mathcal{S})$.
The objective is to train a goal-conditioned policy $\pi: \mathcal S \times \mathcal G \to M_+^1(\mathcal{A})$ such that $\pi(\cdot\mid\cdot,g)$ drives the system toward states satisfying $\varphi(s)=g$.
Throughout, $g^c$ denotes the goal commanded to the policy when a trajectory is collected, $g^+$ a goal achieved later along that trajectory, and $g$ the goal at which a critic is evaluated.
In the illustrations, $g^*$ is one fixed commanded goal.
Distinguishing $g^c$ from $g^+$ is what hindsight relabeling exploits, and what this section formalizes.

\newcommand*{\figcolsize}{0.16\textwidth}
\newcommand*{\subfigsize}{0.94\columnwidth}
\newcommand*{\subfigvspace}{2.2em}
\newcommand*{\subfighspace}{0.02\textwidth}
\newcommand*{\subfigv}{-0.1em}
\newcommand*{\maybeline}[1]{#1}
\newcommand*{\maybebold}[1]{\underline{\bm{#1}}}

\newcommand*{\pidag}{{\pi^{\!\dag}}}
\newcommand*{\piperp}{{\pi^{\!\!\:\perp}}}

\newlength{\cornersize}
\setlength{\cornersize}{0.04cm}
\newsavebox{\rimgbox}
\newcommand*{\insertplot}[7]{
    \centering
    \refstepcounter{plotnum}
    \label{#6}
    \sbox{\rimgbox}{\includegraphics[width=#1]{#2}}
    \begin{tikzpicture}[spy using outlines={circle,magnification=5.5,size=0.65cm,connect spies,spy connection path={\draw[line width=1pt, overlay] (tikzspyonnode) -- (tikzspyinnode);}}]
        \node[inner sep=0pt, outer sep=0pt,
            minimum width=\wd\rimgbox,
            minimum height=\dimexpr\ht\rimgbox+\dp\rimgbox\relax,
            rounded corners=5*\cornersize,
            line width=\cornersize,
            path picture={%
                    \node at (path picture bounding box.center) {\usebox{\rimgbox}};%
                }] (image) at (0,0) {};

        \ifthenelse{\equal{#7}{true}}{%
            \draw[rounded corners=5*\cornersize, line width=\cornersize,
                yellow!40!red!90!black!90]
            (image.south west) rectangle (image.north east);
        }{
            \draw[rounded corners=5*\cornersize, line width=\cornersize,
                black!70]
            (image.south west) rectangle (image.north east);
        }%

        \node[circle, draw=black!70, line width=0.6pt, fill=gray!10,
            inner sep=0pt, minimum size=0.35cm,
            font=\fontsize{8.5}{8.5}\selectfont,
            anchor=center]
        at ($(image.north west)+(0.23cm,-0.23cm)$) {#5};

        \ifthenelse{\equal{#3}{true}}{%
            \coordinate (zoomcenter) at ($(image.north east)+(-0.2cm,0.22cm)$);
            \spy [black,
                every spy on node/.style={draw=black, line width=0.8pt},
                every spy in node/.style={draw=black, line width=1.0pt, overlay}]
            on ($(image.south west)!0.785!(image.north east)$)
            in node at (zoomcenter);
            \node[anchor=east, overlay, xshift=-0.28cm, font=\fontsize{6.0}{7.0}\selectfont, scale=0.77] at (zoomcenter) {#4};
        }{}%
    \end{tikzpicture}%
    \vspace{\subfigv}
}

\begin{figure}[t]
    \begin{center}%
        \hspace*{-0.01\textwidth}%
        \begin{adjustbox}{max width=1.02\linewidth}
            \begin{minipage}[c]{\figcolsize}
                \begin{subfigure}[b]{\textwidth}
                    \insertplot{\subfigsize}{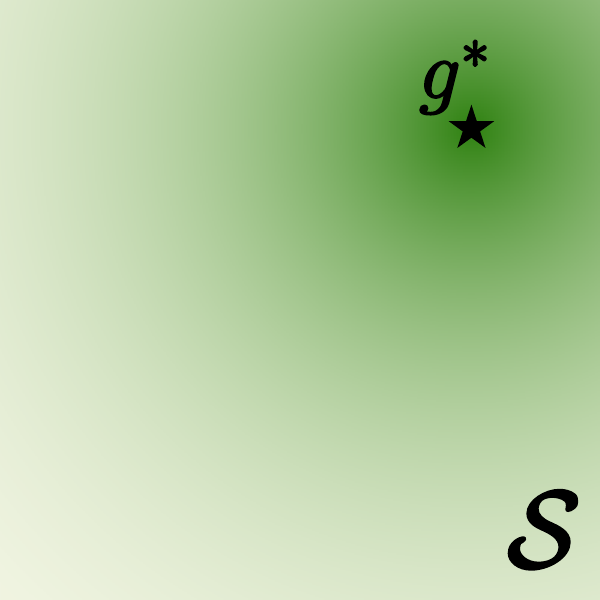}{false}{}{$1$}{illus:v}{false}%
                    {\tiny $\maybebold{s} \mapsto V^{\pidag(\cdot \mid \cdot , \maybeline{g^*})}_{\maybeline{g^*}}(\maybebold{s})$}%
                \end{subfigure}%
            \end{minipage}%
            \hspace{\subfighspace}%
            \begin{minipage}[c]{\figcolsize}%
                \begin{subfigure}[b]{\textwidth}
                    \insertplot{\subfigsize}{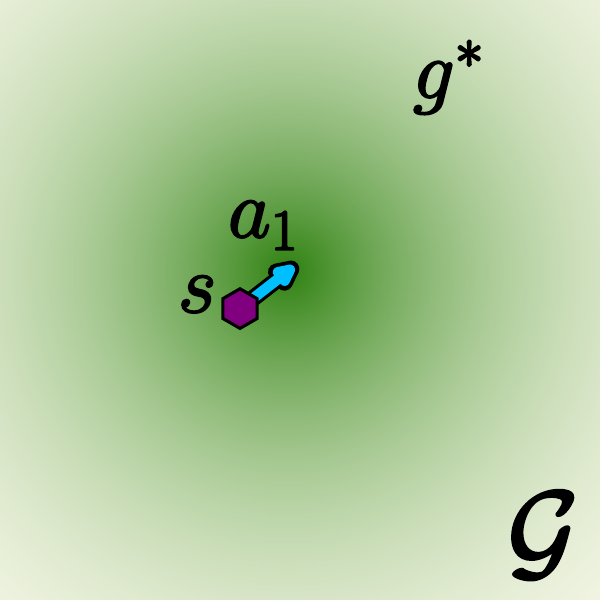}{true}{$Q^{\pidag\!(\cdot \mid \cdot , \maybeline{g^*}\!)}_{\maybeline{g^*}}(\maybeline{s},\maybeline{a_1})\!=$}{$2$}{illus:q1}{false}%
                    \hspace*{-0.5em}{\tiny \mbox{$\maybebold{g} \mapsto\! Q^{\pidag\!(\cdot \mid \cdot , \maybebold{g}\!)}_{\maybebold{g}}(\maybeline{s},\maybeline{a_1}\!)$}}
                \end{subfigure}\\[\subfigvspace]%
                \begin{subfigure}[b]{\textwidth}
                    \insertplot{\subfigsize}{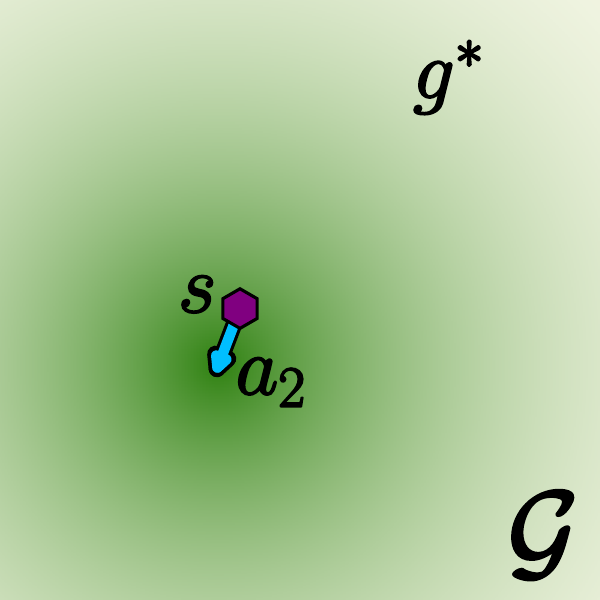}{true}{$Q^{\pidag\!(\cdot \mid \cdot , \maybeline{g^*}\!)}_{\maybeline{g^*}}(\maybeline{s},\maybeline{a_2})\!=$}{$3$}{illus:q2}{false}%
                    \hspace*{-0.5em}{\tiny \mbox{$\maybebold{g} \mapsto\! Q^{\pidag\!(\cdot \mid \cdot , \maybebold{g}\!)}_{\maybebold{g}}(\maybeline{s},\maybeline{a_2}\!)$}}
                \end{subfigure}
            \end{minipage}%
            \hspace{\subfighspace}%
            \begin{minipage}[c]{\figcolsize}%
                \begin{subfigure}[b]{\textwidth}
                    \insertplot{\subfigsize}{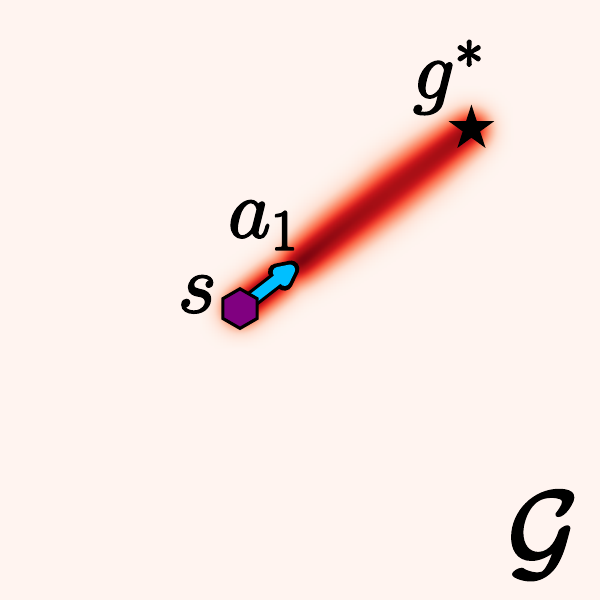}{false}{}{$4$}{illus:occupancy1}{false}%
                    \hspace*{0.1em}{\tiny \mbox{$\rho^{\pidag\!(\cdot \mid \cdot, g^*\!)}(\maybebold{g^+} \!\mid\! \maybeline{s},\maybeline{a_1}\!)$}}
                \end{subfigure}\\[\subfigvspace]%
                \begin{subfigure}[b]{\textwidth}
                    \insertplot{\subfigsize}{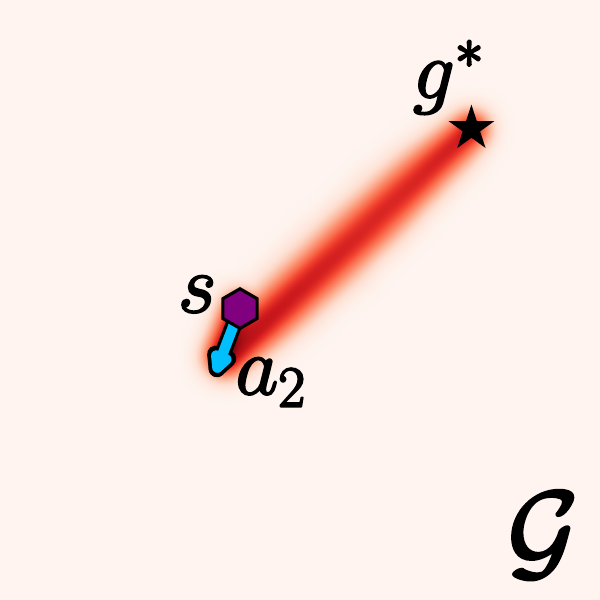}{false}{}{$5$}{illus:occupancy2}{false}%
                    \hspace*{0.1em}{\tiny \mbox{$\rho^{\pidag\!(\cdot \mid \cdot, g^*\!)}(\maybebold{g^+} \!\mid\! \maybeline{s},\maybeline{a_2}\!)$}}
                \end{subfigure}
            \end{minipage}%
            \hspace{\subfighspace}%
            \begin{minipage}[c]{\figcolsize}%
                \begin{subfigure}[b]{\textwidth}
                    \insertplot{\subfigsize}{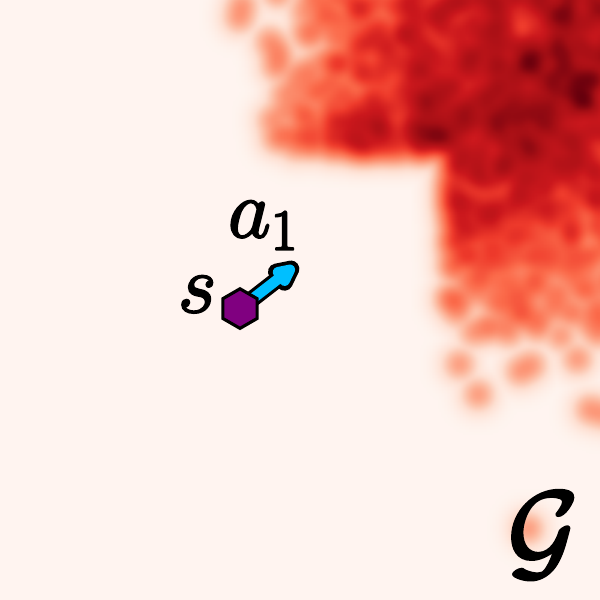}{false}{}{$6$}{illus:gc1}{false}%
                    {\tiny $p^{\pidag}(\maybebold{g^c} \mid \maybeline{s},\maybeline{a_1})$}
                \end{subfigure}\\[\subfigvspace]%
                \begin{subfigure}[b]{\textwidth}
                    \insertplot{\subfigsize}{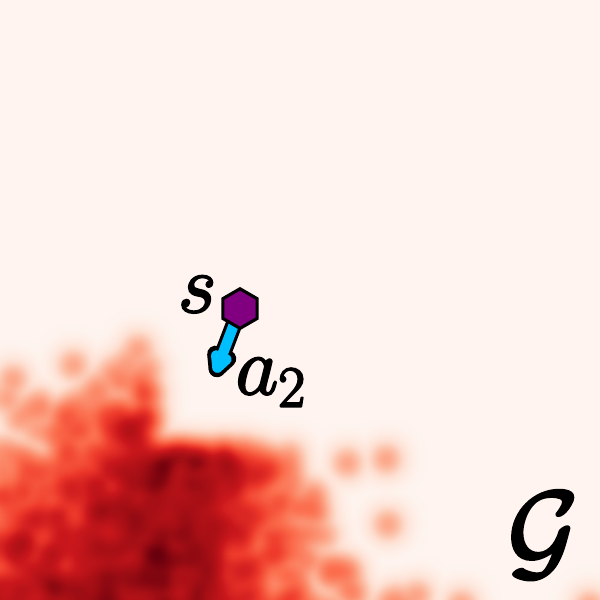}{false}{}{$7$}{illus:gc2}{false}%
                    {\tiny $p^{\pidag}(\maybebold{g^c} \mid \maybeline{s},\maybeline{a_2})$}
                \end{subfigure}
            \end{minipage}%
            \hspace{\subfighspace}%
            \begin{minipage}[c]{\figcolsize}%
                \begin{subfigure}[b]{\textwidth}
                    \insertplot{\subfigsize}{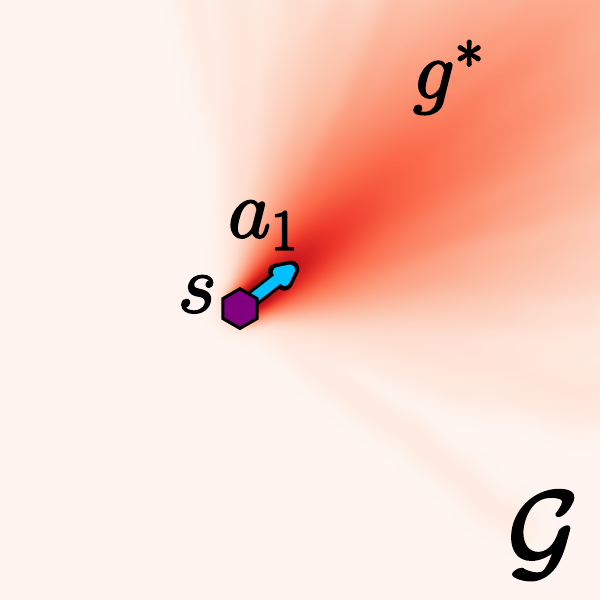}{true}{$\rho^\pidag(\maybeline{g^*} \mid \maybeline{s},\maybeline{a_1})\!=$}{$8$}{illus:posterior1}{true}%
                    {\tiny $\rho^{\pidag}(\maybebold{g^+}  \mid \maybeline{s},\maybeline{a_1})$}
                \end{subfigure}\\[\subfigvspace]
                \begin{subfigure}[b]{\textwidth}
                    \insertplot{\subfigsize}{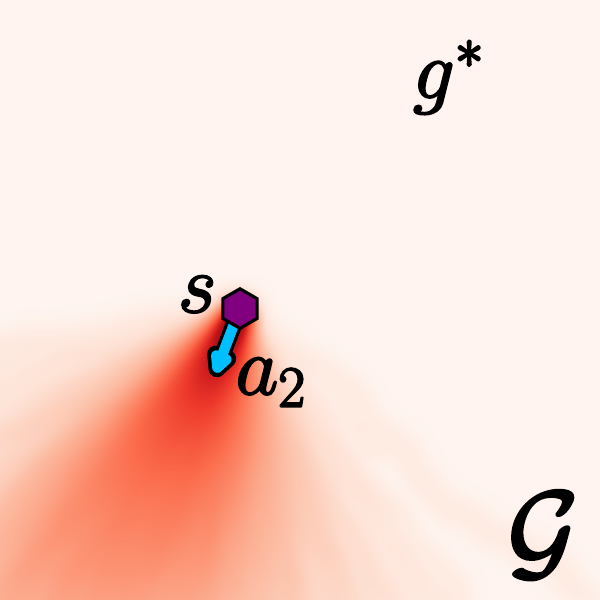}{true}{$\rho^\pidag(\maybeline{g^*} \mid \maybeline{s},\maybeline{a_2})\!=$}{$9$}{illus:posterior2}{true}%
                    {\tiny $\rho^{\pidag}(\maybebold{g^+}  \mid \maybeline{s},\maybeline{a_2})$}
                \end{subfigure}
            \end{minipage}%
            \hspace{\subfighspace}%
            \begin{minipage}[c]{\figcolsize}%
                \begin{subfigure}[b]{\textwidth}
                    \insertplot{\subfigsize}{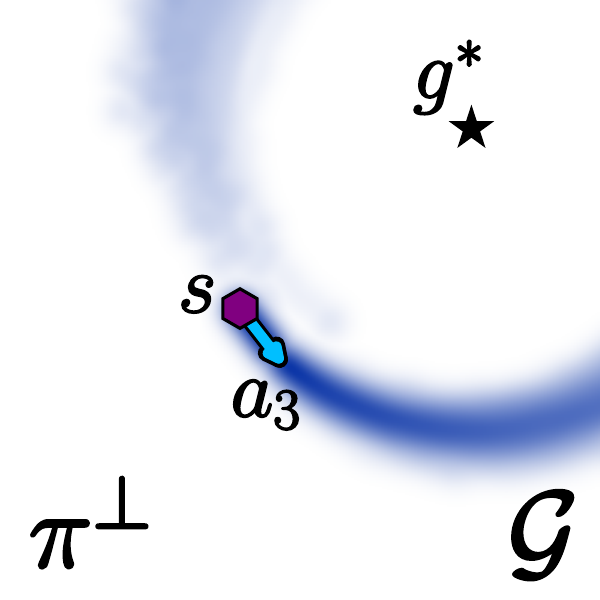}{false}{}{$1\!\!\:0$}{illus:perp:occupancy}{false}%
                    \hspace*{-0.2em}{\tiny \mbox{$\rho^{\piperp\!(\cdot \mid \cdot, g^*\!)}(\maybebold{g^+} \!\mid\! \maybeline{s},\maybeline{a_3}\!)$}}
                \end{subfigure}\\[\subfigvspace]
                \begin{subfigure}[b]{\textwidth}
                    \insertplot{\subfigsize}{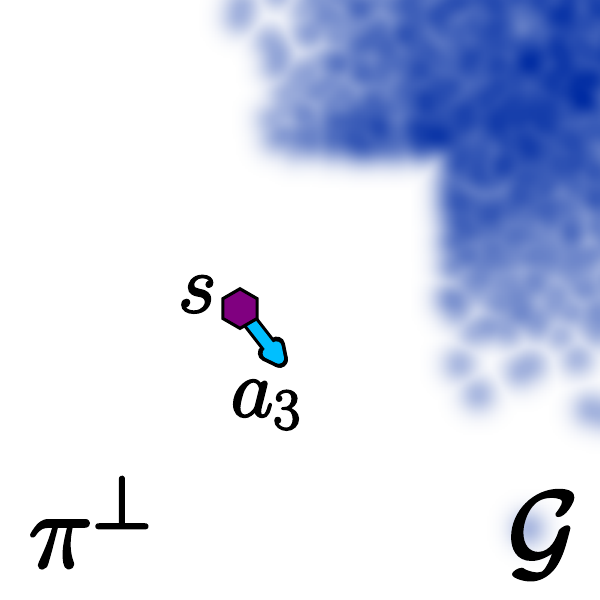}{false}{}{$1\!\!\:1$}{illus:perp:gc}{false}%
                    {\tiny \mbox{$p^{\piperp}(\maybebold{g^c}  \mid \maybeline{s},\maybeline{a_3})$}}
                \end{subfigure}
            \end{minipage}%
            \hspace{\subfighspace}%
            \begin{minipage}[c]{\figcolsize}
                \begin{subfigure}[b]{\textwidth}
                    \insertplot{\subfigsize}{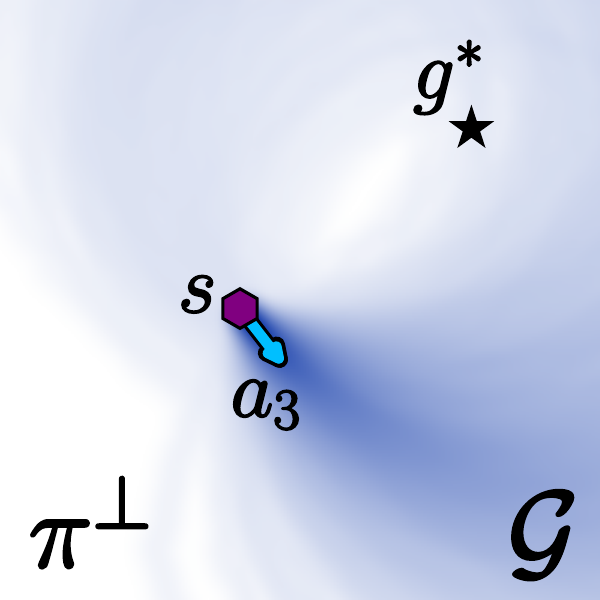}{false}{}{$1\!\!\:2$}{illus:perp:posterior}{true}%
                    {\tiny $\rho^{\piperp}(\maybebold{g^+}  \mid \maybeline{s},\maybeline{a_3})$}
                \end{subfigure}%
            \end{minipage}%
        \end{adjustbox}
        \captionsetup{font=footnotesize}
        \caption{
        \scriptsize {\footnotesize \textbf{Visual companion to Section~\ref{sec:GCRL}.}}
        We consider a 2D point environment, with $\mathcal{S} \!=\! \mathcal{G} \!=\! [-100, 100]^2$, and $\mathcal A = \mathbb S^1$ the unit circle.
        $\mathcal P$ maps state $s \!=\! (x,y)$ and action $a$ to the Dirac at $s' \!=\! (x + cos(a), y+sin(a))$, $\gamma=0.99$, and termination on success if $\|s' - g \|_2 \leq \varepsilon = 0.5$, or at $T=200$.
        $p_0$ is uniform over $\mathcal S$ and $p_g$ is uniform over $[-50, 50]^2 \setminus [-20, 20]^2$.
        We use two policies: $\pidag$ for the green and red plots and $\piperp$ for the blue ones.
        $\pidag$ is a nearly optimal straight policy with small noise $\pidag (a \mid s,g) = \mathcal N (a \mid \mu=\texttt{atan2}(g - s), \sigma=0.3)$. $\piperp$ is a miscalibrated policy with an offset $\piperp (a \mid s,g) = \pidag(a + \frac \pi 2 \mid s,g)$.
        Each panel corresponds to a specific function or measure, plotted over state space $\mathcal{S}$ for \ref{illus:v} and goal space $\mathcal G$ for the others. In all cases the window is clipped to $[-40, 40]^2$.
        The panel captions highlight the changing variables in bold and underlined ($\maybebold{s}$, $\maybebold{g}$, $\maybebold{g^c}$ and $\maybebold{g^+}$). The other variables are fixed $s\!=\!(-8,0)$, $g^* \!=\! (23,23)$, $a_1\!=\!37^\circ$, $a_2\!=\!\text{-}110^\circ$, $a_3\!=\!\text{-}53^\circ$.
        See Sec.~\ref{app:subsec:details_figure} for plotting details.
        }
        \label{fig:illustration-gcrl}
    \end{center}
    \vspace*{-2.2em}
\end{figure}

\textbf{Value functions.}
Fig.~\ref{fig:illustration-gcrl} illustrates a specific MDP with two policies, $\pidag$ and $\piperp$.
Given a specific goal $g^*$, panel~\ref{illus:v} plots the value function of policy $\pidag(\cdot\!\mid\!\cdot, g^*)$ under the goal-reaching reward $r_{g^*}(s) \!=\! \mathbf{1}_{\{\|s - g^*\|_2 \leq \varepsilon \}}$. 
This is the expected return of $\pidag$ conditioned on $g^*$ evaluated at reaching~$g^*$: $\mathbb E_{\pidag(\cdot \mid \cdot, g^*)} \left[\sum_{t=0}^\infty \gamma^t r_{g^*}(s_t) \mid s_0=s\right]$.
As $\pidag$ mostly moves straight toward its commanded goal, this landscape is close to a $\gamma$-decaying exponential.
Panels~\ref{illus:q1} and \ref{illus:q2} plot the state-action value function over the goal space $\mathcal{G}$ instead, for fixed state-action pairs and varying goals $\underline{g} \in \mathcal G$. Each point of these panels is the $Q$-value of a different policy $\pidag(\cdot\!\mid\!\cdot, \underline{g})$ under reward $r_{\underline{g}}(\cdot)$ (for additional details about the panels see Sec.~\ref{app:subsec:details_figure}).
They show the reachability of every goal from $s$ after taking actions $a_1$ and $a_2$.
The zooms in the top-right corners show the value of reaching goal $g^*$, highlighting the difficulty this paper addresses.
Although $a_1$ is intuitively a better choice, its $Q$-value at $g^*$ is nearly the same as that of $a_2$. 
In this example, the $Q$-function seems a poor way to compare actions, as it collapses everything that follows them into a single number for a given commanded goal.

\textbf{Goal occupancy measure.}
Given commanded goal $g^c\in\mathcal{G}$ and state-action pair $(s,a)$, the discounted goal occupancy measure induced by $\pi(\cdot\!\mid\!\cdot,g^c)$ is~\citep{ho2016generative,zhang2020gradientdice}
\begingroup
\small
\setlength{\abovedisplayskip}{4pt}
\setlength{\belowdisplayskip}{4pt}
\setlength{\abovedisplayshortskip}{2pt}
\setlength{\belowdisplayshortskip}{4pt}
\begin{equation}
    \rho^{\pi(\cdot\mid\cdot,g^c)}(g^{+}\mid s,a) \overset{\triangle}{=}(1-\gamma)\sum\nolimits_{t=0}^{\infty}\gamma^tp_t^{\pi(\cdot\mid\cdot,g^c)} \bigl(\varphi(s_t) = g^{+} \mid s, a\bigr),
    \label{eq:goal_conditioned_occupancy}
\end{equation}
\endgroup
where $p_t^{\pi(\cdot\mid\cdot,g^c)}(\cdot\!\mid\! s,a)$ is the probability density of the achieved goal after $t$ time steps, starting from $s$, taking action $a$ and following \mbox{$\pi(\cdot\mid\cdot,g^c)$}.
It describes which goals are visited after $(s,a)$ when the commanded goal is $g^c$.
As for the successor measure~\citep{dayan1993improving}, it is defined for policies mapping states to actions, $S \to M_+^1(\mathcal{A})$, here $\pi(\cdot\!\mid\!\cdot, g^c)$ for a given $g^c$, \textbf{not} for a general policy $\pi : \mathcal S \times \mathcal G \to M_+^1(\mathcal{A})$.
Panels~\ref{illus:occupancy1} and \ref{illus:occupancy2} show the goal occupancy measures of $\pidag(\cdot\!\mid\!\cdot, g^*)$ at $(s,a_1)$ and at $(s,a_2)$.
As for the $Q$-value, these panels are very similar, as $\pidag$ quickly recovers from $a_2$ when commanded by $g^*$.
In particular, the density at $g^*$
is close for both actions.
As a complement, panel \ref{illus:perp:occupancy} shows the goal occupancy measure of the miscalibrated policy $\piperp(\cdot\! \mid\! \cdot, g^*)$ at $(s, a_3)$, which circles around its commanded goal.

\textbf{Posterior of commanded goals.}
$p^\pi(\cdot \! \mid \! s,a)$ is the posterior distribution over commanded goals given that the trajectory visited $(s,a)$.
Rollouts are collected forward: a goal $g^c$ is drawn from $p_g$,
an initial state from $p_0$, and $\pi(\cdot\!\mid\!\cdot,g^c)$ then selects the actions.
The posterior $p^\pi(g^c\mid s,a)$ entails the inverse question: when sampling a pair $(s,a)$ in the buffer, what commanded goals could have led the policy to $(s,a)$?
Each trajectory is collected using one commanded goal, but the same pair $(s,a)$ might appear under different commanded goals.
Panels \ref{illus:gc1} and \ref{illus:gc2}, for $\pidag$, the commanded goals likely to produce a visit to $s$ followed by $a_1$ and $a_2$ are those ahead of each action.
Panel \ref{illus:perp:gc}, as $\piperp$ turns on the right of its commanded goal, the mass of $p^\piperp(\cdot\mid s,a_3)$ concentrates to the left of $a_3$.

\textbf{The posterior-averaged goal occupancy measure.}
We can now define the core object of our approach, obtained by averaging the goal occupancy over the posterior of commanded goals,
\begingroup
\small
\setlength{\abovedisplayskip}{4pt}
\setlength{\belowdisplayskip}{4pt}
\setlength{\abovedisplayshortskip}{2pt}
\setlength{\belowdisplayshortskip}{4pt}
\begin{equation}
    \rho^{\pi}(g^{+}\mid s,a)\overset{\triangle}{=} \int_{\mathcal{G}}\rho^{\pi(\cdot\mid\cdot,g^c)}(g^{+}\mid s,a)
    p^\pi(g^c\mid s,a)dg^c.
    \label{eq:marginal_goal_occupancy}
\end{equation}
\endgroup
It mixes the occupancies induced by the policy for all goals that could have been commanded, weighted by their posterior given $(s,a)$.
The goal occupancy $\rho^{\pi(\cdot\mid\cdot,g^c)}$ is defined for one conditioning of the policy $\pi(\cdot\!\mid\!\cdot, g^c)$, whereas $\rho^\pi$ depends on all possible conditioning $(\pi(\cdot\!\mid\!\cdot, g))_{g \in \mathcal G}$, on the transition dynamics of the MDP, and on the distributions $p_g$ and $p_0$.
To our knowledge, $\rho^\pi$ has no established name, but it corresponds to the predominant sampling procedure in GCRL: draw $(s,a)$ in the replay buffer, $t \sim \operatorname{Geom}(1 - \gamma)$ and take $g^+ = \phi(s_t)$ observed $t$ steps later along the same trajectory.
The closest reference to $\rho^\pi$ is \citet[CRL]{eysenbach2022contrastive} under the name \textit{average stationary distribution} and notation $p^{\pi(\cdot\mid\cdot)}$, for a non goal-conditioned policy $\pi(a\mid s)$.
Proposition \ref{prop:qk_average_value} and App.~\ref{proof:state_wise_average_policy} discuss its relation to a state-wise average policy.

Panels \ref{illus:posterior1} and \ref{illus:posterior2} show $\rho^{\pidag}(\cdot\!\mid\! s,a_1)$ and $\rho^{\pidag}(\cdot\!\mid\! s,a_2)$ and close the argument of this section. 
The $Q$-values of $a_1$ and $a_2$ at $g^*$ were nearly identical, and so were their goal occupancies.
On the contrary, their posterior-averaged occupancies at $g^*$, $\rho^{\pidag}(g^* \!\mid\! s,a)$ are completely different, as the zooms in the top right corners show.
In this example, what really distinguishes the two actions is not how well each reaches $g^*$, but which goals each leads to in the first place.
Our approach, explained in the next section, captures this distribution by learning its kernel mean embedding, so we can evaluate the choice of action $a$ at $s$ by comparing the embedding of $(s,a)$ to the one of $g$ in the RKHS.

Two remarks help understand $\rho^\pi$.
First, \rhopi describes the goals visited by $(s,a)$, but it does \textbf{not} imply $\pi$ knows how to reach these goals from $(s,a)$. 
Panel \ref{illus:perp:posterior}, after $(s,a_3)$, $\piperp$ visits goals it would fail to reach if they were to be commanded.
Even a policy that cannot reach any goal reliably might still provide evidence of how to reach the goals it visited.
This motivates \textit{hindsight relabeling}: leveraging a trajectory for the intermediate goals reached, not for the score of whether these were the ones asked.
Second, $\rho^\pi(\cdot\!\mid\! s,a)$ does \textbf{not just} depend on which commanded goals might lead the policy to choose $a$ once at $s$, that is $(\pi(\cdot \!\mid\! s, g^c))_{g^c \in \mathcal G}$, but also on the probability of arriving at $s$ at all.
Even in a state $s$ where the policy always takes action $a$, regardless of the commanded goal, $\rho^\pi(\cdot\!\mid\! s,a)$ can still be discriminative, with, for instance, only one commanded goal leading to $s$.

\section{Learning \rhopi via Kernel Mean Embedding}
\vspace{-0.1cm}
\label{sec:kerl}
\vspace{-0.1cm}
\rhopi corresponds to the standard sampling procedure in HER-inspired pipelines: draw $(s,a)$ from the replay buffer $\mathcal B$ of $\pi$'s rollouts, $t \sim \operatorname{Geom}(1 - \gamma)$ and take $g^+ = \varphi(s_t)$ observed $t$ steps later.
As we illustrate above, \rhopig{g} depends heavily on $a$.
This motivates learning an embedding of $(s,a)$ that best captures the \rhopi distribution, and only then comparing it against desired goals to select actions. For this we use kernel mean embeddings.

\vspace{-0.2cm}
\subsection{Kernel Mean Embeddings of \rhopi}
\vspace{-0.1cm}
A kernel is a symmetric positive-definite function $k: \mathcal{X} \times \mathcal{X} \to \mathbb{R}$ that measures similarities between data points.
In our case, $\mathcal X \!=\! \mathcal G$, which we assume to be bounded, typically a subset of~$\mathbb{R}^d$. By default, we use the Gaussian kernel $k_\sigma(x, x') = \exp (-\frac{1}{2\sigma^2} \| x- x'\|_2^2)$ and in the ablations we test Laplace and Cauchy kernels.
Along kernel $k$, we consider its associated Reproducing Kernel Hilbert Space (RKHS), the Hilbert space $\mathcal H$ of functions from $\mathcal X$ to $\mathbb R$ satisfying:  \mbox{$k(x, \cdot) \in \mathcal{H}$ and $f(x) = \langle f, k(x, \cdot) \rangle_{\mathcal{H}}$} for all $x \in \mathcal{X}$ and $f \in \mathcal{H}$~\citep{aronszajn1950theory}.
The canonical feature map $\psi: x \mapsto k(x, \cdot)$  allows the function $k(x, \cdot)$ to
represent the data point $x$ in the high (possibly infinite) dimensional feature space $ \mathcal H$.
Finally, kernel mean embedding extends the canonical feature map from individual points to probability measures. 
It represents a distribution by its expected feature representation in $\mathcal{H}$~\citep{smola2007hilbert, berlinet2011reproducing}:

\vspace*{-1.2em}
\begin{equation}
    \mu : M_+^1(\mathcal{X}) \to \mathcal{H},
    \qquad
    \mathbb{P} \longmapsto \mu_{\mathbb{P}} = \int_{\mathcal{X}} \psi(x)\, d\mathbb{P}(x) = \mathbb E_{X \sim \mathbb P}\left[\psi(X)\right].
    \label{kme}
\end{equation}
We consider the kernel mean embedding of \rhopi:
\vspace*{-0.5em}
\begin{equation}
    \mu^\pi(s,a)\overset{\triangle}{=}\mu_{\rho^{\pi}(\cdot\mid s,a)} = \mathbb E_{g^+ \sim \rho^\pi(\cdot \mid s,a)}\left[\psi(g^+)\right].
    \label{mupi}
\end{equation}
Collapsing a distribution to a single element in $\mathcal H$ discards nothing when the kernel is \emph{characteristic}, since $\mathbb P \mapsto \mu_{\mathbb P}$ is injective:
$\|\mu_\mathbb{P} - \mu_\mathbb{Q}\|_{\mathcal{H}} = 0$ if and only if $\mathbb{P}=\mathbb{Q}$. This holds for the Gaussian, Laplace and Cauchy kernels~\citep{steinwart2001influence,sriperumbudur2011universality,borgwardt2006integrating}.
In our case, this means \mupi captures all the information in \rhopi. Our method approximates \mupi and Sec.~\ref{sec:interpret} shows that we can retrieve a good illustration from the learned representation.
\vspace{-0.3cm}
\subsection{Kernel Mean Embedding Approximation via Random Fourier Features}
\vspace{-0.1cm}
We introduce two levels of \textit{features}: first, in the MDP definition in Sec.~\ref{sec:GCRL}, $\varphi$ is a mapping from states to goals we assume to be given.
Then $\psi$ is the canonical feature map that embeds goals into the infinite-dimensional RKHS.
While this conceptual $\psi$ grounds the theory, we use random Fourier features (RFF) as a practical approximation~\citep{rahimi2007random, rudi2017generalization}.
By \citet[Thm. 6.6]{wendland2004scattered}, a continuous shift-invariant kernel admits the Fourier representation:
\vspace*{-0.5em}
\begin{equation}
    k(g,g')=
    \int_{\mathcal{G}} e^{\sqrt{-1}\,\omega^\top(g-g')}\, d\Lambda(\omega)= \mathbb{E}_{\omega\sim\Lambda}\bigl[\cos(\omega^\top(g-g'))\bigr],
    \label{bochner}
    \vspace{-0.5em}
\end{equation}
with spectral distribution $\Lambda$.
For a Gaussian kernel of bandwidth $\sigma$, $\Lambda_\sigma(\omega) \!\propto\! \exp (- \frac 1 2 \sigma^2\| \omega \|_2^2 )$.
To avoid tuning the bandwidth, we construct a \textit{multiscale kernel} $k_{\mathrm{MS}}(x,x') = \frac{1}{n} \sum_{\sigma\in B} k_\sigma(x,x')$
by averaging kernels of different bandwidths:
$
    B\!=\!\{\sigma_1,\ldots,\sigma_n\}\!=\!\{100.0, 30.0, \dots, 0.1, 0.03\}
$ \mbox{(see Fig.~\ref{fig:multiscale_kernels})}.
The corresponding spectral density is the mixture:
$
    \Lambda_{\mathrm{MS}}(\omega)
    =
    \frac{1}{n}
    \sum_{\sigma\in B}
    \Lambda_\sigma(\omega)
$. %
\citet[RFF]{rahimi2007random} uses samples from $\Lambda$ to construct the feature map:
\vspace*{-0.6em}
\begin{equation}
    \mathbf{z}(g)=\sqrt{\frac{1}{m}}\,
    \Bigl(\cos(\omega_1^\top g),\, \sin(\omega_1^\top g),\, \ldots,\, \cos(\omega_m^\top g),\, \sin(\omega_m^\top g)\Bigr)^{\top},
    \qquad
    \omega_i \stackrel{\mathrm{i.i.d.}}{\sim}\Lambda,
    \label{sincos}
    \vspace*{-0.7em}
\end{equation}%
whose inner products form the unbiased estimator $\hat{k}(g,g') = \mathbf{z}(g)^\top\mathbf{z}(g')$ of $k(g, g')$. Alternatively:
\vspace*{-0.7em}
\begin{equation}
    \mathbf{z}(g)=
    \sqrt{\frac{2}{m}}
    \Bigl(\cos(\omega_1^\top g+b_1),\, \ldots,\, \cos(\omega_m^\top g+b_m)\Bigr)^{\top},
    \quad
    (\omega_i, b_i) \stackrel{\mathrm{i.i.d.}}{\sim}\Lambda \otimes \mathcal{U}([0,2\pi]).
    \label{cosine_biais}
\end{equation}
We use the cosine bias variant by default (Eq.~\ref{cosine_biais}) and provide ablations using \sincos (Eq.~\ref{sincos}) or random binning features \cite{rahimi2007random}, with similar results.
We fixed $m$, the number of frequencies, to 1024. \z is our practical goal embedding map, and leads to the estimator of \mupi:
\vspace*{-0.4em}
\begin{equation}
    \hat \mu^{\pi}(s,a)\! =\! \mathbb{E}_{g_{+}\sim\rho^{\pi}(\cdot| s,a)}\left[\mathbf{z}(g^{+})\right].
    \label{hat_mupi}
\end{equation}

\subsection{Theoretical guarantees}
\label{subsec:bounds}
\vspace{-0.1cm}
We define the following policy evaluation metrics:
\vspace*{-0.3em}
\begin{equation}
    \mathcal K^{\pi(\cdot \mid \cdot)}(s,a,g) = \left\langle \mu^\pi(s,a),\psi(g) \right\rangle_{\mathcal{H}},
    \quad
    \mathcal K_{\mathrm{MMD}}^{\pi(\cdot \mid \cdot)}(s,a,g) = - \left\| \mu^\pi(s,a) - \psi(g) \right\|_{\mathcal{H}}^2,
    \label{policy_evaluation_metric}
\end{equation}
and their approximations using feature map \z instead of $\psi$:
$\hat{\mathcal{K}}^{\pi(\cdot|\cdot)}(s,a,g)=
    \bigl\langle\hat \mu^{\pi}(s,a), \mathbf{z}(g)\bigr\rangle_{\mathbb{R}^{m}}$
     and 
    $\hat{\mathcal{K}}_{\mathrm{MMD}}^{\pi(\cdot|\cdot)}(s,a,g) =
    -\bigl\|\hat \mu^{\pi}(s,a) - \mathbf{z}(g)\bigr\|_{\mathbb{R}^{m}}^2$.
As \rhopi captures the posterior distribution of goals visited by $\pi$ after $(s,a)$, if a desired goal $g$ is reliably achieved, then \rhopi assigns a substantial probability mass to goals in the vicinity of $g$, and \mupi has a large inner product with the feature map $\psi(g)$. Also, $-\mathcal K_{\mathrm{MMD}}^{\pi(\cdot\mid\cdot)}$ is the squared $L^2$ distance between the characteristic function of \rhopi and the Dirac $\delta_g$~\citep{sriperumbudur2010hilbert,muandet2017kernel}.
Both metrics quantify how well the posterior of goals achieved after $(s,a)$ aligns with the desired goal $g$.
We now analyze the approximations introduced by the RFF metrics ($\hat{\mathcal{K}}^{\pi(\cdot|\cdot)}$ and $\hat{\mathcal{K}}_{\mathrm{MMD}}^{\pi(\cdot|\cdot)}$) compared to the exact metrics Eq.~\ref{policy_evaluation_metric}.
Theorem~\ref{lem:rff_bounds} shows that these approximations uniformly converge to their true counterparts while 
Prop.~\ref{prop:misranking} and App.~\ref{prop:misranking_cb}  bound the probability of misranking.

\begin{theorem}[Uniform convergence]
    \label{lem:rff_bounds}
    Let $k:\mathcal{G}\times\mathcal{G}\to\mathbb{R}$ be a normalized, continuous, shift-invariant kernel that is positive definite on $\mathbb{R}^d$,  with spectral density $\Lambda\in\mathcal{M}_+^1(\mathbb{R}^d)$ such that $\sigma^2 = \int_{\mathbb{R}^d}\|\omega\|^2\,d\Lambda(\omega)< +\infty$, and let $\hat{\mathcal{K}}$ be computed with $m$ sine--cosine RFF.
    Then, for all $\tau>0$,
    \vspace*{-0.6em}
    \begin{equation}
        \small
        \begin{aligned}
             & \Pr\left( \sup_{s,a,g} \left| \hat{\mathcal{K}}^{\pi(\cdot|\cdot)}(s,a,g) - \mathcal{K}^{\pi(\cdot|\cdot)}(s,a,g) \right| \ge \tfrac{C(d, |\mathcal{G}|, \sigma)  + \sqrt{2\tau}}{\sqrt{m}}\right) \le e^{-\tau},                                \\
             & \Pr\left( \sup_{s,a,g}\left| \hat{\mathcal{K}}_{\mathrm{MMD}}^{\pi(\cdot|\cdot)}(s,a,g) - \mathcal{K}_{\mathrm{MMD}}^{\pi(\cdot|\cdot)}(s,a,g) \right| \ge \tfrac{3 C(d, |\mathcal{G}|, \sigma) + 2\sqrt{2\tau}}{\sqrt{m}}\right) \le e^{-\tau},
        \end{aligned}
        \label{lem:rff_bounds_eq}
    \end{equation}
    where $C(d, |\mathcal{G}|, \sigma) = \frac{17}{16}\sqrt{d\log(1 + 128\sigma |\mathcal{G}|) + 2\log 2} + 0.1 \sqrt{2d}$ depends on the dimension $d$ of the goal space, its diameter $|\mathcal{G}|$, and the spectral width $\sigma$ of $\Lambda$.
\end{theorem}
See App.~\ref{app:uniform_convergence} for the proof. Both approximations $\hat{\mathcal{K}}^{\pi(\cdot \mid \cdot)}$ and $\hat{\mathcal{K}}_{\mathrm{MMD}}^{\pi(\cdot\mid \cdot)}$ therefore converge uniformly over $(s,a,g)$ to their exact counterparts at rate $\mathcal{O}(1/\sqrt{m})$, with a tighter and more informative constant than prior work (see App.~\ref{app:uniform_convergence} and Fig.~\ref{fig:constants} for more details).
\vspace{0.7em}

\begin{proposition}[Misranking]\label{prop:misranking}
Let $k$ on $\mathcal{G}\subseteq\mathbb{R}^d$ be a normalized, continuous shift-invariant positive-definite kernel on $\mathbb{R}^d$, with spectral measure $\Lambda$, and let $\hat{\mathcal{K}}$ use $m$ \sincos features (Eq.~\ref{sincos}).
Given $\pi$, $s$, $g$ and two actions $a_1,a_2$ with \mbox{$D=\mathrm{MMD}_k\big(\rho^\pi(\cdot\mid s,a_1),\rho^\pi(\cdot\mid s,a_2)\big)>0$},
let $\Delta=\mathcal{K}^{\pi(\cdot\mid\cdot)}(s,a_1,g)-\mathcal{K}^{\pi(\cdot\mid\cdot)}(s,a_2,g)$ and likewise $\Delta_{\mathrm{M}}$ for $\mathcal{K}_{\mathrm{MMD}}^{\pi(\cdot\mid\cdot)}$, with their RFF counterparts $\hat\Delta$ and $\hat\Delta_{\mathrm{M}}$. Let $\delta=|\Delta|/D\in[0,1]$ and $\delta_{\mathrm{M}}=|\Delta_{\mathrm{M}}|/D\in[0,4]$.
If $\delta>0$ (resp.\ $\delta_{\mathrm{M}}>0$):
\vspace{-0.6em}
\begin{equation}
\Pr\big(\sgn\hat\Delta\neq\sgn\Delta\big)\le\frac{1-\delta^2}{1-\delta^2+m\delta^2},
\quad \:\:
\Pr\big(\sgn\hat\Delta_{\mathrm{M}}\neq\sgn\Delta_{\mathrm{M}}\big)\le\frac{16-\delta_{\mathrm{M}}^2}{16-\delta_{\mathrm{M}}^2+m\delta_{\mathrm{M}}^2}
\vspace{-0.1em}
\end{equation}
In particular, a decision with $\delta\ge3/\sqrt m$ is misranked with probability at most $0.1$.
\end{proposition}
See App.~\ref{proof:misranking_cosine_sine} for the proof. Prop.~\ref{prop:misranking} quantifies how likely finite RFF embeddings are to preserve action rankings: for the inner-product metric, the misranking probability is at most \mbox{$1/(1+m\delta^2)$}, which decreases inversely with the number of features $m$. Finite-dimensional RFF features thus preserve the rankings of the RKHS embedding with high probability. For cosine-bias features (Eq.~\ref{cosine_biais}), the random phase adds $D^2/(2m)$ to the variance and the bound is $3/(3+2m\delta^2)$ (App.~\ref{misranking_cosine_bias}). 
\vspace{-0.1cm}
\subsection{Policy training}
 \vspace{-0.1cm}
We train the policy $\pi_\theta$ and critic $\mu_\omega$, parameterized by $\theta$ and $\omega$ respectively, within an actor--critic framework.
The critic approximates the kernel mean embedding $\hat{\mu}^{\pi_\theta}$ (Eq.~\ref{hat_mupi}) by least-squares regression onto the features of goals sampled from $\rho^{\pi_\theta}(\cdot\!\mid\! s,a)$:
\vspace{-0.5em}
\begin{equation}
    \min_{\omega}\;\mathcal{L}^{\mathcal{E}}(\omega)=\mathbb{E}_{\substack{
        (s,a)\sim\mathcal{B}, \:\:
        g^{+}  \sim \rho^{\pi_\theta}(\cdot \mid s, a)
    }}\left[\left\|\mu_\omega(s,a)-\mathbf{z}(g^{+})\right\|_{\mathbb{R}^{m}}^2\right].
    \label{critic_obj}
\end{equation}
The actor maximizes the corresponding estimator of $\mathcal{K}_{\mathrm{MMD}}^{\pi_\theta(\cdot\mid\cdot)}$ (our default) or $\mathcal{K}^{\pi_\theta(\cdot\mid\cdot)}$, with entropy regularization \citep{haarnoja2018soft}, on the same relabeled goals:
\vspace{-0.3em}
\begin{equation}
    \max_{\theta} \mathcal{L}(\theta)\!=\! \mathbb{E}_{\substack{(s,g)\sim\mathcal{B}, \:\: %
    a\sim\pi_\theta(\cdot\mid s,g)}}\left[\mathcal{K}_{\mathrm{MMD}}^{\omega}(s,a,g) - \alpha \operatorname{log}(\pi_\theta(a \mid s,g))\right]
    \label{actor_obj}
\end{equation}
\vspace*{-0.9em}
\begin{equation}
    \text{with} \quad
    \mathcal{K}^{\omega}(s,a,g) =\left\langle \mu_\omega(s,a), \mathbf{z}(g)\right\rangle_{\mathbb{R}^{m}} \quad
    \text{or}
    \quad
    \mathcal{K}_{\mathrm{MMD}}^{\omega}(s,a,g) = - \left\| \mu_\omega(s,a)-\mathbf{z}(g) \right\|_{\mathbb{R}^{m}}^2,
    \vspace{0.1em}
    \label{def:k_omega}
\end{equation}
Alg.~\ref{alg:kme_gcrl} presents the \kerl algorithm.
The implementation resembles CRL, as it only requires changing the goal embedding to the RFF one instead of learning it jointly, and using a simple \mbox{$L^2$\!-regression}  instead of a contrastive one.
In terms of computational cost, \kerl uses only 2 neural networks ($\mu_\omega$ and $\pi_\theta$) compared to 3 for \citet[$\phi$, $\psi$, $\pi_\theta$]{eysenbach2022contrastive} (see App.~\ref{app:subsec:compute_time}).
\kerl is a representation learning method like CRL, but with a fixed goal~embedding \z. This feature should not be confused with the map $\varphi$ we assume to be given.
The latter is the topic studied by \textit{successor features} methods and in zero-shot RL~\citep{barreto2017successor,blier2021learning}.
\vspace{-0.2cm}
\section{Properties of $\mathcal K$ and Reconstruction of \rhopi}
\label{sec:properties}
\vspace{-0.1cm}
\subsection{How does $\mathcal K$ relate to $Q$-functions?}
\vspace{-0.1cm}
\label{sec:theory}

\begin{proposition}
    \label{prop:qk_average_value}
    For every $g\in\mathcal{G}$, $\mathcal K^{\pi(\cdot \mid \cdot)}(s,a,g)$ is the posterior average of the state-action value functions of the goal-conditioned policies
    \mbox{$\{\pi(\cdot\!\mid\!\cdot,g^c)\}_{g^c\in\mathcal G}$} under reward
    $r_g(s)=(1-\gamma)k(\varphi(s),g)$:
    \vspace*{-0.5em}
    \begin{equation}
        \mathcal K^{\pi(\cdot \mid \cdot)}(s,a,g)=\int_{\mathcal G} Q_{r_g}^{\pi(\cdot\mid\cdot,g^c)}(s,a)p^\pi(g^c\mid s,a)dg^c,
        \label{eq:qk_average_value}
        \vspace*{-0.7em}
    \end{equation}
    where
    \vspace*{-0.5em}
    \begin{equation}
        Q_{r_g}^{\pi(\cdot\mid\cdot,g^c)}(s,a)=\mathbb{E}_{\pi(\tau\mid g^c)}\left[\sum_{t=0}^{\infty}\gamma^t r_g(s_t) \,\mid s_0=s,\, a_0=a\right]
    \end{equation}
    is the state-action value function of the goal-conditioned policy $\pi(\cdot\!\mid\!\cdot,g^c)$ associated to reward $r_g$.
\end{proposition}

See App.~\ref{proof:qk_average_value} for the proof. Eq.~\ref{eq:qk_average_value} mixes the $Q$-functions of all policies \mbox{$\{\pi(\cdot\!\mid\!\cdot,g^c)\}_{g^c\in\mathcal G}$} under the \textbf{same} reward $r_g$, it is \textbf{not} $Q_{r_{g^c}}^{\pi(\cdot\mid\cdot,g^c)}$.
$\mathcal K^{\pi(\cdot \mid \cdot)}$ is generally not the value function of any individual $\pi(\cdot\!\mid\!\cdot,g^c)$, as it learns from experience collected under different commanded goals \citep{ding2019goal}.
Additionally, we challenge a claim made in \citet[Lemma 4.1]{eysenbach2022contrastive}.
It is true that if there exists a state-only policy $\bar \pi : \mathcal{S} \to M^{1}_{+}(\mathcal{A})$ whose goal occupancy measure is equal to \rhopi, then $\mathcal K^{\pi(\cdot \mid \cdot)}(s,a,g)=Q_{r_g}^{\bar{\pi}}(s,a)$.
However, as detailed in App.~\ref{proof:state_wise_average_policy}, $\bar{\pi}$ is generally \textbf{not} the state-wise average policy $\int_{\mathcal G} \pi(a\! \mid \! s, g^c)p^\pi(g^c \! \mid \! s)dg^c$.
$\mathcal K^{\pi(\cdot \mid \cdot)}_{\mathrm{MMD}}$ inherits these properties, by Eq.~\ref{policy_evaluation_metric}:
\vspace{-0.7em}
\begin{equation}
    \mathcal K^{\pi(\cdot \mid \cdot)}_{\mathrm{MMD}}(s,a,g) = 2\mathcal K^{\pi(\cdot \mid \cdot)}(s,a,g)-\underbrace{\mathbb{E}_{g_1,g_2\sim\rho^{\pi}(\cdot\mid s,a)}
    \!\left[k(g_1,g_2)\right]}_{\text{self-similarity penalty}} -\underbrace{k(g,g)}_{\text{constant}}.
    \label{eq:relation_metrics}
    \vspace{-0.7em}
\end{equation}
$\mathcal K^{\pi(\cdot \mid \cdot)}_{\mathrm{MMD}}$ depends on the geometry of $\rho^\pi$ in the self-similarity term, and so favors dispersed actions.

\newcommand{\tcpblue}[1]{\tcp{\textcolor{blue}{#1}}}
\newcommand{\mytcp}[1]{\tcp*{\small #1 \hspace*{-0.5cm}}}
\setlength{\algomargin}{0.5em}
\SetKwInput{KwInput}{Require}

\begin{figure}[t]
    \vspace{-1.4em}
    \begin{minipage}{0.49\linewidth}
        \scalebox{0.56}{
            \begin{minipage}{1.79\linewidth}
                \begin{algorithm}[H]
                    \DontPrintSemicolon
                    \caption{Kernel RL (\textbf{\kerl})}
                    \label{alg:kme_gcrl}
                    \KwInput{Initialize policy $\pi_\theta$, embeddings network $\mu_\omega$, rolling replay buffer $\mathcal B$}
                    \SetKwProg{Fn}{function}{}{}
                    \tcpblue{Sample the random features of the multiscale kernel}
                    \For{$i = 1$ \textbf{to} $m$}{

                        Sample $\sigma \sim \{\sigma_1,\ldots,\sigma_n\}$ and $(\omega_i, b_i) \sim \Lambda_{\sigma} \otimes \mathcal{U}([0,2\pi])$
                    }
                    \Fn{RFF features $\mathbf{z}(g)$}{
                        \label{algo:line:rff}
                        \KwRet{\scriptsize $\sqrt{\tfrac{2}{m}}
                                \Bigl(\cos(\omega_1^\top g+b_1),\, \ldots,\, \cos(\omega_m^\top g+b_m)\Bigr)^{\top}$}
                        \mytcp{Eq.~\ref{cosine_biais}}
                    }
                    \For{each training iteration}{
                    \tcpblue{Data collection}
                    Sample $g^c \sim p_g$ and $s_0 \sim p_0$, rollout $\pi_\theta(\cdot \mid \cdot , g^c)$ \\
                    Store the $(s,a)$ trajectories in $\mathcal B$
                    \mytcp{Rolling buffer}
                    \tcpblue{Learning}
                    Sample $(s,a) \sim \mathcal B$, $t \sim \operatorname{Geom}(1 - \gamma)$ and $g^+ = \varphi(s_t)$ taken $t$ steps later in $\mathcal B$\\
                    $ \omega \gets w - \lambda_\omega \nabla_\omega \|\mu_\omega(s,a)-\mathbf{z}(g^{+})\|_2^2 $
                    \mytcp{Eq.~\ref{critic_obj}}
                    Sample $a_\theta \sim \pi_\theta(\cdot \mid s,g)$ \\
                    $\theta \gets \theta + \lambda_\theta \nabla_\theta \left[\mathcal{K}_{\mathrm{MMD}}^{\omega}(s,a_\theta,g) - \alpha \operatorname{log}(\pi_\theta(a_\theta \mid s,g))\right]$
                    \mytcp{Eqs.~\ref{actor_obj} \& \ref{def:k_omega}}
                    }
                \end{algorithm}
            \end{minipage}
        }
    \end{minipage}\hfill
    \begin{minipage}{0.48\linewidth}
        \scalebox{0.565}{
            \begin{minipage}{1.76\linewidth}
                \begin{algorithm}[H]
                    \DontPrintSemicolon
                    \caption{Reconstructing $\hat \rho^\pi(\cdot \mid s, a)$ from $\hat \mu^\pi(s,a)$ by solving a QP}
                    \label{alg:eg_rigde}
                    \KwInput{A pair $(s,a)$, the estimate $\hat \mu^\pi(s,a)$ and $\mathcal G \subset \mathbb R^d$ bounded}
                    Discretize $\mathcal G$ in $N$ box cells $\mathcal G_i$ of center $c_i$ and side lengths $\Delta_{i,1}, \cdots, \Delta_{i,d}$\\
                    \For{$i = 1$ \textbf{to} $N$}{
                        $\bar{\mathbf{z}}_i^l =$ {\scriptsize $\frac{1}{\operatorname{vol}(\mathcal G_i)}\int_{\mathcal G_i}\!\mathbf z = \sqrt{\frac{2}{m}} \cos(\omega_l^\top c_i + b_l) \prod_{r=1}^d \operatorname{sinc} \left(\frac{\omega_l^r \Delta_{i,r}}{2}\right)$}
                        \mytcp{See App.~\ref{app:subsec:recovering_rho}}
                    }
                    $\mathbf Z=[\bar{\mathbf z}_1,\ldots,\bar{\mathbf z}_N]$ \\
                    \tcpblue{Ridge warm start}
                    $\tilde{ p}_0 \gets \mathbf Z^{\top} (\mathbf Z\mathbf Z^{\top}+\lambda\mathbf I)^{-1} \mu_\omega(s,a)$ \\
                    $ p_0 \gets \frac{\max(\tilde{p}_0,\mathbf 0)+\epsilon\mathbf 1}{\mathbf 1^\top[\max(\tilde{p}_0,\mathbf 0)+\epsilon\mathbf 1]}$ \\
                    \tcpblue{Exponentiated Gradient}
                    \For{$t=1,\ldots,T$}{
                        $\mathbf g_t \gets \mathbf Z^{\top} \left(\mathbf Z \: p_{t-1} - \mu_\omega(s,a)\right)$

                        $ p_t \gets  p_{t-1}\odot\exp(-\eta \: \mathbf g_t)$

                        $p_t \gets
                            p_t/(\mathbf 1^\top p_t)$
                    }
                    \Return $p_T$ \mytcp{The final estimate $\hat\rho_h^\pi(g\mid s,a)$ Eq.~\ref{eq:prop_qp}}
                \end{algorithm}
            \end{minipage}
        }
    \end{minipage}
    \vspace{-1.2em}
\end{figure}

\subsection{Illustrating the Learned Representation}
\vspace{-0.1cm}
\label{sec:interpret}
Because $k$ is characteristic, the exact embedding \mupi uniquely determines \rhopi, and the RFF embedding recovers this property asymptotically as the number of features $m$ grows.
To \emph{illustrate} what $\mu_\omega(s,a)$ encodes (Fig.~\ref{fig:teaser}, Sec.~\ref{sec:what_does_kerl_learn}), Alg.~\ref{alg:eg_rigde} discretizes $\mathcal G$ and reconstructs a distribution by solving a quadratic program (QP) over the simplex with exponentiated gradient and a ridge warm start.
Prop.~\ref{prop:recovering_rho} (proof in App.~\ref{proof:recovering_rho}) supports this procedure: for the exact embedding $\hat\mu^{\pi}(s,a)$ and an exact QP solution, the reconstruction asymptotically converges to \rhopi as $m$ grows and the discretization diameter $h$ shrinks.
In practice, $\mu_\omega(s,a)$ is a learned approximation of $\hat\mu^{\pi}(s,a)$ and the QP is solved iteratively, so we use these reconstructions as approximate illustrations.
\begin{proposition}
    \label{prop:recovering_rho}
    Let $k$ as in Theorem~\ref{lem:rff_bounds}, $\mathcal G=\bigsqcup_{i=1}^N\mathcal G_i$ be a partition of $\mathcal{G}$ with $\operatorname{vol}(\mathcal G_i)>0$ and $h=\max_i\operatorname{diam}(\mathcal G_i)$, and set $\mathbf Z=[\bar{\mathbf z}_1,\ldots,\bar{\mathbf z}_N]$, where $\bar{\mathbf z}_i=\frac{1}{\operatorname{vol}(\mathcal G_i)}\int_{\mathcal G_i}\mathbf z(g)\,\mathrm dg$. For $(s,a)$, define:
    \vspace{-0.8em}
    \begin{equation}
        \hat\rho_h^\pi(g\mid s,a)\overset{\triangle}{=}\sum_{i=1}^N\frac{\hat p_i^\pi(s,a)}{\operatorname{vol}(\mathcal G_i)}\mathbbm 1_{\mathcal G_i}(g),
        \quad
        \text{where}
        \quad
        \hat{ p}^\pi(s,a)\in \underset{p\in\mathbb R_+^N, \ \,\mathbf1^\top p=1}{\arg\min} \|\mathbf Z p-\hat{\mu}^\pi(s,a)\|_2^2
        \vspace{-0.7em}
        \label{eq:prop_qp}
    \end{equation}
    then
    \vspace{-0.7em}
    \begin{equation}
        \operatorname{MMD}_k\!\left(\hat\rho_h^\pi(\cdot \mid s, a),\rho^\pi(\cdot \mid s, a)\right)
        \overset{\triangle}{=} \left\| \mu_{\hat\rho_h^\pi(\cdot \mid s, a)} - \mu_{\rho^\pi(\cdot \mid s, a)} \right\|_{\mathcal H}
        \xrightarrow[h\to0,\,m\to\infty]{\mathbb P}0.
        \vspace{-0.2em}
    \end{equation}
\end{proposition}

\section{Experiments}
\vspace{-0.1cm}
\label{sec:experiments}

We evaluate on JaxGCRL~\citep{bortkiewicz2025accelerating}, a Brax-based online GCRL benchmark. In total, we evaluate on 16 locomotion, navigation, and manipulation tasks, several of which prior state-of-the-art methods fail. 
Following \citet{wang20261000}, performance is the number of time steps spent near the goal during a 1,000-step episode, the \emph{time-at-goal}. Scores are averaged over the last five epochs and five seeds.
Network architectures follow \citet{wang20261000}, default hyperparameters are listed in App.~\ref{app:subsec:hparams}, and comparisons to additional methods are in App.~\ref{app:subsec:more_methods}, Table.~\ref{tab:all_methods}.

\begin{figure*}[t]
    \centering
    \vspace{-1em}
    \includegraphics[width=1\textwidth]{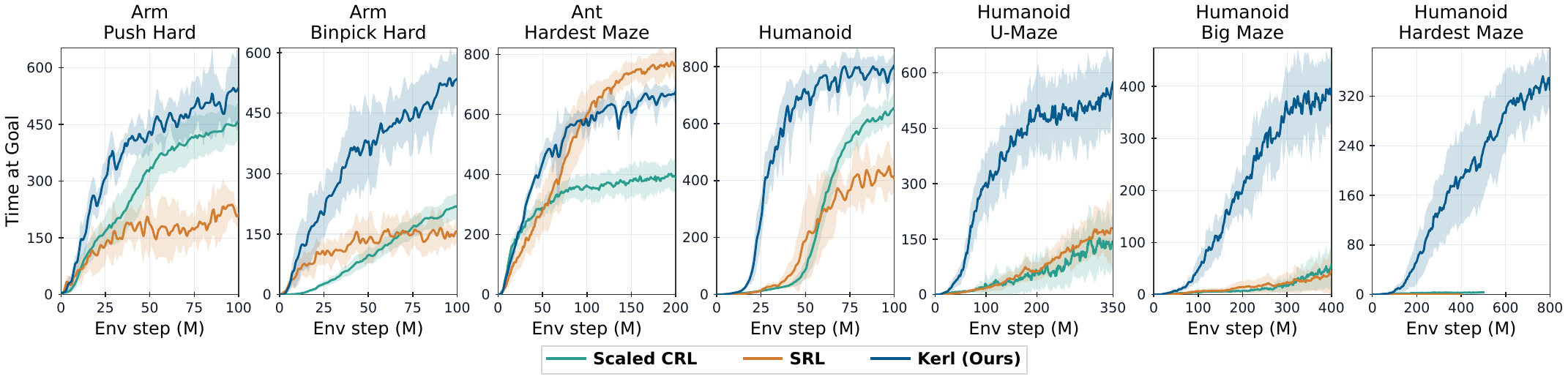}%
    \vspace{-0.8em}%
   \caption{\small \textbf{Comparisons on JaxGCRL hardest tasks.} See Figs.~\ref{fig:all_perf_curves} and \ref{fig:other_envs} for other tasks. On Humanoid Hardest Maze, a 100-hour budget on one H100 gives KERL 800M environment steps vs.\ 500M for CRL.}
\label{fig:all_perf_curves_hardest_tasks}
    \vspace{-0.5cm}
\end{figure*}

\vspace{-0.1cm}
\subsection{New state of the art on challenging tasks}
\vspace{-0.1cm}
\label{sec:sota}
We compare \kerl against scaled CRL~\citep{wang20261000} and scaled SRL~\citep{nguimatsia2026survival}, two self-supervised GCRL methods shown to benefit consistently from increased network depth and to be competitive on these tasks.
Fig.~\ref{fig:all_perf_curves_hardest_tasks} compares the learning curves on the task marked \texttt{hard} and the humanoid suite, JaxGCRL's most challenging tasks, for additional tasks (16 in total), see Figs.~\ref{fig:all_perf_curves} and \ref{fig:other_envs}.
\kerl advances the state of the art, with large improvements on 7 out of the 10 hardest tasks: \texttt{humanoid-hardest-maze} (340 compared to 2), \texttt{humanoid-big-maze} ($6\times$), \texttt{humanoid-U-Maze} ($3.2\times$), and \texttt{arm-binpick-hard} ($2.5\times$). Fig.~\ref{fig:hardest-tasks} summarizes the final scores of the hardest tasks and compares them against SAC+HER.
Beyond final scores, \kerl is cheaper to run because its critic is a single encoder, whereas CRL uses two, as commented App.~\ref{app:subsec:compute_time}.

\begin{figure*}[b]
    \vspace{-0.8em}%
    \centering
    \includegraphics[width=0.95\textwidth]{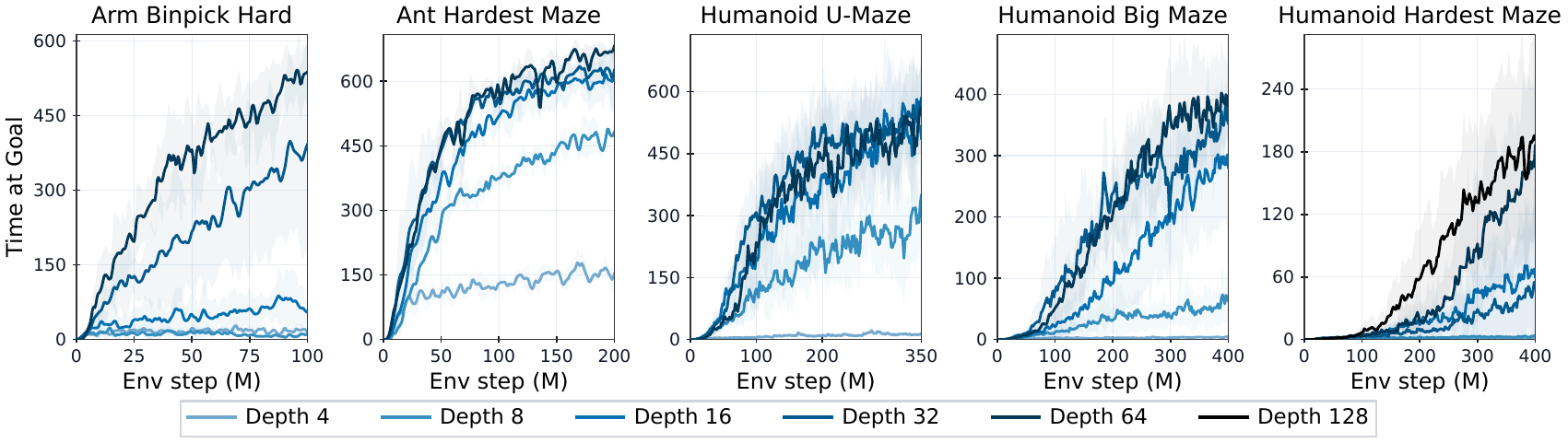}%
    \vspace{-0.7em}%
    \caption{\footnotesize \textbf{Scaling network depth.} Performance improves consistently. 
    See Fig.~\ref{fig:kme_depth_scaling_appendix} for other environments.}
\label{fig:kme_depth_scaling_main_text}
\vspace{-0.5cm}
\end{figure*}
\vspace{-0.1cm}
\subsection{Pushing the  Frontier of Scalable Self-Supervised RL}
\vspace{-0.1cm}
We scale the actor and the kernel mean network jointly from 4 to 64 layers at a fixed hidden width of 256. 
All numbers in this subsection compare \kerl against its own shallow version.
Figs.~\ref{fig:kme_depth_scaling_main_text} and~\ref{fig:kme_depth_scaling_appendix} show that \kerl benefits from depth on all ten environments. Relative to the 4-layer architecture, deeper networks yield gains of up to $100\times$ on the long-horizon, 268-dimensional humanoid navigation tasks, $1.5\times$ to $23\times$ on robotic manipulation,
and $2\times$ to $4\times$ on the Ant mazes.

We pushed depth scaling to 128 layers on \texttt{humanoid-hardest-maze} in Figs.~\ref{fig:all_perf_curves_hardest_tasks} and \ref{fig:kme_depth_scaling_main_text}.
A 100-hour budget on one NVIDIA H100 allows \kerl to perform 800M environment steps against 500M for CRL. 
\kerl reaches a time-at-goal of 340, whereas scaled CRL and SRL plateau at 2. With longer training (up to 1.7B steps), \kerl at depths 128 and 256 keeps improving and reaches 500 (Figs.~\ref{fig:hardest_maze_long_run} and \ref{fig:hardest-tasks}).
Depth alone does not explain the gap, since~\citet {wang20261000} trained CRL up to 1000 layers. Per-goal success rates on \texttt{ant-hardest-maze} is plotted Fig.~\ref{fig:per_goal_depth}. Finally, App.~\ref{app:subsec:stitching} tests \kerl's stitching ability: trained only on nearby start-goal pairs, it still reaches distant goals.

\vspace{-0.1cm}
\subsection{Kernel Mean Network Depth Drives Performance Gains}
\begin{wrapfigure}{r}{0.41\textwidth}
   \vspace{-1.1em}
    \centering
    \includegraphics[width=\linewidth]{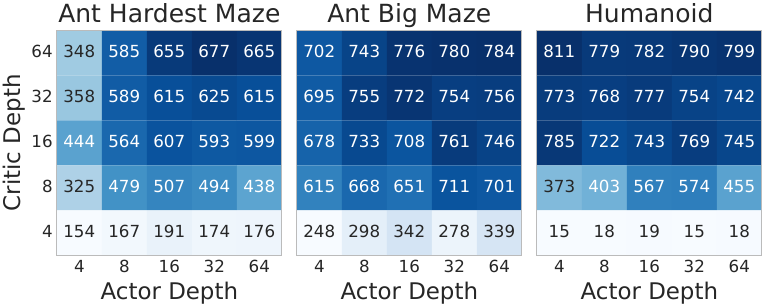}%
    \vspace{-0.8em}%
       \caption{\small \textbf{Actor vs.\ critic network depth.}
       }
        \label{fig:comparaison}
        \vspace{-1.5em}
\end{wrapfigure}

\vspace{-0.1cm}
We vary the actor and critic depths independently over $\{4, 8, 16, 32, 64\}$ on three tasks in Fig.~\ref{fig:comparaison}.
With network $\mu_\omega$ fixed at 4 layers, scaling network $\pi_\theta$ changes little. Holding $\pi_\theta$ at 4 layers and scaling $\mu_\omega$ instead yields an order-of-magnitude performance gain, from 15 to 811 on \texttt{humanoid}.  
Depth therefore has to go first into the mean embedding network.~On the long-horizon task \texttt{ant- hardest-maze}, once $\mu_\omega$ is deep enough, increasing actor depth raises performance from 348 to 665.
This suggest that depth plays two roles: the critic must first be deep enough to yield a good approximation of $\hat\mu^\pi$, and additional actor depth then helps on long-horizon tasks. 
\vspace{-0.1cm}
\subsection{How Depth Shapes What the Critic Encodes?}
\label{sec:what_does_kerl_learn}
\vspace{-0.1cm}
\begin{figure}[t]
    \vspace{-1.5em}
    \centering
    \setlength{\tabcolsep}{12pt}
    \resizebox{\linewidth}{!}{%
    \begin{tabular}{@{}c@{\hspace{2.5pt}}c@{\hspace{2.5pt}}c:c@{\hspace{2.5pt}}c@{\hspace{2.5pt}}c@{}}
        \teaserimgtext{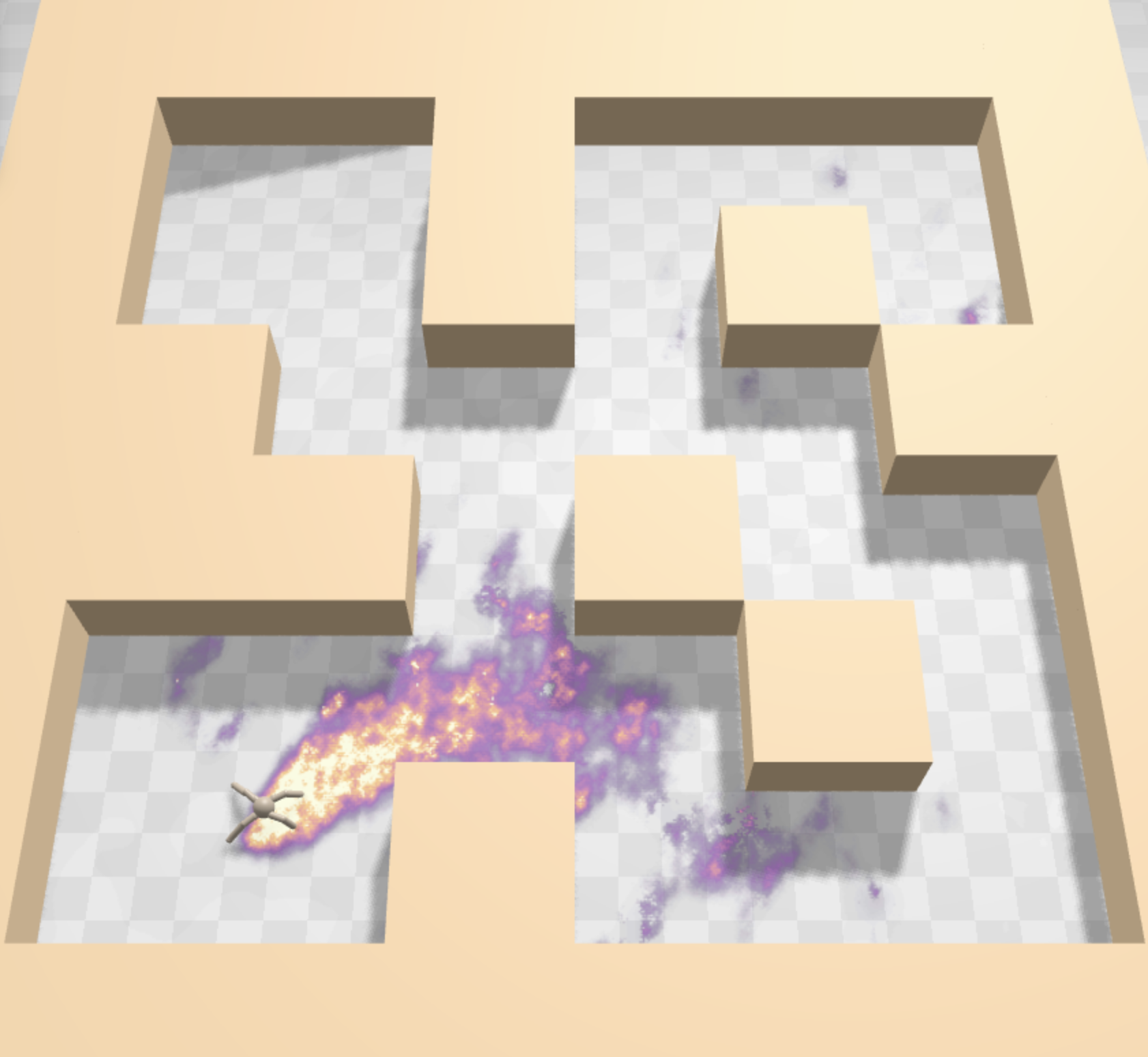}{2.5cm}{2.2cm} &
        \teaserimgtext{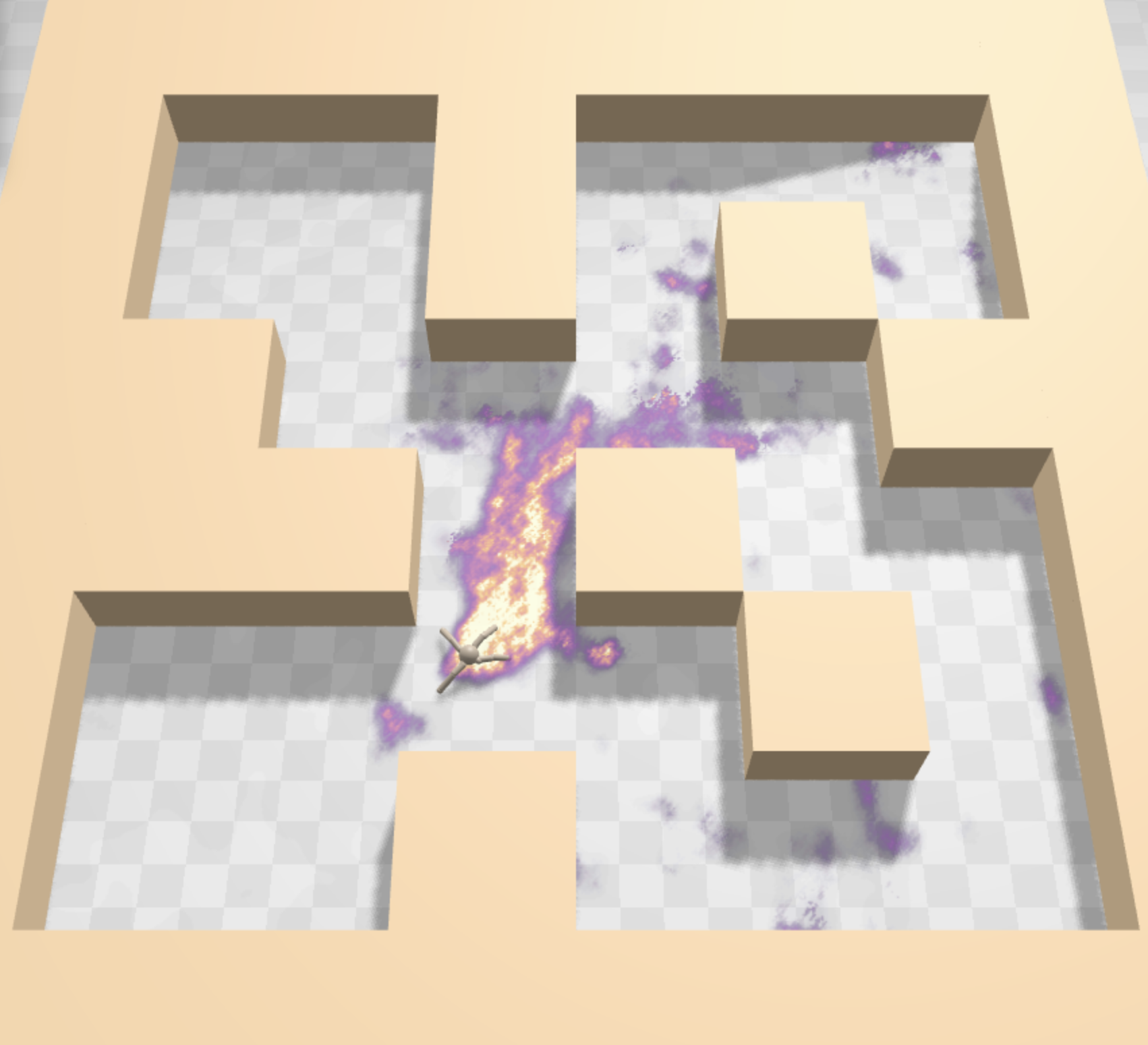}{2.5cm}{2.2cm} &
        \teaserimgtext{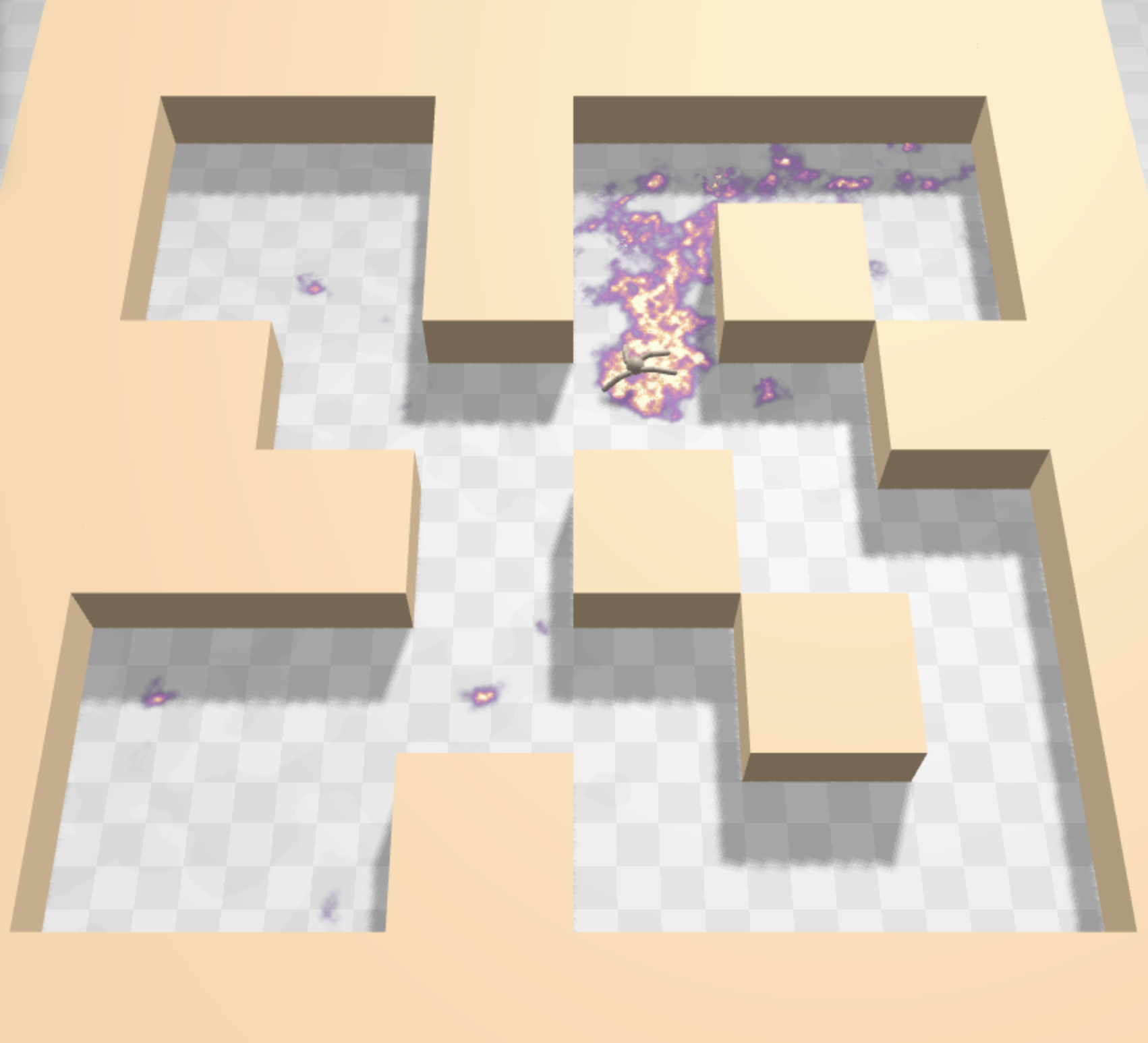}{2.5cm}{2.2cm} &
        \teaserimgtext{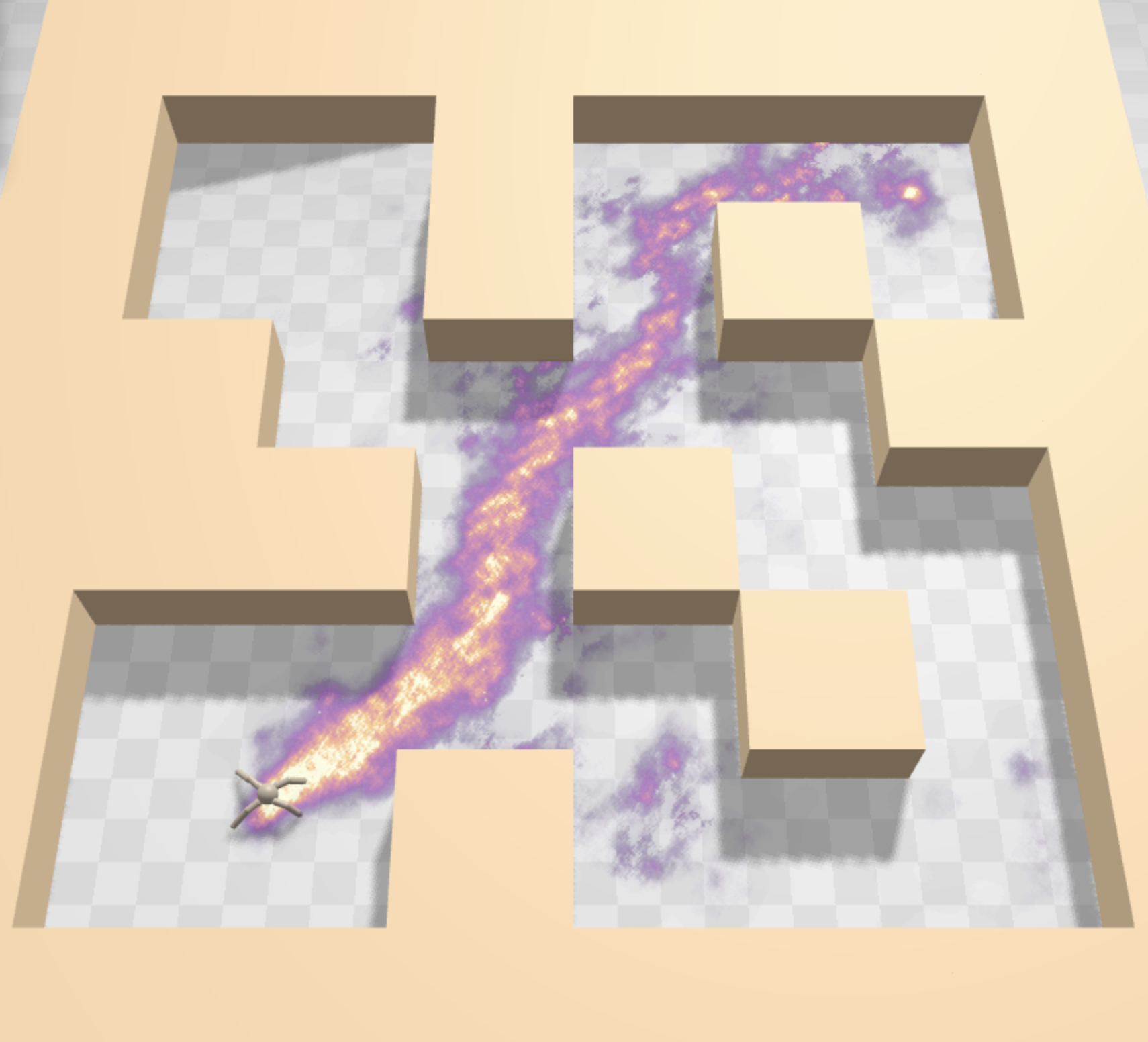}{2.5cm}{2.2cm} &
        \teaserimgtext{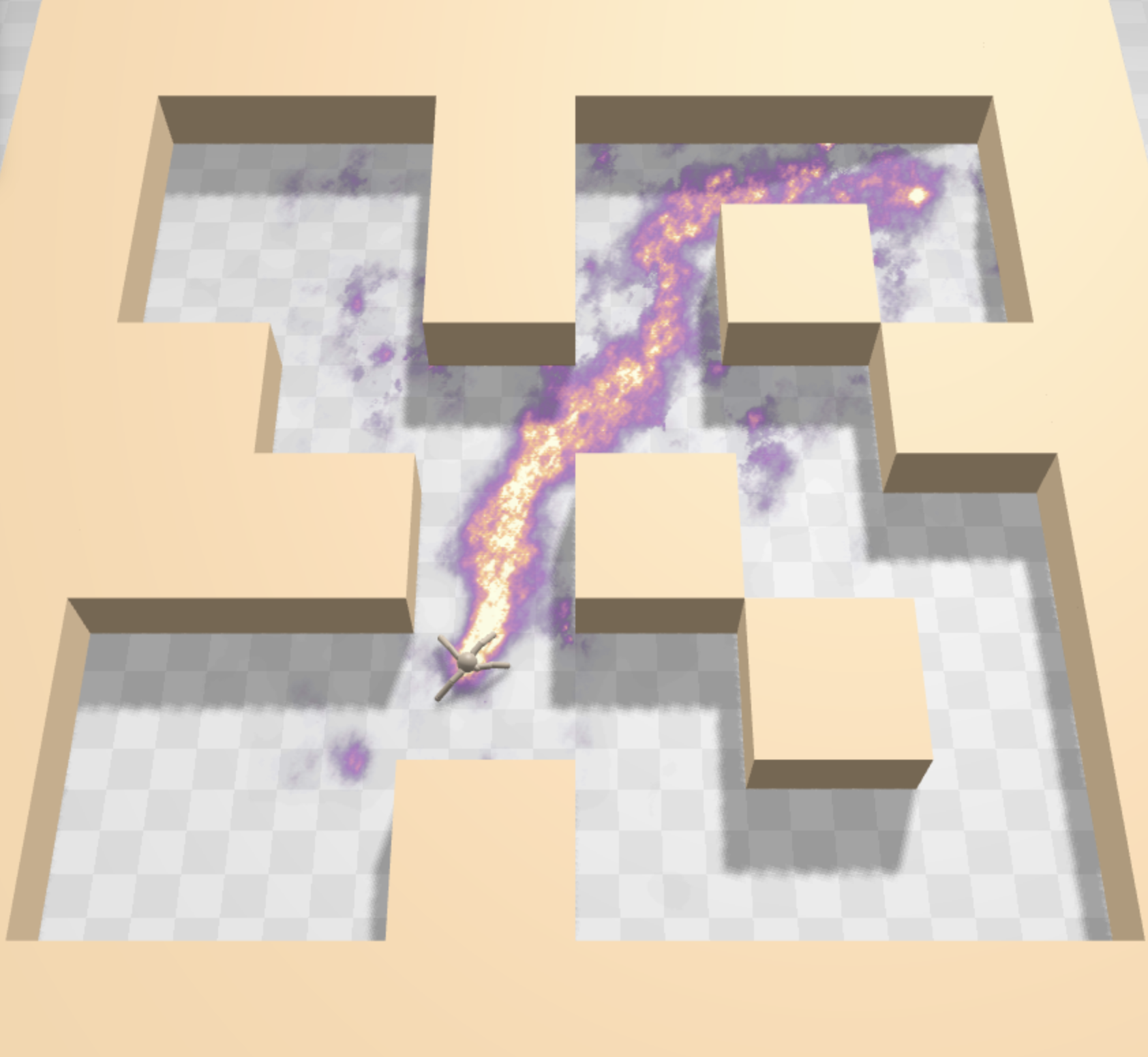}{2.5cm}{2.2cm} &
        \teaserimgtext{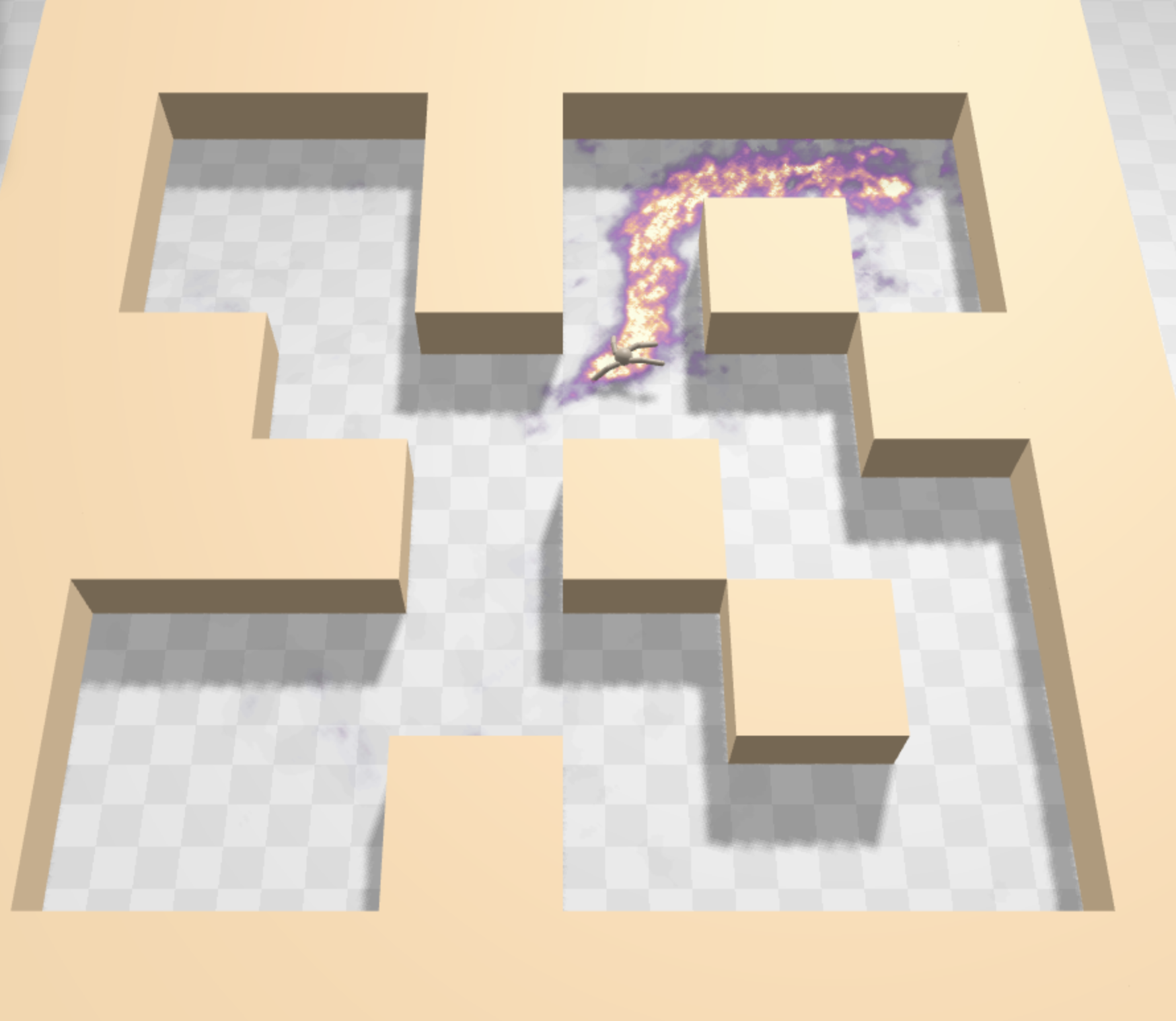}{2.5cm}{2.2cm}
    \end{tabular}%
    }%
    \vspace{-0.7em}%
    \caption{\small \textbf{Goal distributions reconstructed from the learned embedding} (Alg.~\ref{alg:eg_rigde}), \texttt{ant-big-maze}.
    \textbf{Left (4 layers).} The shallow network's reconstructions are myopic and do not respect walls.
    \textbf{Right (64 layers).} The deep network's reconstructions extend far ahead along valid paths around obstacles.
    }
    \label{fig:what_does_kerl_learn_ant}
    \vspace{-0.5cm}
\end{figure}

\vspace{-0.15cm}
We illustrate the effect of network depth on the learned representation by comparing, for 4- and 64-layer networks $\mu_\omega$, goal distributions reconstructed from their embeddings $\mu_\omega(s_t,a_t)$.
For each network, we use Alg.~\ref{alg:eg_rigde} to reconstruct a distribution $\hat{\rho}_h(\cdot\mid s_t,a_t)$ consistent with $\mu_\omega(s_t,a_t)$ on a fine discretization of the goal space (App.~\ref{app:subsec:recovering_rho}).
Both networks are queried at the same three state-action pairs $(s_t,a_t)$, generated by a near-optimal policy.
In Fig.~\ref{fig:what_does_kerl_learn_ant}, the shallow network yields myopic or misaligned distributions: high-probability regions stay clustered near the agent's current position or leak through impassable walls.
In contrast, the deep network yields reconstructions that extend along the maze far into the future from a single state-action pair (see also Figs.~\ref{fig:teaser}, \ref{fig:what_does_kerl_learn_appendix}, \ref{fig:what_does_kerl_learn_ant_u_maze_huma} and \ref{fig:what_does_kerl_learn_huma_zoom}).

\vspace{-0.1cm}
\subsection{Emergent behaviors through depth}
\vspace{-0.1cm}
\label{sec:emergent}
\begin{wrapfigure}{r}{0.57\textwidth}
    \vspace{-10pt}
    \centering
    \includegraphics[width=\linewidth]{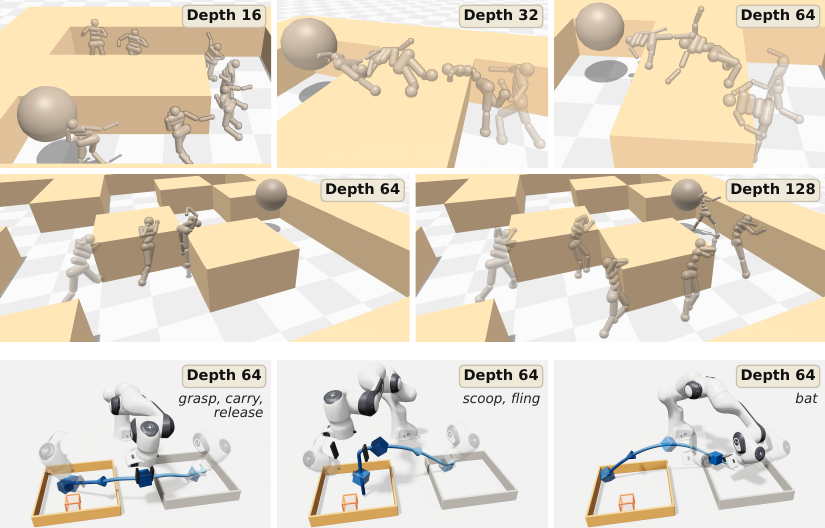}
        \caption{\footnotesize \textbf{Increasing depth yields new strategies.}
        \textbf{First row}: \texttt{humanoid-U-maze}, \textbf{second}: \texttt{humanoid-big-maze}, \textbf{third}: \texttt{arm-binpick-hard}.
        See Figs.~\ref{fig:app:behavior:huma}, \ref{fig:app:behavior:huma-big} and \ref{fig:app:behavior:arm} in App.~\ref{app:sec:behaviors} for additional depths, environments and rollouts.}
    \label{fig:emergent_behaviours}
    \vspace{-1em}
\end{wrapfigure}

Visualizing the policies at various depths (Fig.~\ref{fig:emergent_behaviours}), we observe significantly different strategies, inspired by \citet[Fig.~3]{wang20261000}.
\texttt{Humanoid-U-maze}: the depth-16 agent walks around the wall to the goal. The depth-32 one hauls itself onto the wall, crawls using its hands and knees, and then leans over the edge to reach the goal. The depth-64 one climbs onto the wall and travels in a stooped, three-point gait (both feet down, one hand braced on the wall) before stepping down next to the goal. 
In comparison, \citet{wang20261000} report that CRL first crosses this wall at depth 256, with its depth-64 agent still falling.
Fig.~\ref{fig:app:behavior:huma} focuses on the stabilization skill.
In \texttt{humanoid-big-maze}, the depth-128 agent demonstrates a \emph{non-greedy detour}: it first walks straight toward the goal, then goes around the block while rotating to reach the goal. The evolution of this behavior from depth 4 to 128 is closely analyzed Fig.~\ref{fig:app:behavior:huma-big}.
For \texttt{arm-binpick-hard} (Fig.~\ref{fig:emergent_behaviours} third row, and Fig.~\ref{fig:app:behavior:arm}) we observe at least four strategies: (1) a standard grasp, carry, release; (2) flinging the object; (3) batting it into a wall to project it; (4) flicking it from the floor. In all cases, the arm then moves to adjust the object position to match the goal.
Finally, Fig.~\ref{fig:app:behavior:arm} shows how the object is pushed in
\texttt{Arm-push-hard}.

\vspace{-0.2cm}
\subsection{Ablation studies}
\vspace{-0.2cm}
\label{sec:ablations}

\begin{wrapfigure}{r}{0.5\textwidth}
    \vspace{-0.9cm}
    \centering
    \includegraphics[width=0.5\textwidth]{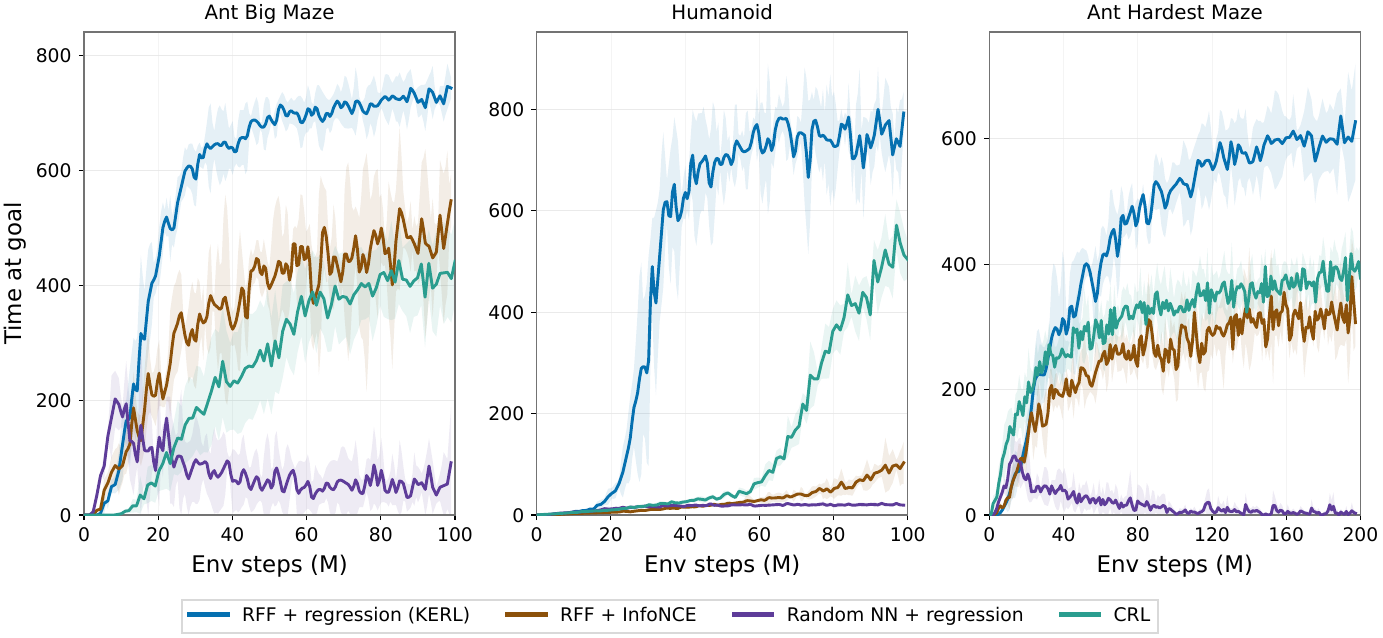}
    \vspace{-1.8em}
    \caption{\footnotesize \textbf{Both kernel targets and regression are needed.}
    \textbf{\kerl} regresses $\mu_\omega(s,a)$ onto fixed RFF $z(g)$.
    \textbf{\mbox{RFF + InfoNCE} } keeps these features but replaces regression with InfoNCE. \textbf{\mbox{Random NN + regression} } keeps regression but replaces $z(g)$ with the output of a frozen two-layer random network.
    \textbf{CRL} learns both state-action and goal encoders using InfoNCE.
    Additionally see Fig.~\ref{fig:crl_rff_humanoid_mazes}.}
    \label{fig:component_contribution}
    \vspace{-0.4cm}
\end{wrapfigure}

\textbf{Which components matter?}
\kerl's critic combines two components: fixed RFF targets and a squared-error regression loss.
To isolate their contributions, we ablate them one at a time, keeping everything else fixed (depth 16, MMD actor objective; Fig.~\ref{fig:component_contribution}).
Replacing the regression loss with InfoNCE lowers performance on all three tasks, most sharply on \texttt{humanoid}, and scores on par with or below CRL overall.
Replacing the RFF targets with the 1024-dimensional output of a frozen two-layer random network fails on all tasks: a fixed target with regression loss is not enough.
The gains appear when both components are combined.
\begin{wrapfigure}{r}{0.66\textwidth}
    \centering
    \vspace{-0.15cm}
    \includegraphics[height=0.265\textwidth]{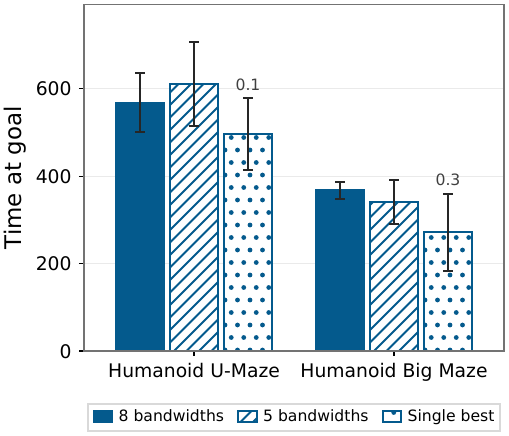}%
    \hfill
    \includegraphics[height=0.265\textwidth]{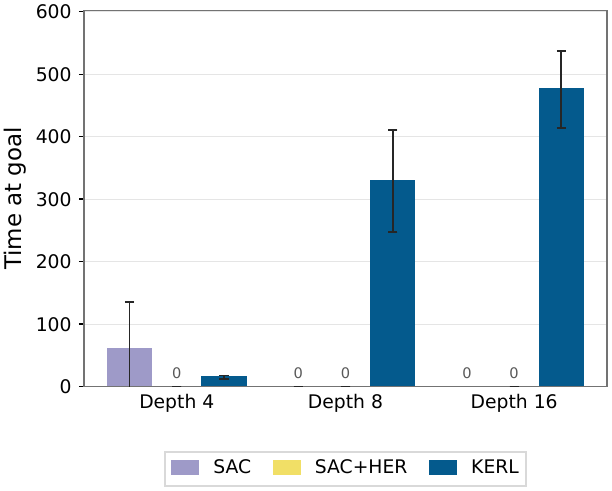}
    \vspace{-0.8em}
    \caption{\footnotesize \textbf{Left: bandwidth ablation} (depth 32), default 8, 5 finer, and best single bandwidth (written on top of the bar). \textbf{Right: SAC} and \textbf{SAC+HER} with the kernel reward $r_g$ (\texttt{humanoid-U-maze}).}
    \label{fig:bandwith_humanoid_main_text}
    \vspace{-0.3cm}
\end{wrapfigure}

\textbf{Why multiple bandwidths?}
We compare the default 8 bandwidths with (i) only its 5 finest $\{0.03,\dots,3\}$, and (ii) each single bandwidth $\sigma \in \{0.03, 0.1, 0.3, 1, 3\}$ (Fig.~\ref{fig:bandwith_humanoid_main_text}, left; App.~\ref{app:subsec:ablations}). The coarse scales matter for long detours: removing them lowers performance on \texttt{ant-hardest-maze} (Table~\ref{tab:bandwidth}), while the other tasks are unaffected or, on \texttt{humanoid-u-maze}, improve (569 to 611). In contrast, no single bandwidth matches the default multi-scale on any task, and the best one shifts from task to task (Figs.~\ref{fig:bandwidth_single} and \ref{fig:bandwidth_default_5_best}). 

\textbf{Is the kernel reward alone enough?}
Prop.~\ref{prop:qk_average_value} shows that \kerl implicitly values a dense reward $r_g$ induced by the multiscale kernel.
To test whether this reward alone explains the performance of \kerl, we train SAC and SAC+HER directly on $r_g$ on \texttt{humanoid-U-maze}, with \kerl's architecture at depths 4, 8 and 16 (Fig.~\ref{fig:bandwith_humanoid_main_text}, right). At depth 4, SAC on $r_g$ outperforms \kerl ($61$ vs.\ $15$), but it collapses to zero at depths 8 and 16, and SAC+HER fails at every depth. In contrast, \kerl improves steadily with depth, from $15$ at depth 4 to $476$ at depth 16.
This suggests that \kerl's gains are not explained by its implicit dense information alone.

\textbf{How robust is \kerl to its remaining choices?}
We vary the kernel family, the random feature construction, the number of frequencies $m$, and the actor metric on \texttt{arm-push-hard}, \texttt{humanoid}, and \texttt{ant-big-maze} (Fig.~\ref{fig:ablations} in App.~\ref{app:subsec:ablations}).
Performance is largely insensitive to the kernel family and the feature construction: Gaussian, Laplace, and Cauchy kernels perform similarly, as do the two RFF variants and random binning.
The number of frequencies, by contrast, shows a clear threshold: learning collapses on all three tasks at $m\in\{8,16\}$, consistent with Theorem~\ref{lem:rff_bounds} and Prop.~\ref{prop:misranking}. Above the threshold, performance is similar, with a modest advantage for larger $m$; we use $m=1024$, which adds little cost (App.~\ref{app:subsec:ablations}, Fig.~\ref{fig:depth_vs_number_frequencies_all}, studies $m$ jointly with depth).
 For the actor metric (Eq.~\ref{def:k_omega}), $\mathcal{K}^\omega_{\mathrm{MMD}}$ scores higher on \texttt{ant-big-maze} (780 vs.\ 612) and \texttt{humanoid} (799 vs.\ 735), but lower on \texttt{arm-push-hard} (563 vs.\ 659), so neither metric dominates on all tasks.
\vspace{-0.2cm}

\section{Conclusion}
\label{sec:conclusion}
\vspace{-0.2cm}
In this work, we precisely characterize the posterior-averaged goal occupancy measure underlying hindsight relabeling and use it to ground action evaluation.
The resulting method, \kerl, approximates its kernel mean embedding by regressing onto fixed random Fourier features.
For characteristic kernels, the ideal embedding uniquely determines this distribution; with finite features, we bound the probability of misranking two actions and approximation errors vanish asymptotically.
The learned representation can be used to illustrate which goals the critic expects.
On JaxGCRL, \kerl outperforms the scaled CRL and scaled SRL baselines on 7 of the 10 hardest tasks and solves the remaining standard tasks. On \texttt{humanoid-hardest-maze}, where both baselines reach 2, \kerl reaches a time-at-goal of 340 within 100 hours on one H100, and reaches 500 with depth 256 trained for 1.7B steps.
Our ablations attribute these gains to the combination of regression onto fixed random Fourier features and network depth scaling; reconstructions illustrate how deeper networks capture long-horizon outcomes.
Finally, visualizations of policy rollouts show how behaviors emerge and evolve as depth increases.

\textbf{Limitations and future work.} \kerl implicitly values a dense kernel reward (Prop.~\ref{prop:qk_average_value}); SAC trained on this reward does not reproduce \kerl's gains, and better understanding this property is an important direction.
Our finite-feature guarantee covers the exact embedding.
Measuring practical critic errors with different values of $m$ would help strengthen the theory.
Likewise, measuring reconstruction error of Alg~\ref{alg:eg_rigde} against ground-truth occupancies would better ground our illustrations.
Policy-improvement guarantees for the posterior-averaged actor update also remain open.
Finally, extending the evaluation beyond the current benchmarks to more challenging settings, such as highly stochastic dynamics, limited data and offline learning, is an exciting next step.

\newpage
\subsection*{AI use statement}

In this work, we used generative AI tools for:
\begin{itemize}
    \item Polish writing: we first wrote the paper by hand, including all sections and paragraphs. Then we used LLM feedback to polish the grammar and ensure idiomatic phrasing.
    \item Code to generate figures: we wrote the simulation script and the matplotlib plots for Fig.~\ref{fig:illustration-gcrl} by hand, then visually tuned them using LLM feedback. For the other figures, we used an LLM to adapt our scripts. 
    In particular, for the reconstruction figures (Figs.~\ref{fig:teaser}, \ref{fig:what_does_kerl_learn_ant}, \ref{fig:what_does_kerl_learn_appendix}, \ref{fig:what_does_kerl_learn_ant_u_maze_huma} and \ref{fig:what_does_kerl_learn_huma_zoom}), we first made the code to generate the distribution (see next point) and asked an LLM to adapt Brax's HTML visualizer to insert it. For the behavior figures (Figs.\ref{fig:emergent_behaviours}, \ref{fig:app:behavior:huma}, \ref{fig:app:behavior:huma-big}, and \ref{fig:app:behavior:arm}) we asked an LLM to search for interesting behaviors in our database of experiments. Then, specifically for the arm rollouts, we used an LLM to make a new viewer to better see trajectories.
    \item The implementation of Alg.~\ref{alg:kme_gcrl} was adapted by hand from prior work. For the implementation of Alg.~\ref{alg:eg_rigde}, we used an LLM to draft the exponentiated gradient part (less than 100 lines of code), and three authors reviewed it carefully.
    \item For the related work, we asked an LLM to suggest papers we were not aware of, and then read all the papers we cite and checked for plagiarism through a manual literature survey.
    \item We first proved a version of Theorem~\ref{lem:rff_bounds} by hand, which gave a larger constant. We then used an LLM to tighten it, mainly by tracking the constants through the chaining argument. We checked every step of the final proof and re-derived it by hand.
\end{itemize}

We did not use generative AI tools for ideation or experimentation. 
In particular: 
\begin{itemize}
    \item We did \textbf{not} use an LLM to generate ideas presented in this work, and we conducted the experiments manually.
   \item Likewise, we wrote all proofs ourselves, except for the sharper constant in the chaining argument of Theorem~\ref{lem:rff_bounds}, which we obtained with the help of an LLM and then re-derived by hand.
    \item As explained above, we did not use LLMs to draft sections of the paper.
\end{itemize}
\textit{Generating synthetic datasets} does not apply to this work. 

We take responsibility for the final content of this work, including text, claims, or artifacts produced with the aid of generative AI.

\subsection*{Reproducibility statement}

To ensure reproducibility, we share all needed technical and theoretical details.
All the hyperparameters used are listed explicitly throughout the paper and summarized in Table~\ref{appendix:tab:metaparams}. Algs.~\ref{alg:kme_gcrl} and \ref{alg:eg_rigde} are written explicitly in the main paper to help understand and implement the method.
Our code implementation is adapted from prior work and we make it open source
All our theoretical claims are proven in App.~\ref{sec:app:proofs}:
proof of Theorem~\ref{lem:rff_bounds} is in App.~\ref{app:uniform_convergence}, proof of Proposition~\ref{prop:misranking} is in App.~\ref{proof:misranking_cosine_sine}, proof of Prop.~\ref{prop:qk_average_value} is in App.~\ref{proof:qk_average_value}; the claim made about the state-wise average policy is detailed in App.~\ref{proof:state_wise_average_policy}, finally, the proof of Prop.~\ref{prop:recovering_rho} is in App.~\ref{proof:recovering_rho} along with the additional results in App.~\ref{proof:misranking_cosine_bias} for misranking error when using cosine-bias features. 

\subsection*{Acknowledgments}
We warmly thank Francis Bach and Michael Arbel for helpful discussions in the early stages of this project. We also thank the anonymous reviewers, whose questions substantially improved this work, and in particular Reviewer hztU, who suggested the misranking argument.
This work has received support from the French government, managed by the National Research Agency, under the France 2030 program with the references Organic Robotics Program (PEPR O2R) and “PR[AI]RIE-PSAI” (ANR-23-IACL-0008).
This research was funded, in part, by l’Agence Nationale de la Recherche (ANR), PEPR O2R - AS2 (ANR-22-EXOD-0006).
The European Union also supported this work through the ARTIFACT project (GA no. 101165695).
The Paris Île-de-France Région also supported this work in the frame of the DIM AI4IDF.
The authors gratefully acknowledge the support and resources provided by the CLEPS infrastructure at Inria Paris. This work was performed using HPC resources from the GENCI-IDRIS Jean-Zay cluster (Grant 2025-AD010616763,  Grant 2025-AD011017125 and Grant 2026-AD011014731R2).
Views and opinions expressed are those of the author(s) only and do not necessarily reflect those of the funding agencies.

\newpage

\bibliography{refs}
\bibliographystyle{iclr2027_conference}

\newpage
\appendix
\etocdepthtag.toc{mtappendix}
\etocsettagdepth{mtchapter}{none}
\etocsettagdepth{mtappendix}{subsection}
\etocsettocstyle{\section*{Appendix Content}}{}
\tableofcontents

\section{Related work}
\label{sec:app:related}
\textbf{Representation learning.}
Learning representations that facilitate value estimation and control has long been a central theme in reinforcement learning (RL). A large body of work combines an auxiliary representation-learning objective with a conventional RL objective, typically temporal-difference (TD) learning~\citep{annasamy2019towards, liang2015state, finn2016deep, guo2018neural, lange2010deep}. In goal-conditioned RL (GCRL), this paradigm is often combined with hindsight experience replay (HER) to alleviate sparse-reward challenges~\citep{andrychowicz2017hindsight, riedmiller2018learning, park2023hiql, ke2025conservative, park2026horizon, tiofack2026svl}. Other approaches learn models of the dynamics or reachability structure to guide goal-directed behavior~\citep{dosovitskiy2016learning, mendonca2021discovering, charlesworth2020plangan, zhu2021mapgo}. A distinct line of work formulates GCRL as a data-driven representation-learning problem rather than directly as reward maximization. In particular, Contrastive RL (CRL)~\citep{eysenbach2022contrastive} jointly learns goal-conditioned representations and control objectives through contrastive learning. \kerl belongs to this latter family in that its representation is itself tied directly to the control problem, rather than being learned through a separate auxiliary objective. However, unlike CRL, \kerl does not learn an arbitrary latent goal embedding. Instead, it explicitly represents the posterior-averaged goal-occupancy measure in a characteristic RKHS. This formulation yields a simple regression objective and makes the learned representation easier to inspect: a goal distribution consistent with the learned embedding can be reconstructed and visualized directly in goal space. This contrasts with the common practice of inspecting learned RL features through low-dimensional projections such as PCA or t-SNE~\citep{annasamy2019towards, eysenbach2022contrastive, such2018atari, wang2024investigating, wang20261000}, which can obscure information contained in the original representation.

\textbf{Successor representations and measures.}
\kerl is also related to successor representations and successor measures~\citep{dayan1993improving, barreto2017successor, blier2021learning, touati2021learning, touati2022does}. Successor methods encode the discounted distribution of future states or state-action pairs visited under a policy, and are commonly used to enable transfer or zero-shot adaptation across a family of reward functions~\citep{kulkarni2016deep, barreto2017successor, NEURIPS2020_12ffb096, agarwal2024proto}. In contrast, \kerl represents a posterior-averaged \emph{goal}-occupancy measure. It neither targets the future state-action visitation distribution nor seeks a universal representation for optimizing a class of downstream reward functions. Rather, its occupancy embedding constitutes both the learned representation and the learning objective for goal-conditioned control.

\textbf{Kernel methods in reinforcement learning.}
In parallel, kernel-based methods have been extensively studied in RL. Early work employed kernels for value-function approximation and kernelized TD~\citep{ormoneit2002kernel, engel2003bayes, engel2005reinforcement, xu2007kernel, taylor2009kernelized, barreto2011reinforcement, lever2015modelling, feng2020accountable}. Other work has considered policy optimization in RKHS~\citep{bagnell2003policy, vien2016policy, lever2015modelling, le2019importance, paternain2020stochastic}, used kernel assumptions to establish theoretical guarantees for RL algorithms~\citep{vien2016policy, NEURIPS2020_9fa04f87, yang2020provably}, used kernel-based metrics for distributional RL~\citep{nguyen2020distributional, nguyen2021distributional}, or represented MDP transition dynamics using kernel mean embeddings~\citep{grunewalder2012modelling, van2017non}.

\textbf{Kernel mean embeddings in \kerl.}
Our use of kernels differs from these approaches in two aspects. First, the kernel mean embedding is not merely a function approximator or an auxiliary tool for improving a standard RL objective: it directly represents the posterior-averaged goal-occupancy measure that defines \kerl's control objective. Second, \kerl uses random Fourier features to approximate the kernel embedding, retaining the relevant theoretical properties while practical and  scaling to high-dimensional observations and long-horizon control problems. This distinguishes \kerl from much of the earlier kernel-RL literature, which primarily emphasizes theoretical analysis or is evaluated in comparatively limited settings.

\textbf{Random features in reinforcement learning.}
More broadly, a variety of handcrafted, learned, and random features have been used in RL for linear value approximation, improved TD learning, exploration, and transfer~\citep{konidaris2011value, kulkarni2016deep, burda2018exploration, chen2023self}. Random Fourier features have also been used to mitigate spectral bias in TD learning~\citep{yang2022overcoming}. These methods are complementary to \kerl, which uses random features specifically to construct a scalable embedding of goal occupancy that can be inspected in goal space. Kernel methods have also been extensively explored in contextual and multi-armed bandits, where they support principled algorithms with regret guarantees~\citep{srinivas2009gaussian, valko2013finite, chowdhury2017kernelized, chowdhury2019online}; this setting is orthogonal to our focus.

\textbf{Scaling reinforcement learning.}
Finally, recent work has investigated whether scaling network capacity and data can substantially improve RL performance~\citep{farebrother2024stop, nauman2024bigger, lee2025simba}. While generic scaling often produces modest gains, several recent GCRL methods, including contrastive approaches~\citep{wang20261000, zhang2026ancre, swaminathandirection, osman2026self} and survival-based objectives~\citep{nguimatsia2026survival}-report notable improvements with increased scale. \kerl advances this direction by combining competitive scaling behavior with a representation that can be inspected directly in goal space. On the most challenging benchmarks, \kerl achieves substantial improvements, and reconstructions from its learned representation illustrate how increasing network depth can unlock goal-reaching capabilities.

\newpage

\section{Proof of paper results and additional results}
\label{sec:app:proofs}
The integral in Eq.~\ref{kme} is defined in the sense of Bochner~\citep{dinculeanu2000vector}, exists for bounded kernels by \citet[Lemma 3.1]{muandet2017kernel}.

\subsection{Proof of Proposition~\ref{prop:misranking}}
\label{proof:misranking_cosine_sine}
\begin{proof}
Let $\mathbb{P} = \rho^\pi(\cdot \mid s, a_1)$, $\mathbb{Q} = \rho^\pi(\cdot \mid s, a_2)$, $\varphi_\mathbb{P}(\omega) = \mathbb{E}_{X \sim \mathbb{P}}\bigl[e^{\mathrm{i}\omega^\top X}\bigr]$ and $\mathcal{H}$ the RKHS associated to $k$. We define de following expressions: 
\begin{align*}
c(\omega) &= \varphi_\mathbb{P}(\omega) - \varphi_\mathbb{Q}(\omega), 
& w(\omega) &= \varphi_\mathbb{P}(\omega) + \varphi_\mathbb{Q}(\omega) - 2e^{\mathrm{i}\omega^\top g}, \\[6pt]
u(\omega) &= \mathrm{Re}\big(c(\omega)\,e^{-\mathrm{i}\omega^\top g}\big), 
& t(\omega) &= -\mathrm{Re}\big(c(\omega)\,\overline{w}(\omega)\big).
\end{align*}
We have $|u(\omega)| \le |c(\omega)|$ and $|t(\omega)| \le |c(\omega)|\,|w(\omega)| \le 4|c(\omega)|$.

For probability measures $\mathbb{P}',\mathbb{Q}'$ on $\mathcal{G}$, we have
\begin{equation}\label{eq:pf-fubini}
\mathbb{E}_{\omega\sim\Lambda}\big[\varphi_{\mathbb{P}'}(\omega)\overline{\varphi_{\mathbb{Q}'}(\omega)}\big]=\iint k(x,y)\,d\mathbb{P}'(x)\,d\mathbb{Q}'(y)=\langle\mu_{\mathbb{P}'},\mu_{\mathbb{Q}'}\rangle_{\mathcal{H}}.
\end{equation}
Using Eq.~\ref{eq:pf-fubini} and the identity
$|c(\omega)|^2=|\varphi_\mathbb{P}(\omega)|^2+|\varphi_\mathbb{Q}(\omega)|^2-2\,\mathrm{Re}(\varphi_\mathbb{P}(\omega)\overline{\varphi_\mathbb{Q}(\omega)})$ yields $\mathbb{E}_{\omega\sim \Lambda}\left[|c(\omega)|^2\right]=D^2$.

Taking $\mathbb{Q}'=\delta_g$, \ Eq.~\ref{eq:pf-fubini} gives $\mathbb{E}_{\omega \sim \Lambda}\big[c(\omega)e^{-\mathrm{i}\omega^\top g}\big]=\Delta$, hence $\mathbb{E}_{\omega \sim \Lambda}[u(\omega)]=\Delta$.

Next, $\mathrm{Re}(c(\omega)\,\overline{w(\omega)})=|\varphi_\mathbb{P}(\omega)|^2-|\varphi_\mathbb{Q}(\omega)|^2-2u(\omega)$ and using Eq.\ref{eq:pf-fubini} again we have \mbox{$\mathbb{E}_{\omega\sim \Lambda}[t(\omega)]=-\|\mu_\mathbb{P}\|^2_\mathcal{H}+\|\mu_\mathbb{Q}\|^2_\mathcal{H}+2\Delta = \Delta_{\mathrm M}$}

Also note that
$$
\hat\Delta\!=\!\frac1m\sum_{i=1}^m\mathrm{Re}\big(c(\omega_i)e^{-\mathrm{i}\omega_i^\top g}\big)\!=\!\frac1m\sum_{i=1}^mu(\omega_i),\ 
\hat\Delta_{\mathrm M}\!=\!-\big\langle\hat\mu_P-\hat\mu_Q,\hat\mu_P+\hat\mu_Q-2z(g)\big\rangle\!=\!\frac1m\sum_{i=1}^mt(\omega_i)
$$

and $u(\omega_1),\dots,u(\omega_m)$ are i.i.d., same for $t(\omega_1),\dots,t(\omega_m)$. Using previous derivations, we have:
$$
\mathrm{Var}(\hat\Delta)=\frac{\mathbb{E}_{\omega\sim \Lambda}[u(\omega)^2]-\Delta^2}{m}\le\frac{D^2-\Delta^2}{m},\qquad
\mathrm{Var}(\hat\Delta_{\mathrm M})=\frac{\mathbb{E}_{\omega\sim \Lambda}[t(\omega)^2]-\Delta_{\mathrm M}^2}{m}\le\frac{16D^2-\Delta_{\mathrm M}^2}{m}.
$$
Since $\mathbb{E}_{\omega\sim \Lambda}[u(\omega)]^2\le\mathbb{E}_{\omega\sim \Lambda}[u(\omega)^2]$ and $\mathbb{E}_{\omega\sim \Lambda}[t(\omega)]^2\le\mathbb{E}_{\omega\sim \Lambda}[t(\omega)^2]$, this also gives $\Delta^2\le D^2$ and $\Delta_{\mathrm M}^2\le16D^2$, i.e.\ $\delta\in[0,1]$ and $\delta_{\mathrm M}\in[0,4]$.

\textbf{Misranking.}
Assuming  $\Delta>0$, otherwise we replace $u$ by $-u$, the $\sgn\hat\Delta\neq\sgn\Delta$ is the event $\{\hat\Delta-\Delta\le-\Delta\}$. Using Cantelli's inequality with $\tau=\Delta$ give
$$
\Pr\big(\sgn\hat\Delta\neq\sgn\Delta\big)\le\frac{(D^2-\Delta^2)/m}{(D^2-\Delta^2)/m+\Delta^2}=\frac{1-\delta^2}{1-\delta^2+m\delta^2},
$$
The same argument with $\hat\Delta_{\mathrm M}$, $\tau=|\Delta_{\mathrm M}|$ and $\mathrm{Var}(\hat\Delta_{\mathrm M})\le(16D^2-\Delta_{\mathrm M}^2)/m$ gives the second bound.

Finally, since $x\mapsto x/(x+m\delta^2)$ is nondecreasing and $1-\delta^2\le1$, the first bound is at most $1/(1+m\delta^2)$, which is at most $0.1$ when $m\delta^2\ge9$, i.e.\ when $\delta\ge3/\sqrt m$. If $\delta=1$, $\mathrm{Var}(\hat\Delta)\le0$, so $\hat\Delta=\mathbb{E}[\hat\Delta]=\Delta$ almost surely, for every $m$.
\end{proof}

\subsection{Misranking with sine–cosine features}
\label{misranking_cosine_bias}

\begin{proposition}[Misranking with cosine-bias features]\label{prop:misranking_cb}
Let $D$, $\Delta$, $\Delta_{\mathrm{M}}$, $\delta$ and $\delta_{\mathrm{M}}$ be as in Proposition~\ref{prop:misranking}, and let $\hat{\mathcal{K}}$ use instead $m$ cosine-bias features (Eq.~\ref{cosine_biais}), with RFF gaps $\hat\Delta,\hat\Delta_{\mathrm{M}}$.
If $\delta>0$ (resp.\ $\delta_{\mathrm{M}}>0$), then
\begin{equation}
\Pr\big(\sgn\hat\Delta\neq\sgn\Delta\big)\!\le\!\frac{3-2\delta^2}{3-2\delta^2+2m\delta^2},\ 
\Pr\big(\sgn\hat\Delta_{\mathrm{M}}\neq\sgn\Delta_{\mathrm{M}}\big)\!\le\!\frac{24-\delta_{\mathrm{M}}^2}{24-\delta_{\mathrm{M}}^2+m\delta_{\mathrm{M}}^2}
\end{equation}
In particular, a decision with $\delta\ge3.7/\sqrt m$ is misranked with probability at most $0.1$, but, unlike with \sincos features, $\mathrm{Var}(\hat\Delta)\ge D^2/(2m)$ for every decision.
\end{proposition}

\begin{proof}
    \label{proof:misranking_cosine_bias}  
We reuse the notation $c(\omega),w(\omega),u(\omega),t(\omega)$ and the identities of the previous proof. With cosine-bias features, $z(x)=\frac{1}{\sqrt m}\big(f_1(x),\dots,f_m(x)\big)$ with $f_i(x)=\sqrt2\cos(\omega_i^\top x+b_i)$, where \mbox{$b_i\sim\mathcal{U}[0,2\pi)$} are i.i.d.\ and independent of the $\omega_i$. Lets rewrite $c(\omega)=|c(\omega)|e^{\mathrm{i}\theta(\omega)}$ and \mbox{$w(\omega)=|w(\omega)|e^{\mathrm{i}\chi(\omega)}$}. Since $\mathbb{E}_{X\sim\mathbb{P}}[f_i(X)]=\sqrt2\,\mathrm{Re}\big(e^{\mathrm{i}b_i}\varphi_\mathbb{P}(\omega_i)\big)$, the $i$-th coordinates of $\sqrt m\,(\hat\mu_\mathbb{P}-\hat\mu_\mathbb{Q})$, $\sqrt m\,(\hat\mu_\mathbb{P}+\hat\mu_\mathbb{Q}-2z(g))$ and $\sqrt m\,z(g)$ are
$$
\sqrt2\,|c(\omega_i)|\cos(b_i+\theta(\omega_i)),\qquad \sqrt2\,|w(\omega_i)|\cos(b_i+\chi(\omega_i)),\qquad \sqrt2\cos(b_i+\omega_i^\top g),
$$
Using the identity $-\|a-z\|^2+\|b-z\|^2=-\langle a-b,a+b-2z\rangle$ as for \sincos{} features, we have $\hat\Delta=\frac1m\sum_{i=1}^m\xi_i$ and $\hat\Delta_{\mathrm M}=\frac1m\sum_{i=1}^m\eta_i$, with
\begin{align*}
\xi_i&=|c(\omega_i)|\big[\cos(\theta(\omega_i)-\omega_i^\top g)+\cos(2b_i+\theta(\omega_i)+\omega_i^\top g)\big],\\
\eta_i&=-|c(\omega_i)|\,|w(\omega_i)|\big[\cos(\theta(\omega_i)-\chi(\omega_i))+\cos(2b_i+\theta(\omega_i)+\chi(\omega_i))\big].
\end{align*}
The pairs $(\omega_i,b_i)$ are i.i.d., so the $\xi_i$ are i.i.d., and same for the $\eta_i$. Given $\omega_i$, the angle \mbox{$2b_i+\theta(\omega_i)+\omega_i^\top g$} is uniform modulo $2\pi$, so its cosine has mean $0$ and second moment $\frac12$; the same holds for $2b_i+\theta(\omega_i)+\chi(\omega_i)$. Since $|c(\omega)|\cos(\theta(\omega)-\omega^\top g)=\mathrm{Re}\big(c(\omega)\,e^{-\mathrm{i}\omega^\top g}\big)=u(\omega)$ and $|c(\omega)||w(\omega)|\cos(\theta(\omega)-\chi(\omega))=\mathrm{Re}(c(\omega)\overline{w(\omega)})=-t(\omega)$,
\begin{align*}
\mathbb{E}[\xi_i\mid\omega_i]&=u(\omega_i), & \mathrm{Var}(\xi_i\mid\omega_i)&=\tfrac12|c(\omega_i)|^2,\\
\mathbb{E}[\eta_i\mid\omega_i]&=t(\omega_i), & \mathrm{Var}(\eta_i\mid\omega_i)&=\tfrac12|c(\omega_i)|^2|w(\omega_i)|^2 .
\end{align*}
Hence $\mathbb{E}[\hat\Delta]=\mathbb{E}_{\omega\sim\Lambda}[u(\omega)]=\Delta$ and $\mathbb{E}[\hat\Delta_{\mathrm M}]=\mathbb{E}_{\omega\sim\Lambda}[t(\omega)]=\Delta_{\mathrm M}$, and the law of total variance, $\mathbb{E}_{\omega\sim\Lambda}[|c(\omega)|^2]=D^2$, $|w(\omega)|\le4$ and the bounds of App.~\ref{proof:misranking_cosine_sine} on $\mathrm{Var}_{\omega\sim\Lambda}(u(\omega))$ and $\mathrm{Var}_{\omega\sim\Lambda}(t(\omega))$ give
\begin{gather*}
\frac{D^2}{2m}\le\mathrm{Var}(\hat\Delta)=\frac{D^2/2+\mathrm{Var}_{\omega\sim\Lambda}(u(\omega))}{m}\le\frac{3D^2/2-\Delta^2}{m},\\
\mathrm{Var}(\hat\Delta_{\mathrm M})=\frac{\frac12\mathbb{E}_{\omega\sim\Lambda}\big[|c(\omega)|^2|w(\omega)|^2\big]+\mathrm{Var}_{\omega\sim\Lambda}(t(\omega))}{m}\le\frac{8D^2+16D^2-\Delta_{\mathrm M}^2}{m}=\frac{24D^2-\Delta_{\mathrm M}^2}{m}.
\end{gather*}

\textbf{Misranking.}
Cantelli's inequality, applied as in App.~\ref{proof:misranking_cosine_sine} with these variance bounds, gives
\begin{gather*}
\Pr\big(\sgn\hat\Delta\neq\sgn\Delta\big)\le\frac{(3D^2/2-\Delta^2)/m}{(3D^2/2-\Delta^2)/m+\Delta^2}=\frac{3-2\delta^2}{3-2\delta^2+2m\delta^2},\\
\Pr\big(\sgn\hat\Delta_{\mathrm M}\neq\sgn\Delta_{\mathrm M}\big)\le\frac{24-\delta_{\mathrm M}^2}{24-\delta_{\mathrm M}^2+m\delta_{\mathrm M}^2},
\end{gather*}
where $24-\delta_{\mathrm M}^2>0$ because $\delta_{\mathrm M}\le4$. Finally, the first bound is at most $3/(3+2m\delta^2)$, which is at most $0.1$ when $m\delta^2\ge13.5$, in particular when $\delta\ge3.7/\sqrt m$; and $\mathrm{Var}(\hat\Delta)\ge D^2/(2m)>0$ for every decision.
\end{proof}

\subsection{Proof of uniform convergence (theorem~\ref{lem:rff_bounds})}
\label{app:uniform_convergence}

\begin{proof}
Write $k(x,y)=\kappa(x-y)$ and let $\calt=\mathcal G-\mathcal G=\{g_1-g_2: g_1,g_2\in\mathcal G\}$,
\[
e(t)=\frac1m\sum_{i=1}^m\big(\cos(\omega_i^\top t)-\kappa(t)\big),\qquad Z=\sup_{t\in\calt}|e(t)|.
\]
Since $\hat k(x,y)-k(x,y)=e(x-y)$, we have $\big|\hat{\mathcal K}^{\pi(\cdot|\cdot)}(s,a,g)-\mathcal K^{\pi(\cdot|\cdot)}(s,a,g)\big|=\big|\mathbb E_{g^+\sim\rho^\pi(\cdot|s,a)}[e(g^+-g)]\big|\le Z$. Similarly, $\hat{\mathcal K}_{\mathrm{MMD}}^{\pi(\cdot|\cdot)}-\mathcal K_{\mathrm{MMD}}^{\pi(\cdot|\cdot)}=2\,\mathbb E_{g^+}[e(g^+-g)]-\mathbb E_{g_1,g_2}[e(g_1-g_2)]$ with $g_1,g_2\sim\rho^\pi(\cdot|s,a)$ independent, so this difference is at most $3Z$ in absolute value. At this stage, the results of \citet{szabo2019kernel} or \citet{sriperumbudur2015optimal} already give uniform convergence at the rate $O(m^{-1/2})$ of Theorem~\ref{lem:rff_bounds}, but with constants that are too large to be informative (Figure~\ref{fig:constants}). We close this gap with the tighter bound below.
\\

Let $\varepsilon=\frac{1}{64\sigma}$ and let $\mathcal S\subset\calt$ be $\varepsilon$-separated, i.e.\ $\|t-t'\|\ge\varepsilon$ for all distinct $t,t'\in\mathcal S$. The open balls $B(t,\varepsilon/2)$, $t\in\mathcal S$, are pairwise disjoint and contained in $B(0,|\mathcal G|+\varepsilon/2)$. Comparing volumes,
\begin{equation}\label{ineq:card1}
\mathrm{Card}(\mathcal S)\le\Big(1+\frac{2|\mathcal G|}{\varepsilon}\Big)^d .
\end{equation}
Let $\calt_1\subset\calt$ be an $\varepsilon$-separated set of maximum cardinality. By maximality, every $x\in\calt$ is at distance less than $\varepsilon$ from $\calt_1$, and by~\eqref{ineq:card1},
\begin{equation}\label{ineq:card2}
\log\big(2\,\mathrm{Card}(\calt_1)\big)\le\log2+d\log\big(1+128\,\sigma|\mathcal G|\big)=dL .
\end{equation}

For $t\in\calt_1$, the variables $X_i=\frac{\cos(\omega_i^\top t)-\kappa(t)}{m}$ are independent, centred and take values in $\big[\frac{-1-\kappa(t)}{m},\frac{1-\kappa(t)}{m}\big]$, an interval of length $2/m$. By Hoeffding's lemma \citep{rigollet2023high}, $\mathbb E[e^{\lambda X_i}]\le e^{\lambda^2/(2m^2)}$, hence
\[
\mathbb E\big[e^{\lambda e(t)}\big]\le e^{\lambda^2/(2m)}\qquad(\lambda\in\mathbb R).
\]
By the maximal inequality \citep[Theorem.~1.14]{rigollet2023high}, which does not require independence, and~\eqref{ineq:card2},
\begin{equation}\label{ineq:net}
\mathbb E\Big[\max_{t\in\calt_1}|e(t)|\Big]\le\sqrt{\frac{2\log\big(2\,\mathrm{Card}(\calt_1)\big)}{m}}\le\sqrt{\frac{2dL}{m}} .
\end{equation}

Enumerate $\calt_1$ and, for $x\in\calt$, let $q(x)$ be the first $t\in\calt_1$ with $\|x-t\|<\varepsilon$. The cells $\mathcal C_t=q^{-1}(t)\subset B(t,\varepsilon)$, $t\in\calt_1$, partition $\calt$, and $|e(x)|\le|e(q(x))|+|e(x)-e(q(x))|$, so
\begin{equation}\label{eq:split}
Z\le\max_{t\in\calt_1}|e(t)|+F,\qquad F:=\max_{t\in\calt_1}\sup_{x\in\mathcal C_t}|e(x)-e(t)| .
\end{equation}
For each $t\in\calt_1$, let $\mathcal D_t$ be a countable dense subset of $\mathcal C_t$. As $e$ is continuous, $F$ is a supremum over the countable set $\mathcal D=\bigcup_{t\in\calt_1}\mathcal D_t$. For $x\in\mathcal D$,
\[
e(x)-e(q(x))=\frac1m\sum_{i=1}^m\big(f_x(\omega_i)-\mathbb E[f_x(\omega_i)]\big),\qquad f_x(\omega)=\cos(\omega^\top x)-\cos(\omega^\top q(x)),
\]
and $(f_x)_{x\in\mathcal D}$ is a countable family of bounded measurable functions. The symmetrization trick \citep{van1996weak} gives
\begin{equation}\label{eq:sym}
\mathbb E[F]\le\frac{2}{\sqrt m}\,\mathbb E\Big[\sup_{x\in\mathcal D}|X_x|\Big],\qquad X_x=\frac1{\sqrt m}\sum_{i=1}^m\xi_i f_x(\omega_i),
\end{equation}
where $\xi_1,\dots,\xi_m$ are independent Rademacher signs, independent of the $\omega_i$.

From now on, we condition on $\omega_1,\dots,\omega_m$: only the signs are random, and we write $\mathbb E_\xi$. Let $\hat\sigma^2=\frac1m\sum_{i=1}^m\|\omega_i\|^2$. For $x,y\in\mathcal C_t$, $X_x-X_y=\frac1{\sqrt m}\sum_i\xi_ia_i$ with $a_i=\cos(\omega_i^\top x)-\cos(\omega_i^\top y)$ and $|a_i|\le\|\omega_i\|\,\|x-y\|$. Each $\xi_ia_i$ is centred with values in an interval of length $2|a_i|$, so by Hoeffding's lemma
\begin{equation}\label{eq:subg}
\mathbb E_\xi\big[e^{\lambda(X_x-X_y)}\big]\le\exp\Big(\frac{\lambda^2}{2m}\sum_{i=1}^m a_i^2\Big)\le\exp\Big(\frac{\lambda^2}{2}\,\hat\sigma^2\|x-y\|^2\Big),
\end{equation}
and $X_t=0$ for $t\in\calt_1$. We now bound $\sup_{\mathcal D}|X_x|$ by chaining \citep{dudley1967sizes}, keeping track of the constants. For $t\in\calt_1$ and $k\ge1$, let $\mathcal S_{t,k}\subset\mathcal C_t$ be a $\varepsilon2^{-k}$-separated subset of maximum cardinality, and $\mathcal S_{t,0}=\{t\}$. As for~\eqref{ineq:card1}, $\mathrm{Card}(\mathcal S_{t,k})\le(1+2^{k+1})^d$. For $s\in\mathcal S_{t,k}$, let $p(s)$ be a point of $\mathcal S_{t,k-1}$ with $\|s-p(s)\|<\varepsilon2^{1-k}$, and let $M_k=\max|X_s-X_{p(s)}|$ over $s\in\bigcup_t\mathcal S_{t,k}$. Following the chain $x\to s_K\to p(s_K)\to\dots\to t$ and letting $K\to\infty$ gives $\sup_{x\in\mathcal D}|X_x|\le\sum_{k\ge1}M_k$. At level $k$ there are at most $\mathrm{Card}(\calt_1)(1+2^{k+1})^d$ links, each of length less than $\varepsilon2^{1-k}$. So~\eqref{eq:subg}, the maximal inequality and~\eqref{ineq:card2} give
\[
\mathbb E_\xi[M_k]\le\hat\sigma\varepsilon2^{1-k}\sqrt{2dL+2d\log(1+2^{k+1})}\le\hat\sigma\varepsilon2^{1-k}\Big(\sqrt{2dL}+\sqrt{2d\log(1+2^{k+1})}\Big).
\]
Summing over $k$,
\[
\mathbb E_\xi\Big[\sup_{x\in\mathcal D}|X_x|\Big]\le\hat\sigma\varepsilon\big(2\sqrt{2dL}+c_0\sqrt{2d}\big),\qquad c_0=\sum_{k\ge1}2^{1-k}\sqrt{\log(1+2^{k+1})}\approx2.939 .
\]
Since $\mathbb E[\hat\sigma]\le(\mathbb E[\hat\sigma^2])^{1/2}=\sigma$ and $\varepsilon=\frac1{64\sigma}$, \eqref{eq:sym} gives
\[
\mathbb E[F]\le\frac{1}{\sqrt m}\Big(\frac1{16}\sqrt{2dL}+\frac{c_0}{32}\sqrt{2d}\Big)\le\frac{1}{\sqrt m}\Big(\frac1{16}\sqrt{2dL}+\frac1{10}\sqrt{2d}\Big).
\]
With~\eqref{eq:split} and~\eqref{ineq:net},
\begin{equation}\label{eq:EZ}
\mathbb E[Z]\le\frac{\frac{17}{16}\sqrt{2dL}+\frac1{10}\sqrt{2d}}{\sqrt m}.
\end{equation}

Replacing one $\omega_i$ changes every $e(t)$ by at most $2/m$, hence changes $Z$ by at most $2/m$. McDiarmid's inequality \citep{mcdiarmid1989method} gives $\Pr\big(Z\ge\mathbb E[Z]+\sqrt{2\tau/m}\big)\le e^{-\tau}$, which with~\eqref{eq:EZ} proves the first bound. For the MMD metric, let $W=\sup_{s,a,g}\big|\hat{\mathcal K}_{\mathrm{MMD}}^{\pi(\cdot|\cdot)}-\mathcal K_{\mathrm{MMD}}^{\pi(\cdot|\cdot)}\big|$. Then $\mathbb E[W]\le3\,\mathbb E[Z]$. Replacing one $\omega_i$ changes $W$ by at most $4/m$, since the two coordinates of $\hat\mu^\pi(s,a)-z(g)$ attached to $\omega_i$ contribute a term in $[0,4/m]$ to the squared norm. McDiarmid's inequality then gives $\Pr\big(W\ge\mathbb E[W]+2\sqrt{2\tau/m}\big)\le e^{-\tau}$, which proves the second bound.
\end{proof}

For cosine bias (Eq.~\ref{cosine_biais}) or random binning feature maps, uniform convergence follows from~\citet{sutherland2015error} and \citet{rahimi2007random} but at a rate of $\mathcal O(\sqrt{m^{-1}\log(m)})$.

\subsection{Proof of Proposition~\ref{prop:qk_average_value}}
\label{proof:qk_average_value}
\begin{proof}
By definition of the kernel mean embedding,
$$\begin{aligned}
\mathcal{K}^{\pi(\cdot \mid \cdot)}(s,a,g) &= \left\langle \mu_{\rho^\pi(\cdot\mid s,a)},\psi(g)\right\rangle_{\mathcal{H}} \\
&= \int_{\mathcal{G}} k(g^{+},g)\rho^\pi(g^{+}\mid s,a)dg^{+} \\
&= \int_{\mathcal{G}} k(g^{+},g)\left[ \int_{\mathcal{G}} \rho^{\pi(\cdot\mid\cdot,g^c)}(g^{+}\mid s,a) p^\pi(g^c\mid s,a)\,dg^c \right]dg^{+} \\
&= \int_{\mathcal{G}}\left[\int_{\mathcal{G}} k(g^{+},g) \rho^{\pi(\cdot\mid\cdot,g^c)}(g^{+}\mid s,a)dg^{+}\right] p^\pi(g^c\mid s,a)\,dg^c
\end{aligned}$$

Using the definition of the discounted goal occupancy measure induced by the policy $\pi(\cdot\mid\cdot,g^c)$,
$$\begin{aligned}
\int_{\mathcal{G}} k(g^{+},g) \rho^{\pi(\cdot\mid\cdot,g^c)}(g^{+}\mid s,a)dg^{+} &= (1-\gamma)\mathbb{E}_{\pi(\tau\mid g^c)} \left[\sum_{t=0}^{\infty} \gamma^t k(\varphi(s_t),g)\mid s_0=s,\ a_0=a \right] \\
&= Q_{r_g}^{\pi(\cdot\mid\cdot,g^c)}(s,a).
\end{aligned}$$

Therefore,
$$\mathcal{K}^{\pi(\cdot \mid \cdot)}(s,a,g) = \int_{\mathcal{G}} Q_{r_g}^{\pi(\cdot\mid\cdot,g^c)}(s,a)\, p^\pi(g^c\mid s,a)\;dg^c.$$
\end{proof}

\subsection{State-wise average policy}
\label{proof:state_wise_average_policy}
\begin{proof}
 Let us denote the state wise average policy by: \mbox{$\Tilde{\pi}(a\mid s)=\int_\mathcal{G} \pi(a\mid s, g^c)p^\pi(g^c\mid s)dg^c$} and suppose that $\Tilde{\pi}(a\mid s) >0$ for all $(s,a) \in \mathcal{S} \times \mathcal{A}$. We know that $\mathcal{K}^{\pi(\cdot \mid \cdot)}(\cdot, \cdot, g)$ is the state-action value function of $\Tilde{\pi}$ for the reward $r_g$ if and only if \mbox{$\mathcal{T}^{\Tilde{\pi}}\mathcal{K}^{\pi(\cdot \mid \cdot)}(s, a, g)=\mathcal{K}^{\pi(\cdot \mid \cdot)}(s, a, g)$ }for $(s,a)\in \mathcal{S}\times \mathcal{A}$. Using the identity $ \Tilde{\pi}(a \mid s)p^\pi(g^c\mid s,a)= \pi(a \mid s, g^c) p^\pi(g^c\mid s)$, we have: 
\begin{align*}
    \mathcal{T}^{\Tilde{\pi}}\mathcal{K}^{\pi(\cdot \mid \cdot)}(s, a, g)&= r_g(s) + \gamma \mathbb{E}_{s'\sim \mathcal P(\cdot \mid, s, a)}\left[\int_\mathcal{A} \Tilde{\pi}(a'\mid s') \mathcal{K}^{\pi(\cdot \mid \cdot)}(s', a', g) da'\right] \\
    & =r_g(s) + \gamma \mathbb{E}_{s'\sim \mathcal P(\cdot \mid, s, a)}\left[\int_\mathcal{A} \int_{\mathcal{G}} Q^{\pi(\cdot \mid \cdot, g^c)}_{r_g}(s', a') \Tilde{\pi}(a'\mid s') p^\pi(g^c \mid s', a') dg^c da' \right] \\
    & = r_g(s) + \gamma \mathbb{E}_{s'\sim \mathcal P(\cdot \mid, s, a)}\left[\int_\mathcal{A} \int_{\mathcal{G}} Q^{\pi(\cdot \mid \cdot, g^c)}_{r_g}(s', a') \pi(a'\mid s', g^c) p^\pi(g^c \mid s') dg^c da' \right]\\
    & = r_g(s) + \gamma \mathbb{E}_{s'\sim \mathcal P(\cdot \mid, s, a)}\left[\int_\mathcal{G} \left( \int_{\mathcal{A}} Q^{\pi(\cdot \mid \cdot, g^c)}_{r_g}(s', a') \pi(a'\mid s', g^c)  da' \right) p^\pi(g^c \mid s') dg^c \right] \\
    & = r_g(s) + \gamma \mathbb{E}_{s'\sim \mathcal P(\cdot \mid, s, a)}\left[\int_\mathcal{G}  V^{\pi(\cdot \mid \cdot, g^c)}_{r_g}(s') p^\pi(g^c \mid s') dg^c \right]
\end{align*}
Where $\mathcal P(\cdot \mid s,a)$ is the transition dynamics. And 
\begin{align*}
    \mathcal K^{\pi(\cdot \mid \cdot)}(s,a,g) &=\int_{\mathcal G} Q_{r_g}^{\pi(\cdot\mid\cdot,g^c)}(s,a)p^\pi(g^c\mid s,a)dg^c \\
    &= \int_{\mathcal G}\left(r_g(s) + \gamma \mathbb{E}_{s' \sim \mathcal P(\cdot \mid s,a )}\left[V_{r_g}^{\pi(\cdot\mid\cdot,g^c)}(s')\right]\right) p^\pi(g^c\mid s,a)dg^c \\
    & = r_g(s) + \gamma \mathbb{E}_{s' \sim \mathcal P(\cdot \mid s,a )} \left[\int_{\mathcal G}V_{r_g}^{\pi(\cdot\mid\cdot,g^c)}(s') p^\pi(g^c\mid s,a)dg^c \right]
\end{align*}

Therefore, $\mathcal K^{\pi(\cdot \mid \cdot)}(\cdot, \cdot, g)$ is the value function of $\Tilde{\pi}$ for the reward $r_g$ if and only if:
\begin{equation}
    \mathbb{E}_{s' \sim p(\cdot \mid s,a )} \left[\int_{\mathcal G}\left(p^\pi(g^c\mid s,a) - p^\pi(g^c \mid s') \right)V_{r_g}^{\pi(\cdot\mid\cdot,g^c)}(s')dg^c \right] =0
    \label{eq:condition_average}
\end{equation}
Equality \ref{eq:condition_average} is generally not satisfied unless we impose additional conditions, for example, a strong posterior-consistency condition, e.g $ p^\pi(g^c\mid s,a ) = p^\pi(g^c\mid s')$ for $\mathcal P(\cdot \mid s, a)-$almost every $s'$ in $\mathcal S$. That is, a policy for which the distributions of commanded goals that could lead to $(s,a)$ is the same as the one of commanded goals leading to $s'$. It is for instance not the case in the illustrative MDP, Fig.~\ref{fig:illustration-gcrl}.
\end{proof}

\label{tab:kernel-spectral-densities}
\subsection{Proof of Proposition~\ref{prop:recovering_rho}}
\label{proof:recovering_rho}
\begin{proof}
$\mathbf Z$ is a matrix where each column is the integral of the feature map \z over the partition $G_i$: $\mathbf Z=[\bar{\mathbf z}_1,\ldots,\bar{\mathbf z}_N]$, where $\bar{\mathbf z}_i=\frac{1}{\operatorname{vol}(\mathcal G_i)}\int_{\mathcal G_i}\mathbf z(g)\,\mathrm dg$

For $p\in\Delta_{N-1}=\{p\in\mathbb{R}_+^N:p^\top\mathbf 1=1\}$, lets
    $\rho_p=\sum_{i=1}^N
    \frac{p_i}{\operatorname{vol}(\mathcal G_i)}\mathbbm 1_{\mathcal G_i}
    \in\mathcal M_+^1(\mathcal G).$
Then
\begin{equation*}
    \hat\mu_{\rho_p}
    =\mathbb E_{g\sim\rho_p}[\mathbf z(g)]
    =\mathbf Zp, \quad \text{and}
    \qquad
    \operatorname{MMD}_{\hat k}\bigl(\rho_p,\rho^\pi(\cdot\mid s,a)\bigr)
    =\|\mathbf Zp-\hat\mu^\pi(s,a)\|_{\mathbb R^{m}}.
\end{equation*}
Since (the QP Alg.~\ref{alg:eg_rigde} solves)
$$
    \hat p^\pi(s,a)\in
    \underset{p\in\Delta_{N-1}}{\arg\min}
    \, \|\mathbf Z p-\hat\mu^\pi(s,a)\|_2^2,
$$
we have
\begin{equation}
    \hat\rho_h^\pi(\cdot\mid s,a)
    =\rho_{\hat p^\pi(s,a)}
    \in \underset{p\in\Delta_{N-1}}{\arg\min}
    \,
    \operatorname{MMD}_{\hat k}
    \bigl(\rho_p,\rho^\pi(\cdot\mid s,a)\bigr).
    \label{qp_mmd}
\end{equation}
Let
$$
    \epsilon_m=
    \sup_{g_1,g_2\in\mathcal G}
    \left|k(g_1,g_2)-\mathbf z(g_1)^\top\mathbf z(g_2)\right|,
    \qquad
    \Pi_h\rho^\pi(\cdot\mid s,a)
    =
    \sum_{i=1}^N
    \frac{\rho^\pi(\mathcal G_i\mid s,a)}
    {\operatorname{vol}(\mathcal G_i)}
    \mathbbm 1_{\mathcal G_i}.$$
Using $\left|\operatorname{MMD}_{k}(\mu,\nu)
    -\operatorname{MMD}_{\hat k}(\mu,\nu)\right|
    \leq 2\sqrt{\epsilon_m}$ (by developing the norm as in Sec.~\ref{app:uniform_convergence}) and by Eq.~\ref{qp_mmd} $\hat\rho_h^\pi(\cdot\mid s,a)$ minimizes the MMD with $\rho^\pi(\cdot\mid s,a)\bigr)$, so as a smaller one than $\Pi_h\rho^\pi(\cdot\mid s,a)$:
\begin{align*}
    \operatorname{MMD}_{k}
    \bigl(\hat\rho_h^\pi(\cdot\mid s,a),\rho^\pi(\cdot\mid s,a)\bigr)
    &\leq 2\sqrt{\epsilon_m}
    +\operatorname{MMD}_{\hat k}
    \bigl(\hat\rho_h^\pi(\cdot\mid s,a),\rho^\pi(\cdot\mid s,a)\bigr) \\
    &\leq 2\sqrt{\epsilon_m}
    +\operatorname{MMD}_{\hat k}
    \bigl(\Pi_h\rho^\pi(\cdot\mid s,a),\rho^\pi(\cdot\mid s,a)\bigr) \\
    &\leq 4\sqrt{\epsilon_m}
    +\operatorname{MMD}_{k}
    \bigl(\Pi_h\rho^\pi(\cdot\mid s,a),\rho^\pi(\cdot\mid s,a)\bigr),
\end{align*}
Let $ b^\pi_{(s,a)}(h)= \operatorname{MMD}_{k}
    \bigl(\Pi_h\rho^\pi(\cdot\mid s,a),\rho^\pi(\cdot\mid s,a)\bigr).$ It remains to show that $ b^\pi_{(s,a)}(h) \leq \sqrt{2\sup_{\|t\| \le h}\bigl(k(0)-k(t)\bigr)} \xrightarrow[h\to 0]{}0.$
    
Let $X\sim\rho^\pi(\cdot\mid s,a)$ and define $I\in\{1,\ldots,N\}$ by
$I=i$ whenever $X\in\mathcal G_i$. Conditionally on $I=i$, let $Y$ be
uniformly distributed on $\mathcal G_i$. Then
$Y\sim\Pi_h\rho^\pi(\cdot\mid s,a)$ and, since
$\operatorname{diam}(\mathcal G_i)\leq h$,
$$
    \|X-Y\|\leq h
    \qquad\text{almost surely}.
$$
Therefore,
\begin{align*}
    \bigl(b^\pi_{(s,a)}(h)\bigr)^2
    &= \left\|\mathbb E\bigl[\psi(X)-\psi(Y)\bigr]\right\|_{\mathcal H}^2 \\
    &\leq \mathbb E\left[
        \|\psi(X)-\psi(Y)\|_{\mathcal H}^2
    \right] \\
    &\leq \sup_{\|g_1-g_2\|\leq h}
        \|\psi(g_1)-\psi(g_2)\|_{\mathcal H}^2 \\
    &= 2\sup_{\|t\| \le h}\bigl(k(0)-k(t)\bigr).
\end{align*}
Consequently,
$$
    \operatorname{MMD}_{k}
    \bigl(\hat\rho^\pi(\cdot\mid s,a),\rho^\pi(\cdot\mid s,a)\bigr)
    \leq
    4\sqrt{\epsilon_m}
    +\sqrt{2\sup_{\|t\| \le h}\bigl(k(0)-k(t)\bigr)}.
$$
Finally, previous results (App.~\ref{app:uniform_convergence}) or the uniform convergence result for random Fourier features
\citep{sriperumbudur2015optimal,sutherland2015error,rahimi2007random}
yields $\epsilon_m\xrightarrow[m\to\infty]{\mathbb P}0,$
which concludes the proof.
\end{proof}

\textbf{Note:}  Most of the analysis in this work are stated for a continuous bounded goal space $\mathcal{G} \subset \mathbb{R}^d$, with $\operatorname{Vol}$ denoting the Lebesgue measure. But it can be extend to a discrete finite goal space by replacing the  Lebesgue measure by the counting measure i.e $\operatorname{Vol}(\mathcal{G}_i) := |\mathcal{G}_i|$,  \mbox{$\operatorname{diam}(\mathcal{G}_i)=\max_{g_1,g_2} \|g_1 - g_2\|$} and $\bar{\mathbf{z}}_i = \frac{1}{|\mathcal{G}_i|} \sum_{g \in \mathcal{G}_i}\bar{\mathbf{z}}(g)$.

\section{Method and implementation details}
\label{sec:app:details}
\subsection{Details about the kernels considered}
\label{app:subsec:kernels}

\begin{figure*}[h]
    \centering
    \begin{minipage}[t]{0.49\textwidth}
        \centering
        \includegraphics[width=\textwidth]{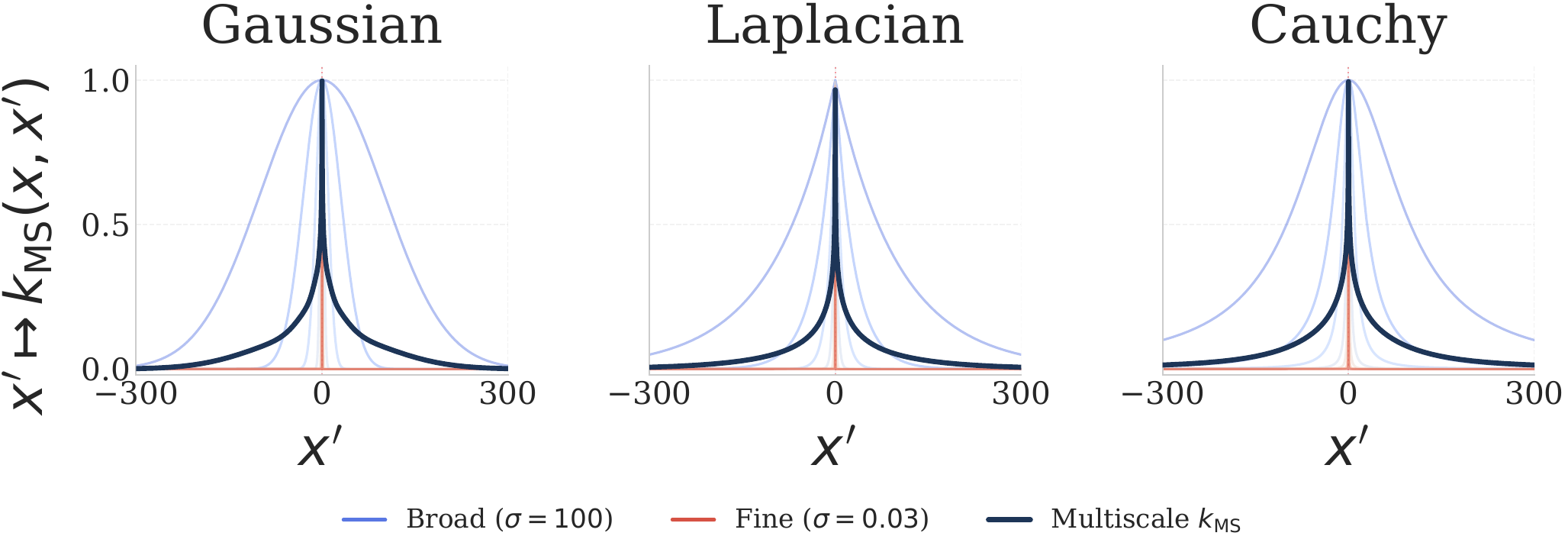}
    \end{minipage}
    \hfill
    \begin{minipage}[t]{0.49\textwidth}
        \centering
        \includegraphics[width=\textwidth]{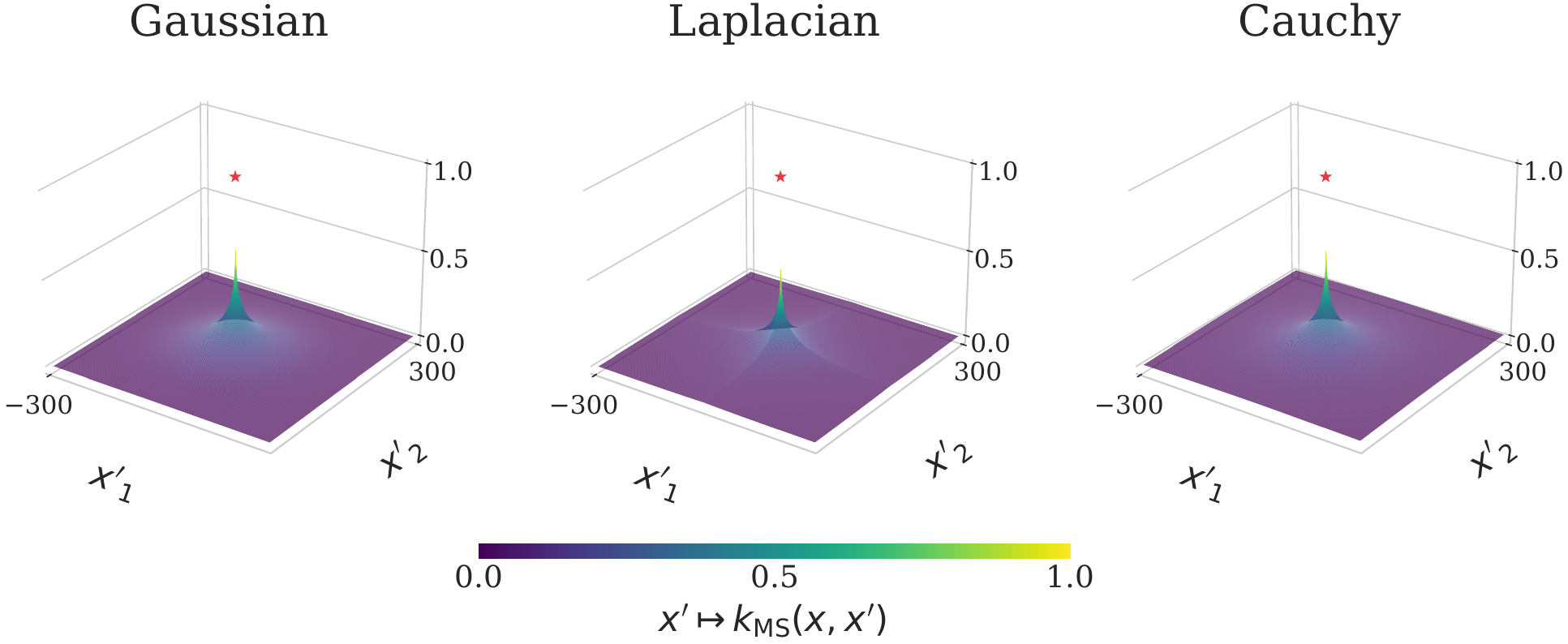}
    \end{minipage}
    \caption{\textbf{Multiscale kernels.} Gaussian, Laplacian, and Cauchy kernels mixed across 8 log-spaced bandwidths, from broad ($\sigma = 100$) to fine ($\sigma = 0.03$).
    \emph{Left:} 1D slices $x' \mapsto k_{\mathrm{MS}}(x,x')$ around a fixed point $x=0$.
    \emph{Right:} the corresponding 2D surfaces around $x=(0,0)$.}
    \label{fig:multiscale_kernels}
\end{figure*}

By default, we use the Gaussian kernel, and in the ablations (Figs.~\ref{fig:ablations}) we show that the Laplace and Cauchy ones yield similar performance.
These kernels and their spectral distributions are presented in Table~\ref{tab:kernel-spectral-densities}.
The default \textit{multiscale kernel} use \mbox{$B=\{\sigma_1,\ldots,\sigma_n\}=\{100.0, 30.0, 10.0, 3.0, 1.0, 0.3, 0.1, 0.03\}$}.
Fig.~\ref{fig:multiscale_kernels} plots the kernels considered.

\begin{table}[h]
\centering
\begin{threeparttable}
\caption{\textbf{Uni-scale kernel and their corresponding spectral density distribution}, more examples can be found in~\cite{quinonero2005unifying,rahimi2007random, gretton2009characteristic, kar2012random,pham2013fast, muandet2017kernel}.}
\label{app:tab:kernels}

\vspace{2mm}

\begin{tabularx}{\linewidth}{l Y Y}
\toprule
\textbf{Kernel} & $k(\mathbf{x},\mathbf{x}')$ & $\Lambda(\boldsymbol{\omega})$ \\
\midrule

\textbf{Gaussian} & 
$\exp\left(-\frac{\lVert\mathbf{x}-\mathbf{x}'\rVert_2^2}{2\sigma^2}\right), \;\sigma>0$ & 
$\frac{1}{(2\pi/\sigma^2)^{d/2}} \exp\left(-\frac{\sigma^2\lVert\boldsymbol{\omega}\rVert_2^2}{2}\right)$ \\[2ex]

\textbf{Laplace} & 
$\exp\left(-\frac{\lVert\mathbf{x}-\mathbf{x}'\rVert_1}{\sigma}\right), \;\sigma>0$ & 
$\prod_{i=1}^{d} \frac{\sigma}{\pi(1+\omega_i^2)}$ \\[2ex]

\textbf{Cauchy} & 
$\prod_{i=1}^{d} \frac{1}{1+(x_i-x_i')^2/\sigma}$ & 
$\exp\left(-\sigma\lVert\boldsymbol{\omega}\rVert_1\right)$ \\[2ex]

\bottomrule
\end{tabularx}
\label{tab:kernel-spectral-densities}
\end{threeparttable}
\end{table}

\subsection{Recovery algorithm details}
\label{app:subsec:recovering_rho}
We partition $\mathcal G$ into rectangular cells $\mathcal G_i$ with side lengths $\Delta_{i,1},\dots,\Delta_{i,d}$ and centres $c_i$, and set $\mathbf Z=[\bar{\mathbf z}_1,\ldots,\bar{\mathbf z}_N]$ with $\bar{\mathbf z}_i=\frac{1}{\operatorname{vol}(\mathcal G_i)}\int_{\mathcal G_i}\mathbf z(g)\,\mathrm dg$, computed analytically. For the cosine-bias features,
\begin{equation*}
\bar{\mathbf{z}}_i^l = \sqrt{\frac{2}{m}} \cos(\omega_l^\top c_i + b_l) \prod_{r=1}^d \operatorname{sinc} \left(\frac{\omega_l^r \Delta_{i,r}}{2}\right), \quad \text{where} \quad \operatorname{sinc}(x) = \begin{cases} 
\dfrac{\sin(x)}{x} & \text{for } x \neq 0 \\[8pt] 
1 & \text{for } x = 0 
\end{cases}
\end{equation*}
On the ant mazes, $\mathcal G$ is the 2-D $(x,y)$ maze, discretized with $\Delta_{i,x}=\Delta_{i,y}=0.01$.
On \texttt{humanoid-big-maze}, $\mathcal G=[-1,15]^2\times[0,2]$ includes the torso height $z$ and wall voxels, discretized with $\Delta_{i,x}=\Delta_{i,y}=0.16$ and $\Delta_{i,z}=0.04$ ($100\times100\times50$ voxels).
The ridge warm start uses $\lambda=10^{-3}\operatorname{tr}(\mathbf Z\mathbf Z^\top)/m$; Exponentiated Gradient then runs for $T=10^4$ iterations with step size $\eta=1/\max_i\|\bar{\mathbf z}_i\|^2$.

\vspace{-0.1cm}
\subsection{Computation time}
\vspace{-0.1cm}
\label{app:subsec:compute_time}
We ran our experiments on different GPUs depending on task requirements.
Specifically, for the \textit{humanoid} suite, where we ran our most extensive experiments, we used one NVIDIA H100.
On \texttt{humanoid} with depth 64, 100M training steps took $6.97$ hours for \kerl; on \texttt{humanoid-U-maze} 400M steps took $24.96$ hours; on 400M steps \texttt{humanoid-big-maze} took $27.33$ hours.
Ideally, these numbers could be compared to those reported in \citet[Table 3]{wang20261000} for scaled CRL ($10.99$h on \texttt{humanoid}, $46.74$h on \texttt{humanoid-U-maze}, and $50.33$h on \texttt{humanoid-big-maze}), but we did not find any reference to the GPU used.
The only controlled comparison we can make is using the experiments we ran on \texttt{humanoid-hardest-maze} at depth 128: \kerl took an average of $12.90$h per 100M steps, while scaled CRL took $18.92$h, so \kerl was $1.46\times$ faster.
This empirical ratio matches the theory: at each training iteration, CRL and \kerl collect the same number of transitions using the simulator, and then \kerl trains 2 neural networks ($\mu_\omega$ and $\pi_\theta$) compared to 3 for CRL \citet[$\phi$, $\psi$, $\pi_\theta$]{eysenbach2022contrastive}.
$$
\frac{\textit{time CRL}}{\textit{time \kerl}} \sim 
\frac{3 + \textit{data collection}}{2 + \textit{data collection}}
$$

\subsection{Implicit reward for baseline}
\begin{table}[h]
\centering
\small
\setlength{\tabcolsep}{4pt}
\renewcommand{\arraystretch}{1.35}
\resizebox{\linewidth}{!}{%
\begin{tabular}{l|ccccc}
\toprule
 & \textbf{KERL (ours)} & \textbf{CRL} & \textbf{SRL} & \textbf{SAC+HER} & \textbf{SAC (dense)} \\
\midrule
\textbf{(Implicit) reward} &
$(1-\gamma)\,\displaystyle k_{MS}(\varphi(s'),g)$ &
$(1-\gamma)\,p\big(\varphi(s') = g \mid s,a\big)$ &
$-\mathbf{1}_{\{\|\varphi(s') - g\| > \epsilon\}}$ &
$-\mathbf{1}_{\{\|\varphi(s') - g\| > \epsilon\}}$ &
$-\|\varphi(s') - g\|_2 + r_{\text{alive}} - c\,\|a\|_2^2$ \\
\bottomrule
\end{tabular}}
\caption{\textbf{Implicit reward $r(s,a)$ of each method.} $s' \sim \mathcal{P}(\cdot \mid s,a)$ and $\epsilon$ is the tolerance defined by the environment. SAC (dense) uses the environment's dense reward without HER; on the humanoid mazes, $r_{\text{alive}} = 5$ is paid at every step until the humanoid falls, which ends the episode, and $c = 0.1$.}
\label{tab:implicit_rewards}
\end{table}

\vspace{-0.1cm}
\subsection{Hyperparameters}
\vspace{-0.1cm}
Except when explicitly stated otherwise, we kept all hyperparameters fixed at the default values introduced throughout the paper and summarized in Table~\ref{appendix:tab:metaparams}.

\label{app:subsec:hparams}
\begin{table*}[h]
\centering
\caption{\textbf{Summary of \kerl hyperparameters used in all experiments}, as listed throughout the paper (regular text) or kept as in \citet[Table 7]{wang20261000} (texttt style).}
\label{appendix:tab:metaparams}
    \begin{adjustbox}{max width=0.9\linewidth}
    \begin{tabular}{l l}
        \toprule
        \textbf{Hyperparameter} & \textbf{Value} \\
        \midrule
        Training timesteps & 100M-800M (depending on the task) \\
        Network depth & 4-128 (depending on the experiment) \\
        Network width & 256 (ablation: 181, 362, 512, 724)\\
        Kernel $k$ & Gaussian (ablation: Laplace, Cauchy)\\
        Random features \z & Cosine bias (ablation: \sincos, random binning) \\
        Multiscale bandwidths $B$ & $\{100.0, 30.0, 10.0, 3.0, 1.0, 0.3, 0.1, 0.03\}$ (except for ablation)\\
        Number of frequencies $m$ \hspace{3em} & 1024 (ablation: 8, 16, 64, 256) \\
        Actor objectif & $\mathcal K^\omega_{\operatorname{MMD}}$ (ablation: $\mathcal K^\omega$)\\
        \texttt{entropy\_param} & 0.5 \\
        \texttt{update-to-data (UTD) ratio} & 1:40\\
        \texttt{max\_replay\_size} & 10,000\\
        \texttt{min\_replay\_size} & 1,000 \\
        \texttt{episode\_length} & 1,000 \\
        \texttt{discounting} $\gamma$ & 0.99 \\
        \texttt{num\_envs} & 512 \\
        \texttt{batch\_size} & 512 \\
        \texttt{policy\_lr} & 3e-4\\
        \texttt{critic\_lr} & 3e-4\\
        \bottomrule
    \end{tabular}
    \end{adjustbox}
\end{table*}
\vspace{-0.1cm}
\subsection{Details about the illustrative figure}
\vspace{-0.2cm}
\label{app:subsec:details_figure}
To generate Fig.~\ref{fig:illustration-gcrl}, we simulated the described MDP and used 10.000 state-action pairs matching the given $(s,a_i)$ (difference under 0.0001) to plot the goals that follow.
The plots take 1 minute to generate on a regular computer.
For these plots (but not for Prop.~\ref{prop:qk_average_value} nor the rest of the paper), the value functions $V_g^{\pi(\cdot \mid \cdot, g)}$ and $Q_g^{\pi(\cdot  \mid \cdot, g)}$ are defined by:
\begin{equation}
    V_g^{\pi(\cdot \mid \cdot, g)}(s) = \mathbb E_{\pi(\cdot \mid \cdot, g)} \left[\sum_{t=0}^\infty \gamma^t r_{g}(s_t) \mid s_0=s\right]
\end{equation}
\begin{equation}
    Q_g^{\pi(\cdot \mid \cdot, g)}(s,a) = \mathbb E_{\pi(\cdot \mid \cdot, g)} \left[\sum_{t=0}^\infty \gamma^t r_{g}(s_t) \mid s_0=s, a_0=a\right]
\end{equation}
with
\begin{equation*}
    r_{g}(s) \!=\! \mathbf{1}_{\{\|s - g\|_2 \leq \varepsilon \}}.
\end{equation*}
Panels~\ref{illus:v}, \ref{illus:q1} and \ref{illus:q2} illustrate these quantities for $\pi = \pidag$ and $g=g^*$.

\section{Illustration with a tabular goal-conditioned MDP}
\label{sec:app:tabular}

This section illustrates the quantities we have introduced in Sec.~\ref{sec:GCRL} and used in the paper, using a small stochastic goal-conditioned MDP where we compute all distributions and values exactly via linear algebra. The example emphasizes that $Q^\pi(\bar s,\bar a,\cdot)$ and $\rho^\pi(\cdot\mid\bar s,\bar a)$ are different objects: the former is a goal-indexed value function under a fixed commanded goal, whereas the latter is a probability distribution over future achieved goals after marginalizing the unknown commanded goal. To lighten notation, we write $h$ for the commanded goal $g^c$.

\paragraph{Environment.}
We consider a $5\times5$ obstacle-free grid. Every cell is both a state and a possible commanded or achieved goal:
\begin{equation*}
\mathcal S=\mathcal G,\qquad |\mathcal S|=|\mathcal G|=25.
\end{equation*}
The achieved-goal map is the identity,
\begin{equation*}
\varphi(s)=s.
\end{equation*}
The action set is
\begin{equation*}
\mathcal A=
\{\mathrm{Up},\mathrm{Right},\mathrm{Down},\mathrm{Left},\mathrm{Stay}\}.
\end{equation*}
Both the initial-state distribution and the commanded-goal prior are uniform: $p_0(s)=p_g(h)=\frac{1}{25}.
$

The dynamics are stochastic with reflecting boundaries. For a directional action, the intended displacement is executed with probability $1-\varepsilon$, and each perpendicular displacement is executed with probability $\varepsilon/2$. In the experiments, $\varepsilon=0.2.$
For the action $\mathrm{Stay}$, the agent remains in place with probability $1-\varepsilon$ and executes each of the four directional displacements with
probability $\varepsilon/4$. Any displacement leaving the grid is reflected, i.e., the agent remains in its current state. We denote the resulting dynamics by $P(s'\mid s,a).$ The discount factor is set to $\gamma=0.9.$

\textbf{Goal-conditioned policy families.}
The optimal policy family is computed separately for every commanded goal $h\in\mathcal G$ by value iteration for the goal-reaching reward. At every state, it is uniform over all maximizing actions:
$$
\pi^\star(a\mid s, h)=
\frac{
\mathbf 1\!\left\{
a\in\arg\max_{b\in\mathcal A}Q^\star(s,b,h)
\right\}
}{\left|\arg\max_{b\in\mathcal A}Q^\star(s,b, h)\right|}.$$
Thus, the optimal policy is deterministic whenever the maximizing action is unique and stochastic only at ties. We also consider a suboptimal stochastic family obtained by mixing the optimal policy with the uniform action distribution:
\begin{equation*}
\pi^{\mathrm{sub}}(a\mid s, h)
=
(1-\eta)\pi^\star(a\mid s,h)
+
\frac{\eta}{|\mathcal A|},
\qquad
\eta=0.2.
\end{equation*}

\textbf{Policy-induced transition matrix.}
For a fixed commanded goal $h$, the Markov transition matrix induced by
$\pi(\cdot\mid\cdot,h)$ is
$$
P_h^\pi(s,s') = \sum_{a\in\mathcal A} \pi(a\mid s,h)P(s'\mid s,a).
$$
All distributions below are represented as row vectors. Since the state space is finite and $\gamma<1$, the discounted resolvent $(I-\gamma P_h^\pi)^{-1}$ exists.

\paragraph{}{Discounted state occupancy.}
Conditional on the commanded goal $H=h$, define the normalized discounted
state occupancy
\begin{equation*}
d_h^\pi(x)
=
(1-\gamma)
\sum_{t=0}^{\infty}
\gamma^t
p_t^{\pi(\cdot \mid \cdot, h)}(
s_t=x).
\end{equation*}
It is a probability distribution over states and satisfies
\begin{equation*}
d_h^\pi
=
(1-\gamma)p_0
(I-\gamma P_h^\pi)^{-1}.
\end{equation*}
The corresponding discounted state-action occupancy is
\begin{equation*}
d_h^\pi(x,a) = d_h^\pi(x)\pi(a\mid x, h).
\end{equation*}

\textbf{Posterior over commanded goals.}
Conditioning on the observed pair $(\bar s,\bar a)$ gives
$$
p^\pi(h\mid\bar s,\bar a)
= \frac{ p_g(h)\, d_h^\pi(\bar s)\,
\pi(\bar a\mid\bar s, h)
}{\sum_{\tilde h\in\mathcal G} p_g(\tilde h)\, d_{\tilde h}^\pi(\bar s)\, \pi(\bar a\mid\bar s, \tilde h)}.
$$
\textbf{Conditional future-goal distribution.}
After taking the observed action $\bar a$ once at $\bar s$, the policy subsequently follows $\pi(\cdot\mid \cdot,h)$. Let $P_{\bar a}(\bar s,\cdot)$
denote the row of the environment transition matrix corresponding to tacking $\bar a$ at $\bar s$. The normalized discounted future-state distribution,
conditional on $H=h$, is
\begin{equation*}
\rho^{\pi(\cdot \mid \cdot, h)}(\cdot\mid\bar s,\bar a) = (1-\gamma) P_{\bar a}(\bar s,\cdot)(I-\gamma P_h^\pi)^{-1}.
\end{equation*}
\begin{figure*}[t]
    \centering
    \includegraphics[width=\textwidth]{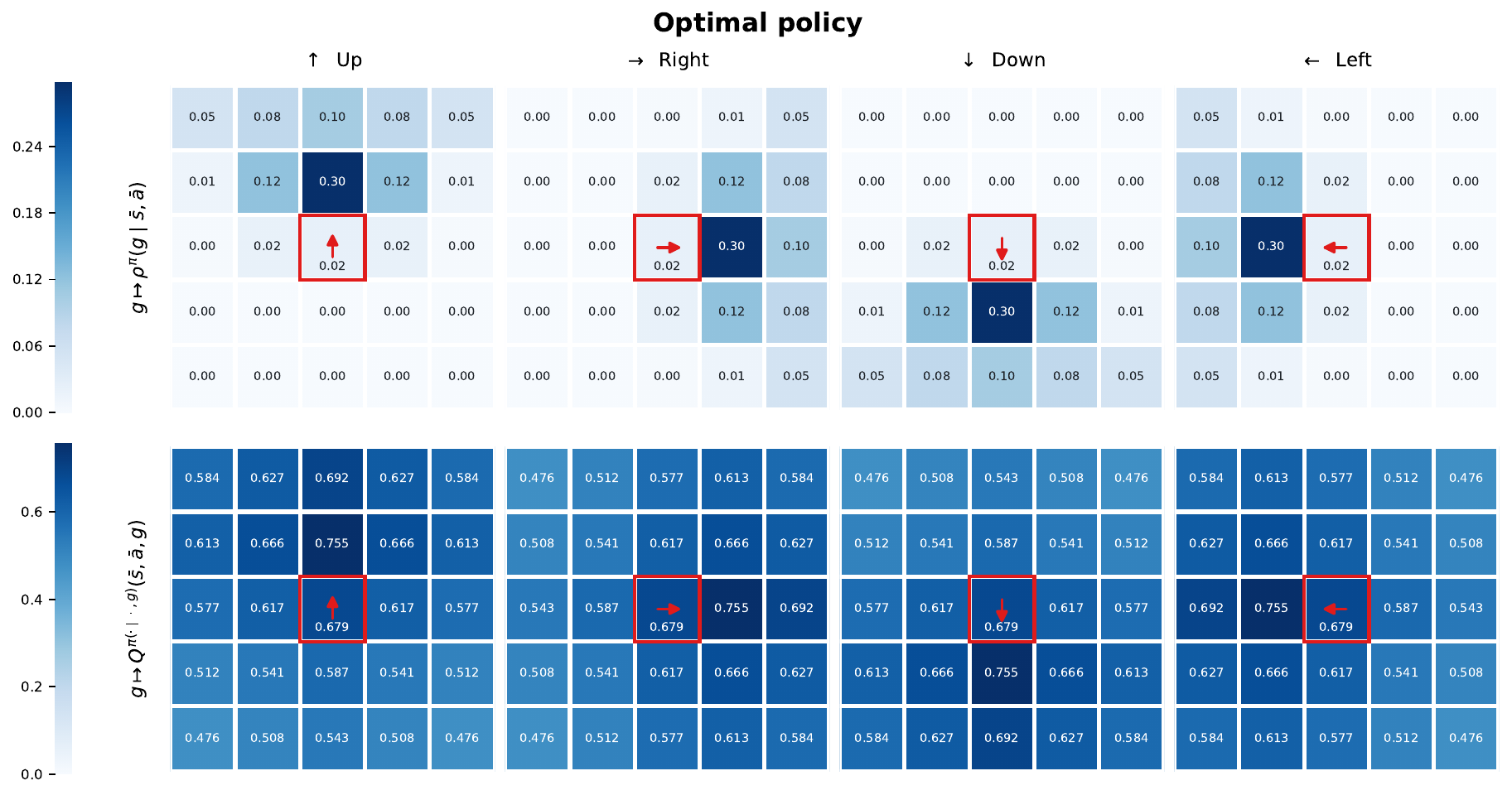}
    \caption{
    \textbf{
    }}
    \label{fig:illustration-tabular}
\end{figure*}
\begin{figure*}[t]
    \centering
    \includegraphics[width=\textwidth]{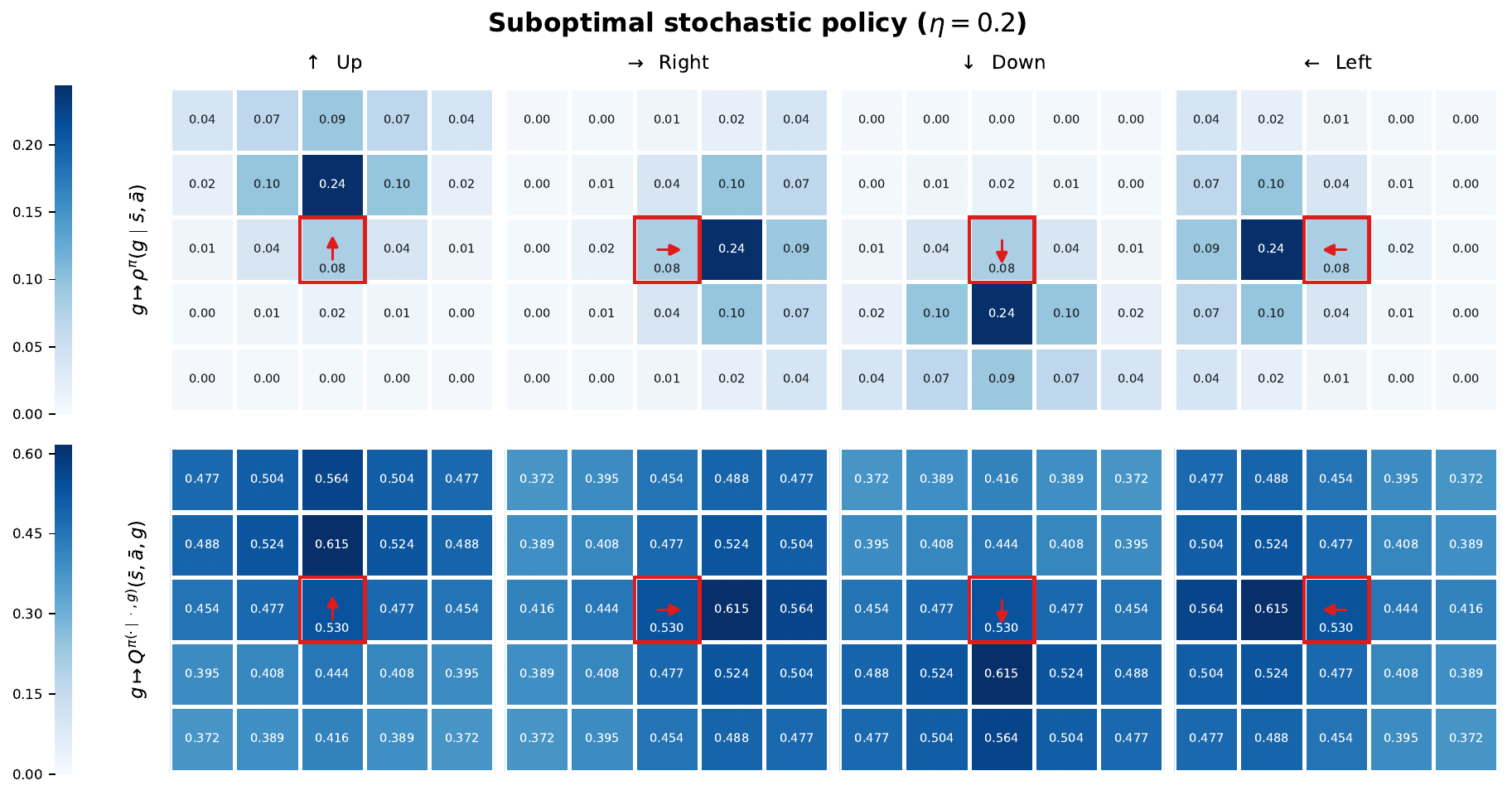}
    \caption{
    \textbf{
    }}
    \label{fig:illustration-tabular-stochastic}
\end{figure*}
\textbf{Posterior-averaged future-goal distribution.}
The central distributional quantity marginalizes the unknown commanded goal:
\begin{equation*}
\rho^\pi(g\mid\bar s,\bar a) = \sum_{h\in\mathcal G}
p^\pi(h\mid\bar s,\bar a)\,
\rho^{\pi(\cdot \mid \cdot, h)}(g\mid\bar s,\bar a).
\end{equation*}
Equivalently,
\begin{equation*}
\rho^\pi(\cdot\mid\bar s,\bar a)
=
\sum_{h\in\mathcal G}
p^\pi(h\mid\bar s,\bar a)\,
\rho_h^\pi(\cdot\mid\bar s,\bar a).
\end{equation*}
Thus $\rho^\pi(\cdot\mid\bar s,\bar a)$ is a probability distribution over
future achieved goals, obtained by averaging future occupancies under the
posterior distribution of commanded goals.

\paragraph{Goal-conditioned value.} The goal-conditioned value uses the reward $r_g(s,a,s')=(1-\gamma)\mathbf 1\{s'=g\}.$
$$
Q^{\pi(\cdot \mid \cdot,g)}(\bar s,\bar a,g) = \sum_{s'} P(s'\mid\bar s,\bar a) \left[ (1-\gamma)\mathbf 1\{s'=g\} +
\gamma V_g^\pi(s') \right],
$$
where
\begin{equation*}
V_g^\pi
=
r_g^\pi+\gamma P_g^\pi V_g^\pi.
\end{equation*}
With this reward normalization, the value is exactly the diagonal element of the conditional future-goal distribution:
$$Q^{\pi(\cdot \mid \cdot,g)}(\bar s,\bar a,g)=\rho_g^\pi(g\mid\bar s,\bar a).$$
This identity makes the distinction between $Q^\pi$ and $\rho^\pi$ explicit.
For each $g$, $Q^\pi(\bar s,\bar a,g)$ evaluates the discounted occupancy of
$g$ when $g$ is itself the commanded goal. In contrast,
\begin{equation*}
\rho^\pi(g\mid\bar s,\bar a)
=
\sum_{h\in\mathcal G}
p^\pi(h\mid\bar s,\bar a)\,
\rho_h^\pi(g\mid\bar s,\bar a)
\end{equation*}
aggregates occupancy at $g$ over all possible commanded goals $h$. Hence
$\rho^\pi$ includes both occupancy generated while pursuing $g$ and occupancy
generated while pursuing other goals whose trajectories visit $g$. The figures display, for each observed directional action,
\begin{equation*}
g\mapsto\rho^\pi(g\mid\bar s,\bar a),\qquad
g\mapsto Q^\pi(\bar s,\bar a,g),
\end{equation*}
for the optimal and suboptimal policy families.

\section{Additional results}
\label{sec:app:results}
\vspace{-0.2cm}
\subsection{Results on other environments and comparison to more methods}

\newcommand{\ablw}{0.235\textwidth}
\newcommand{\ablwfirst}{0.273\textwidth}   %
\newcommand{\ablplot}[2][\ablw]{\includegraphics[width=#1]{figures/ablations/#2.pdf}}

\label{app:subsec:more_methods}
\vspace{-0.2cm}
To position \kerl as broadly as possible, we compare it against recent GCRL methods we found that report time-at-goal on JaxGCRL tasks. As running all of them ourselves was not feasible, Tab.~\ref{tab:all_methods} reports the scores published in the original papers. Plain values are read directly from tables. Values marked with $\sim$ are estimated from the published learning curves by averaging over the last five epochs, the same protocol we use for \kerl. Tasks on which a method was not evaluated are marked as ``\nr''. 
\begin{table}[h]
    \centering
    \caption{\textbf{ Time-at-goal comparison with published GCRL methods on JaxGCRL.} Plain values are taken from tables of the original papers, $\sim$ values are estimated from their learning curves and \nr{}~tasks not reported.}
    \label{tab:all_methods}
    \resizebox{\textwidth}{!}{%
    \begin{tabular}{@{}lccccccccc@{}}
        \toprule
        Task & SAC & SAC+HER & Scaled CRL & ANCRe & CRL+AC & Safe-CRL & DCP & SRL & \kerl \\
        \midrule
        \texttt{ant-u4-maze}           & \est{0}   & \est{20}  & 286      & \nr       & \nr      & \nr & \nr & \est{800}          & 778  \\
        \texttt{ant-u5-maze}           & \est{0}   & \est{80}  & 61       & \nr       & \nr      & \nr & \nr & \est{800}          & 692  \\
        \texttt{ant-big-maze}          & 0         & 84        & 441      & \est{500} & \est{350} & 371 & 115 & \est{790}         & 780 \\
        \texttt{ant-hardest-maze}      & \est{10}  & \est{120} & 387      & \nr       & \est{200} & \nr & 63  & \est{760} & 665 \\
        \midrule
        \texttt{arm-push-easy}         & 428       & 423       & 762      & \nr       & \nr      & \nr & 298 & \est{850}          & 935  \\
        \texttt{arm-push-hard}         & \est{260} & \est{175} & 410      & \est{550} & \nr      & \nr & 281 & \est{220}          &  544 \\
        \texttt{arm-binpick-hard}      & \est{15}  & \est{25}  & 219      & \est{250} & \nr      & \nr & \nr & \est{150}          & 534 \\
        \midrule
        \texttt{humanoid}              & 358       & 390       & 649      & \est{700} & \est{10} & 266 & \nr & \est{500}          & 799 \\
        \texttt{humanoid-U-maze}       & \est{250} & \est{0}   & 159      & \nr       & \est{5}  & 200 & 4   & \est{220}          & 516 \\
        \texttt{humanoid-big-maze}     & \est{175} & \est{75}  & 59       & \nr       & \est{0}  & \nr & \nr & \est{50}           & 400 \\
        \texttt{humanoid-hardest-maze} & \nr       & \nr       & 2  & \nr       & \est{0}  & \nr & \nr & 2            & 340 \\
        \bottomrule
    \end{tabular}%
    }
\end{table}

\paragraph{Sources.} We get the scores for SAC, SAC+HER, and scaled CRL from \citet{wang20261000}.
The remaining baselines are ANCRe~\citep{zhang2026ancre}, CRL with action chunking~\citep[CRL+AC]{korniak2026stepstimelearningrepresentations}, Safe-CRL~\citep{li2026arrivesurvivescalingsafe}, direction-conditioned policies~\citep[DCP]{k2026directionconditioned} and scaled SRL~\citep{nguimatsia2026survival}.

\paragraph{Methods not included.} 
\citet{wang20261000} also report TD3+HER, GCSL, and GCBC but we omit them in the table since they are evaluated at a reasonable depth 64 on only three of our tasks. 
Several related methods are evaluated on JaxGCRL or similar environments but report metrics that are not comparable to time-at-goal. Contrastive PPO~\citep{osman2026self}, DISCOVER~\citep{diaz2025discover} and normalizing-flow policies~\citep{ghugare2025normalizing} report success rates, \citet{myers2025horizon} use modified Ant and Humanoid mazes, and CompleteP~\citep{lee2026completep} focuses on scaling PPO, mostly with dense rewards.

\subsection{Full comparison results}
\label{app:subsec:full_results}

\begin{figure*}[h]
    \centering
    \includegraphics[width=0.99\textwidth]{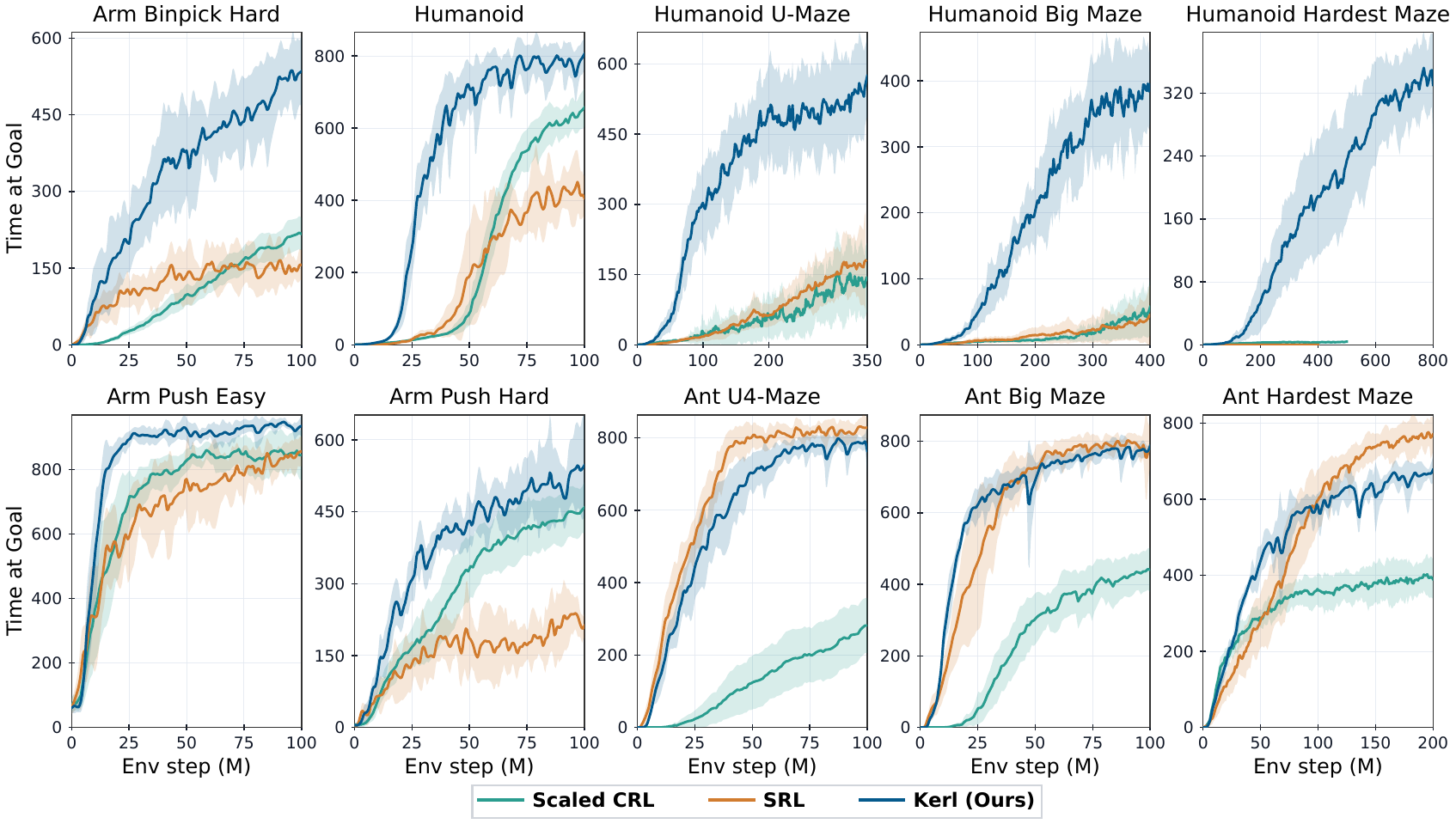}
    \caption{\textbf{Learning curves of \kerl, scaled CRL and scaled SRL on the 10 benchmark tasks.}}
    \label{fig:all_perf_curves}
    \vspace{-0.5cm}
\end{figure*}

\paragraph{Learning curves.} Fig.~\ref{fig:all_perf_curves} shows the full learning curves of \kerl, scaled CRL, and scaled SRL on the 10 tasks of our benchmark.

\begin{figure}[h]
    \centering
    \includegraphics[width=0.99\textwidth]{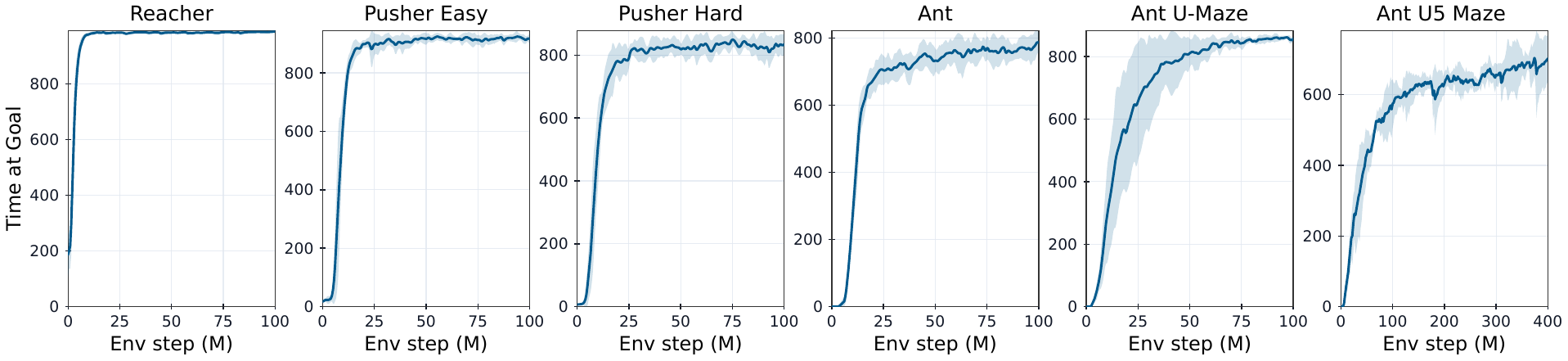}%
    
    \caption{\textbf{\kerl on other JaxGCRL environments} (depth 16).}
    \vspace{-0.5cm}
    \label{fig:other_envs}
\end{figure}

\paragraph{Other JaxGCRL environments.} For completeness, Fig.~\ref{fig:other_envs} reports \kerl with depth 16 on six further JaxGCRL tasks outside our main benchmark: \texttt{reacher}, \texttt{pusher-easy}, \texttt{pusher-hard}, \texttt{ant}, \texttt{ant-u-maze} and \texttt{ant-u5-maze}. \kerl solves all of them, reaching near-maximal time-at-goal on \texttt{reacher} within a few million steps and stable plateaus on the others.

\subsection{Additional scaling experiments}
\label{app:subsec:scaling}

\begin{figure}[t]
    \centering
    \includegraphics[width=0.99\textwidth]{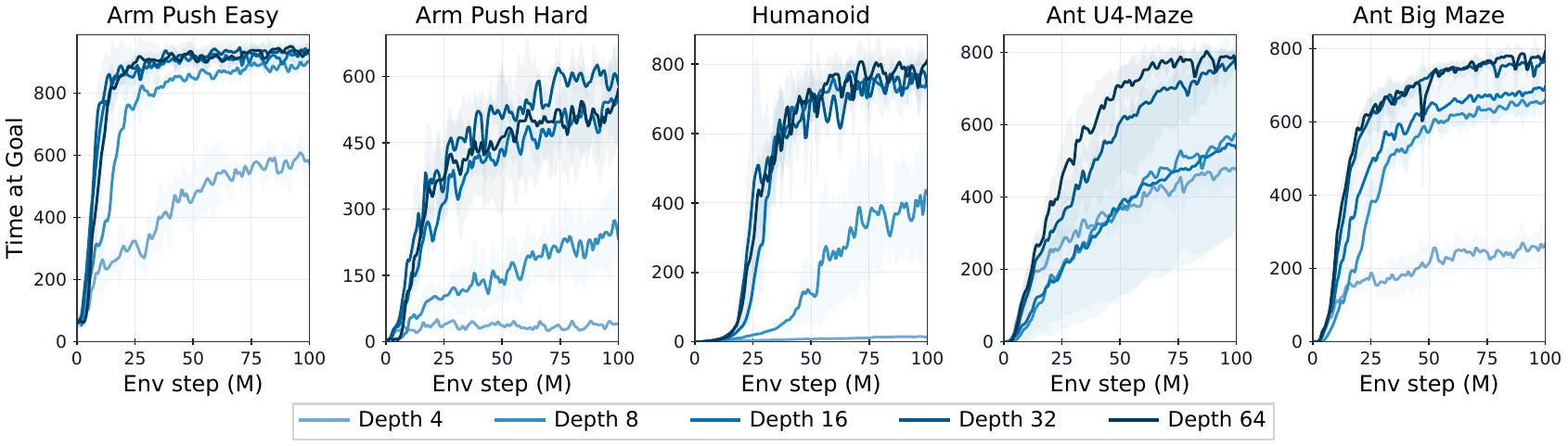}
    \caption{\textbf{Additional depth scaling experiments.}
    Complement to Fig.~\ref{fig:kme_depth_scaling_main_text}.}
    \label{fig:kme_depth_scaling_appendix}
    \vspace{-0.5cm}
\end{figure}

\begin{wrapfigure}[17]{r}{0.485\textwidth}
    \centering
    \vspace{-1cm}
    \includegraphics[width=0.485\textwidth]{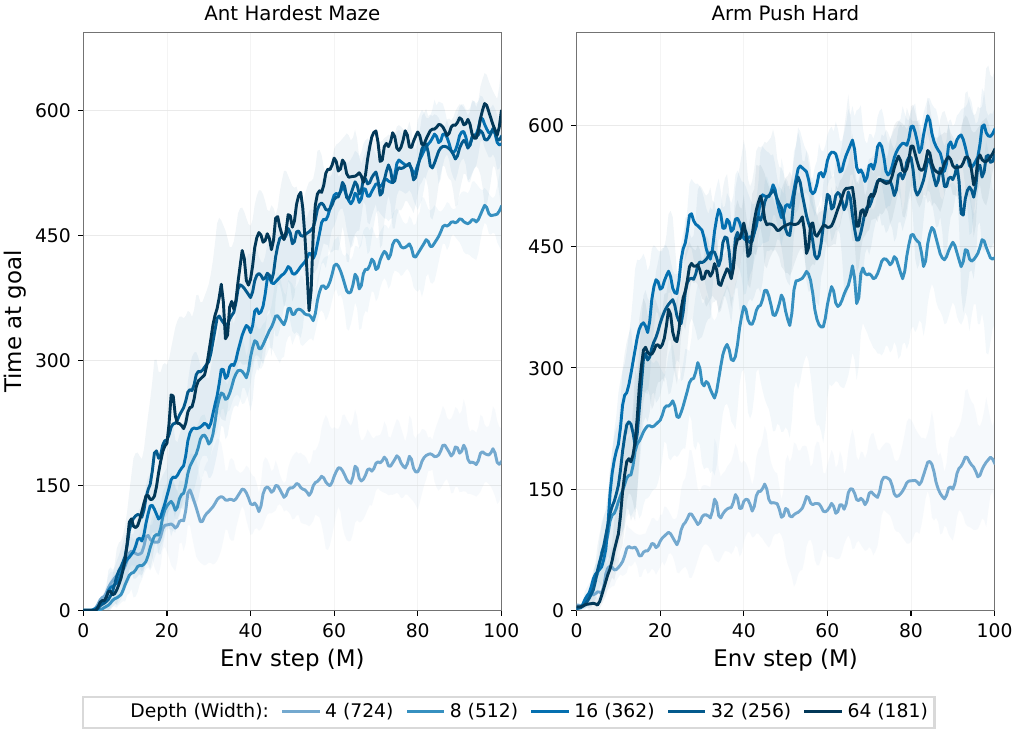}
    \caption{\small \textbf{Fixed parameter budget ($\approx 2.1$M).} Trading width for depth accelerates learning and improves final performance on both environments.}
    \label{fig:iso_parameter_learning_curves}
\end{wrapfigure}
\paragraph{Depth.} Fig.~\ref{fig:kme_depth_scaling_appendix} complements Fig.~\ref{fig:kme_depth_scaling_main_text} with the remaining environments, on which \kerl also benefits consistently from depth.
\paragraph{Depth at a fixed parameter budget.} A deeper network also has more parameters, so the depth scaling results alone do not tell whether \kerl benefits from depth itself or from capacity.
To separate the two, Fig.~\ref{fig:iso_parameter_learning_curves} compares architectures with the same number of parameters ($\approx 2.1$M), obtained by trading width for depth: depth 4 with width 724, depth 8 with width 512, depth 16 with width 362, and depth 32 with width 256.
At equal parameter count, deeper and narrower networks learn faster and reach a higher final performance. This result suggest that \kerl benefits most when the parameters are spent on depth.

\subsection{Per-goal success}
\begin{figure}[h]
    \centering
    \includegraphics[height=0.222\textwidth]{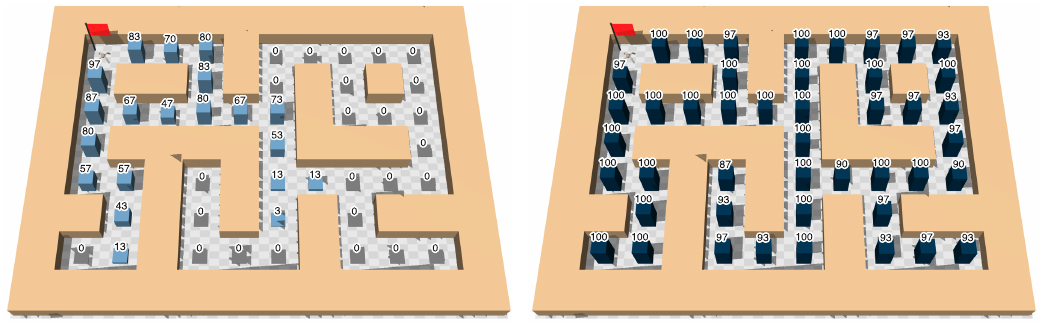}%
    \hfill
    \includegraphics[height=0.222\textwidth]{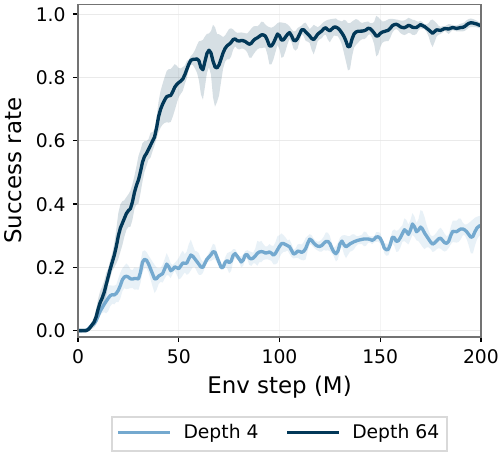}
    \caption{\textbf{Per-goal success: depth 4 vs.\ depth 64.}
    \emph{Left two panels:} the 45 evaluated goals, depth 4 (light blue) on the left and depth 64 (dark blue) on the right; each bar's height is the success rate at that goal, written on top in \%, over 30 episodes. The red flag marks the start position.
    \emph{Right:} success rate during training}
    \label{fig:per_goal_depth}
    \vspace{-0.5cm}
\end{figure}

\vspace{-0.2cm}
Aggregate results can hide goals that are systematically missed. We evaluate \kerl on each of the 45 goals (cell centres) of \texttt{ant-hardest-maze}, with 30 episodes per goal (Fig.~\ref{fig:per_goal_depth}).
The depth-64 agent reaches every goal at least 87\% of the time, including goals that require long detours around walls.
The depth-4 agent reaches only goals close to the start and never reaches 25 of the 45 goals.

\subsection{Stitching}
\label{app:subsec:stitching}
\begin{figure}[h]
    \centering
    \raisebox{-0.5\height}{\includegraphics[height=0.26\textwidth]{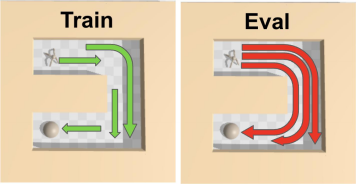}}%
    \hfill
    \raisebox{-0.5\height}{\includegraphics[height=0.30\textwidth]{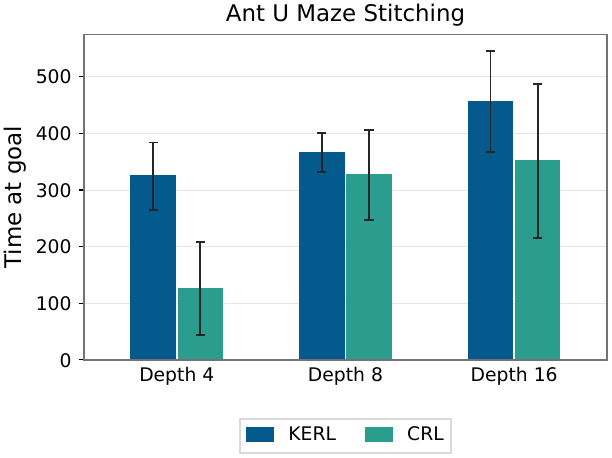}}
    \caption{\textbf{Stitching on Ant U-maze.}
    \emph{Left:} training uses start--goal pairs at most 3 cells apart; evaluation uses the three farthest goals, never paired with the start in training. Illustration from \citet[Fig.~11]{wang20261000}.
    \emph{Right:} time at goal on the evaluation goals}
    \label{fig:stitching_bars}
\end{figure}

\vspace{-0.2cm}
\kerl's critic regresses onto random Fourier features of goals reached later in the \emph{same} trajectory, so whether it can compose behaviors from \emph{different} trajectories is an empirical question.
We test this with the \texttt{ant-u-maze} stitching protocol of \citet[Sec.~4.5]{wang20261000}: agents are trained only on start--goal pairs at most 3 unit apart and are evaluated on the three farthest goals, so no evaluation pair is ever seen during training (Fig.~\ref{fig:stitching_bars}, left).
Both \kerl and CRL reach these goals, and both improve with depth (Fig.~\ref{fig:stitching_bars}, right).
\kerl stitches better at all depths, with the largest gap for shallow networks.

\vspace{-0.1cm}
\subsection{Additional illustrations of the learned representation}
\vspace{-0.2cm}
\label{app:subsec:reconstructions}

\begin{figure}[h]
    \centering
    \resizebox{\linewidth}{!}{
    \begin{tabular}{@{}c@{\hspace{1.5pt}}c@{\hspace{1.5pt}}c@{\hspace{1.5pt}}c@{}}
        \teaserimgtext{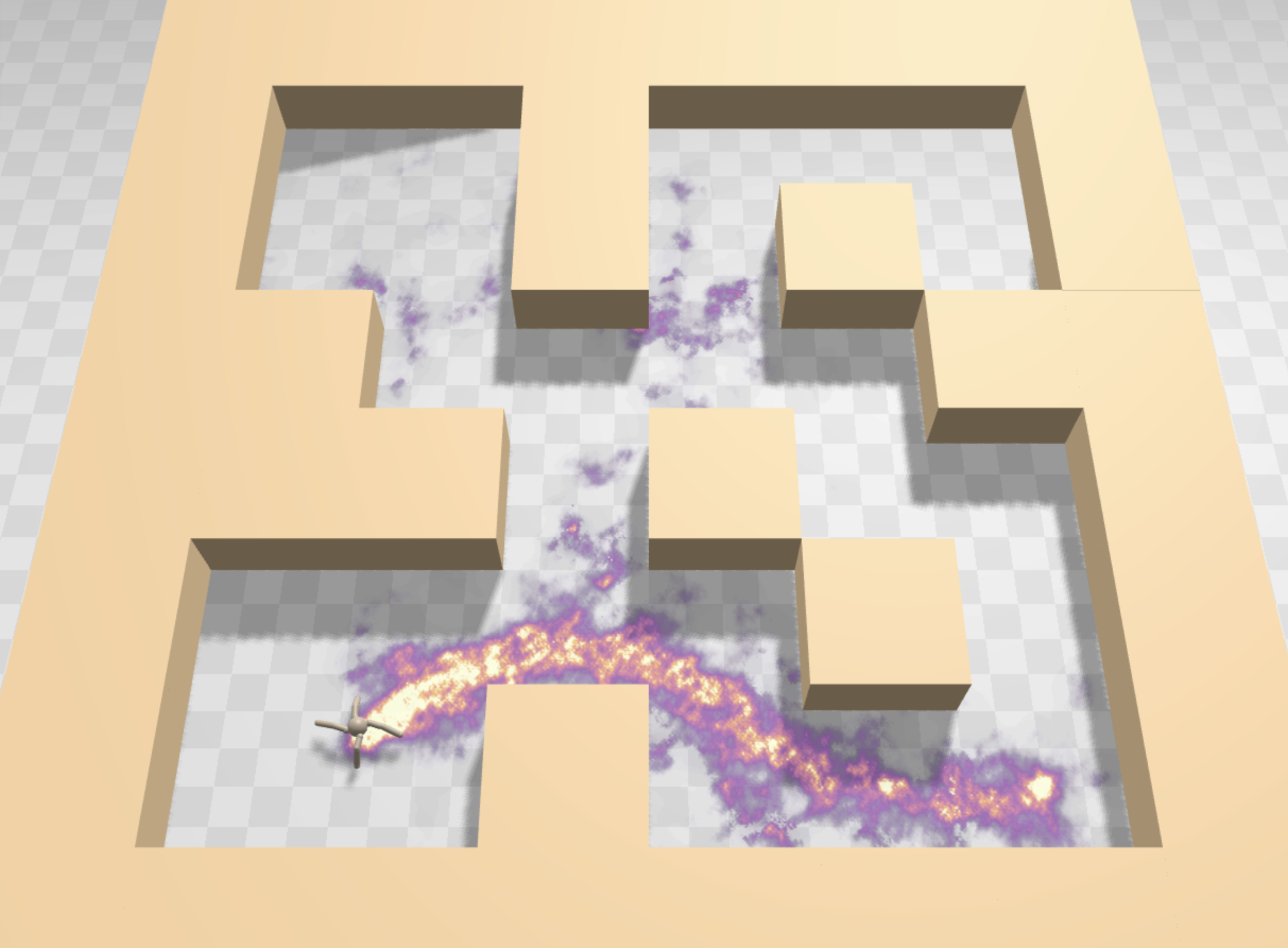}{4.3cm}{2.5cm} &
        \teaserimgtext{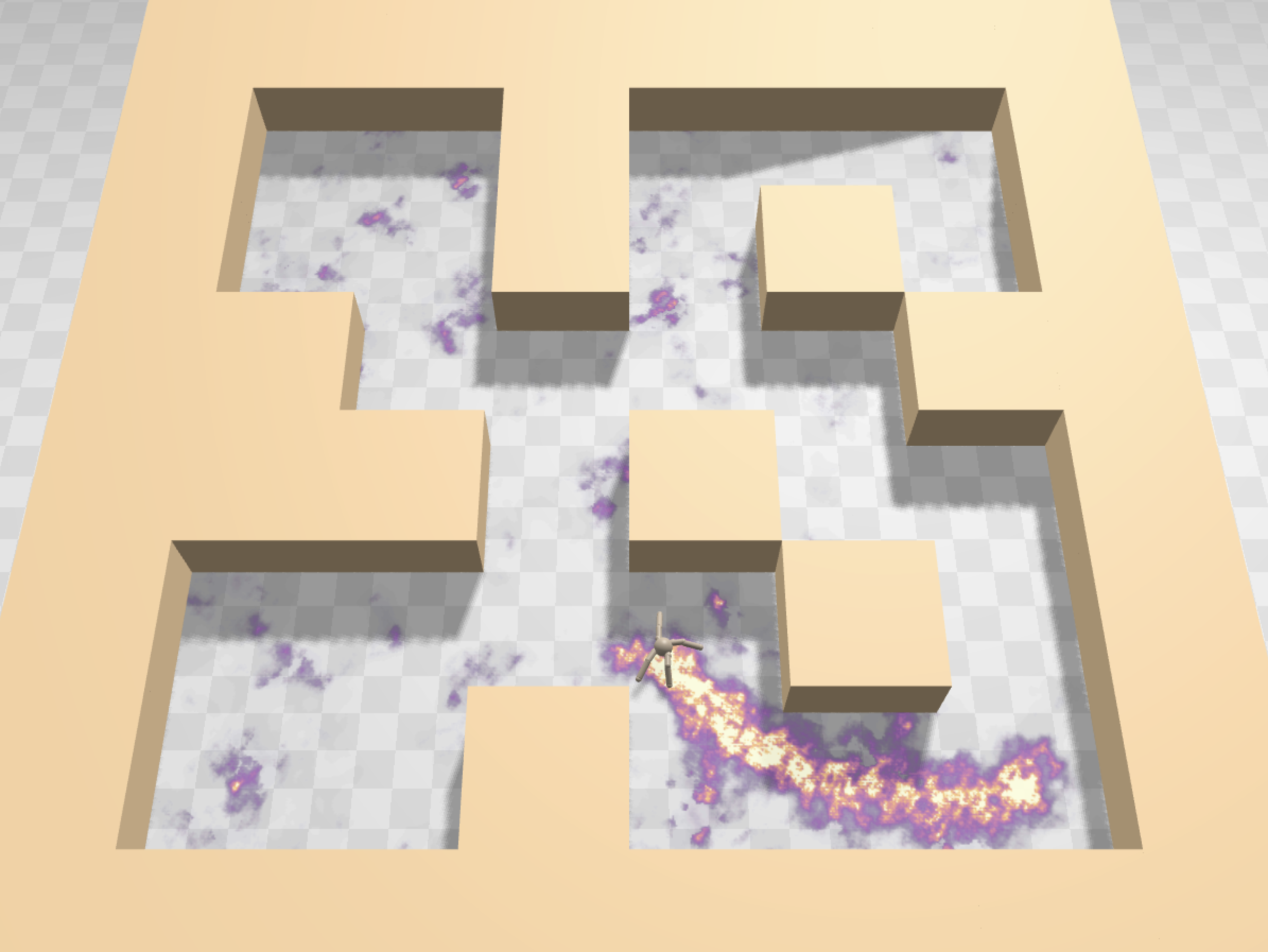}{4.3cm}{2.5cm} &
        \teaserimgtext{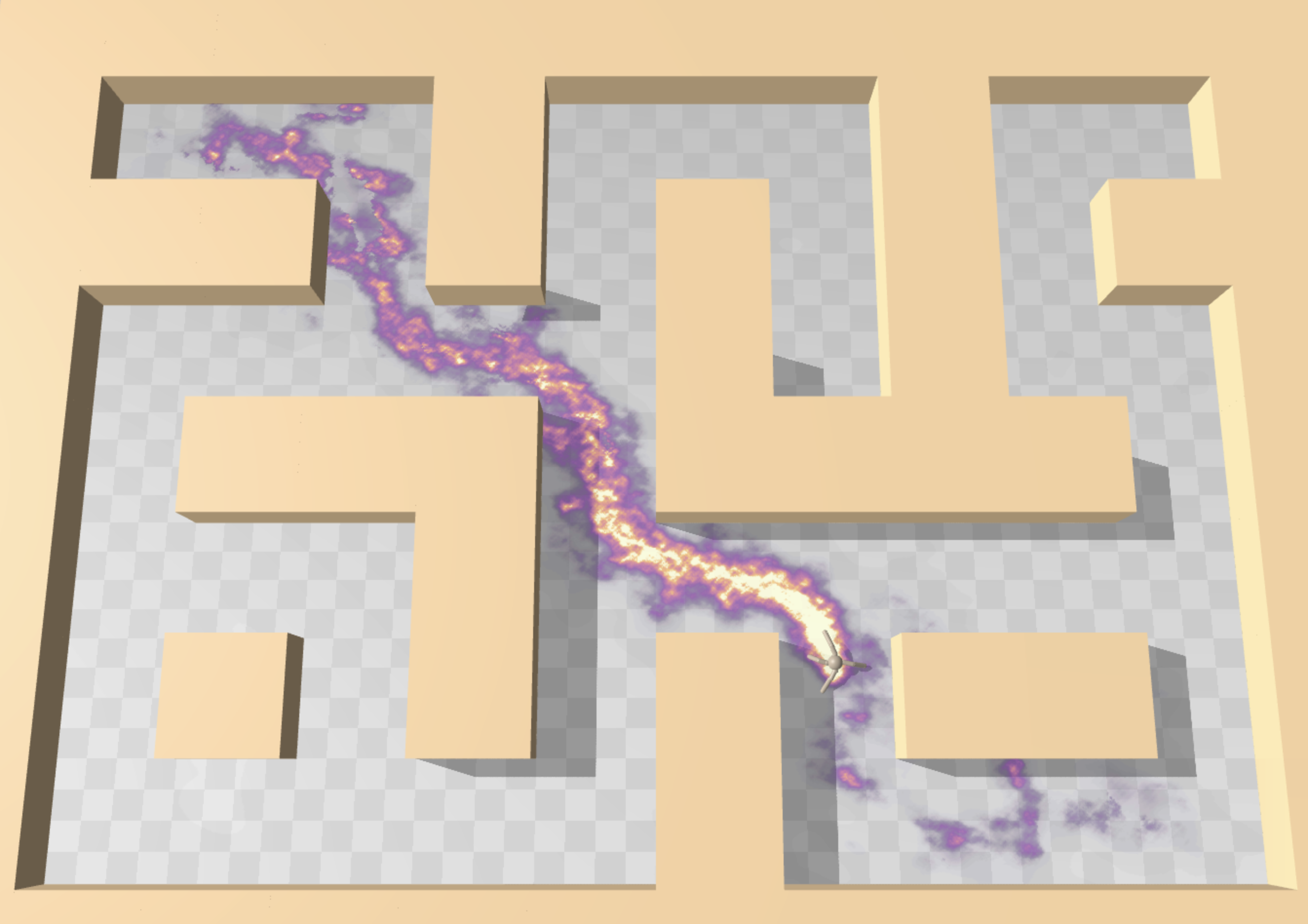}{4.3cm}{2.5cm} &
        \teaserimgtext{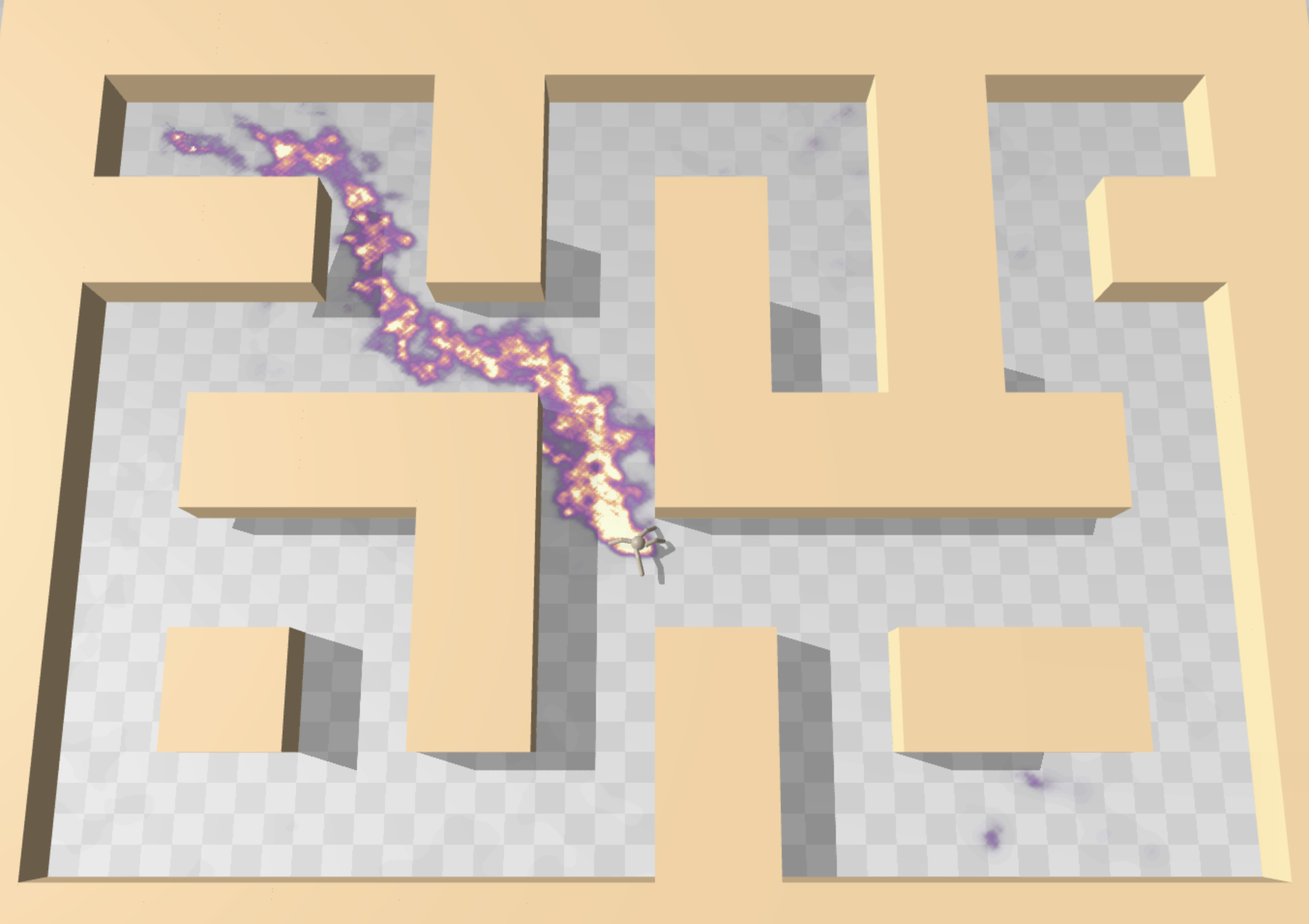}{4.3cm}{2.5cm} \\[2pt]
        \teaserimgtext{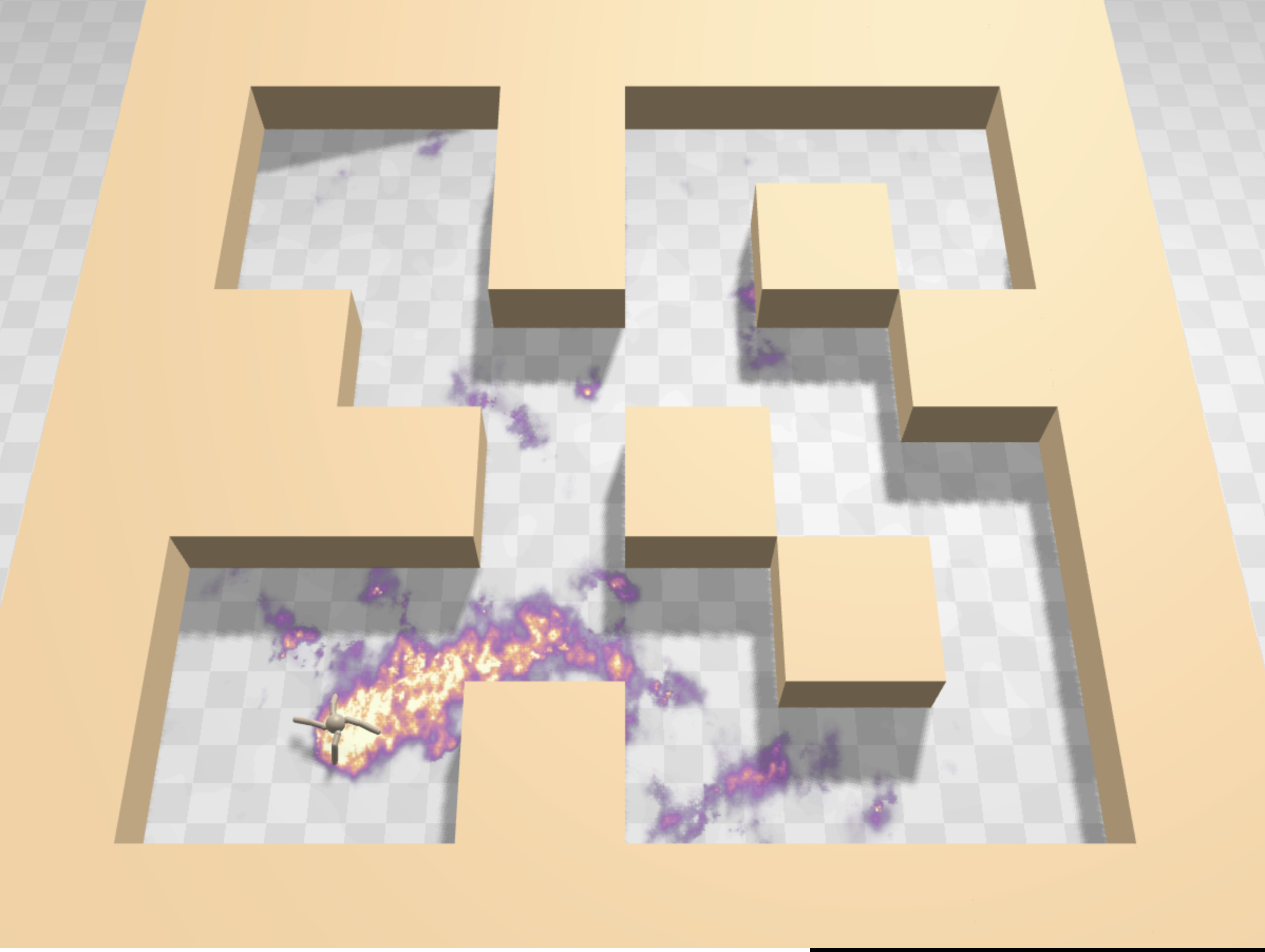}{4.3cm}{2.5cm} &
        \teaserimgtext{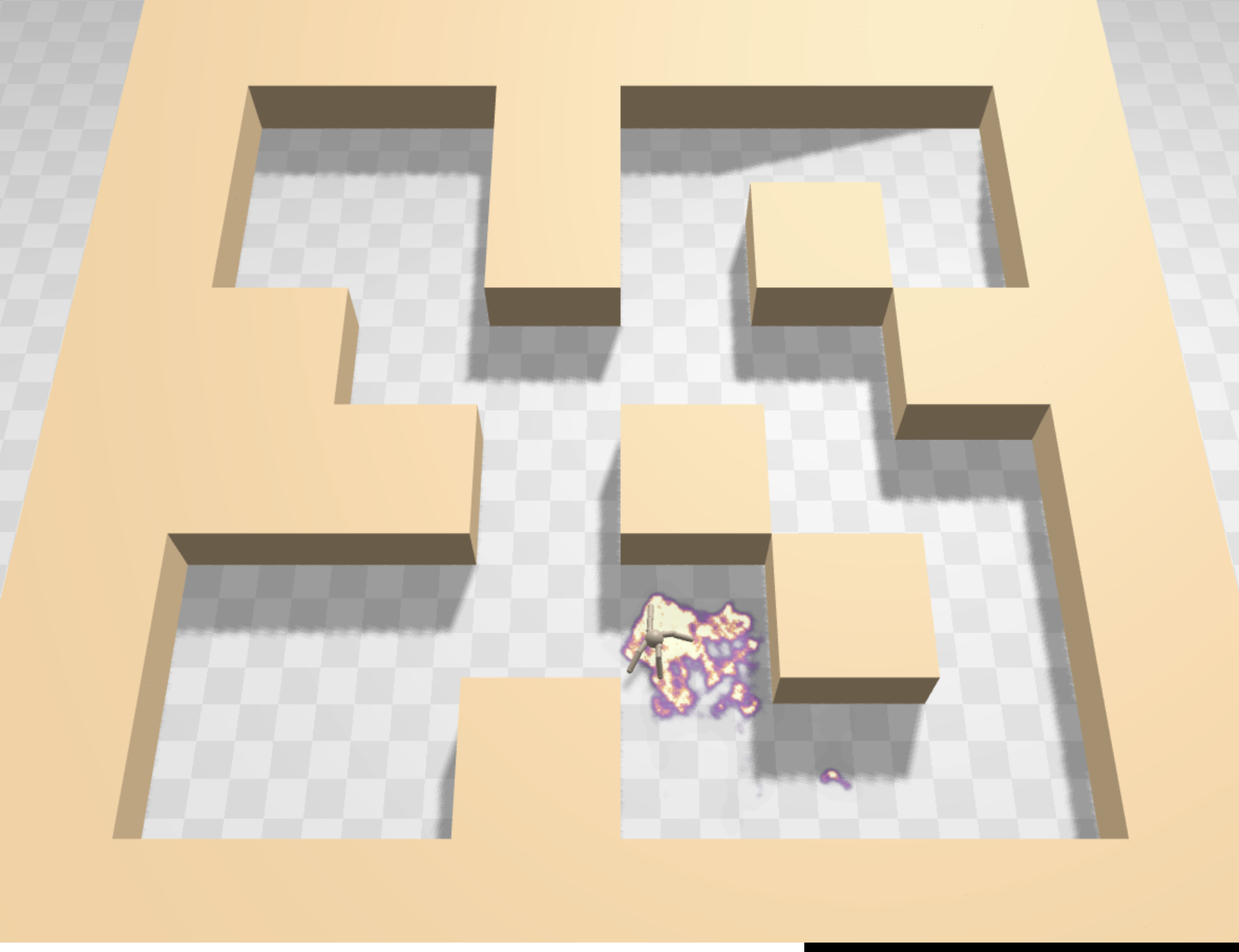}{4.3cm}{2.5cm} &
        \teaserimgtext{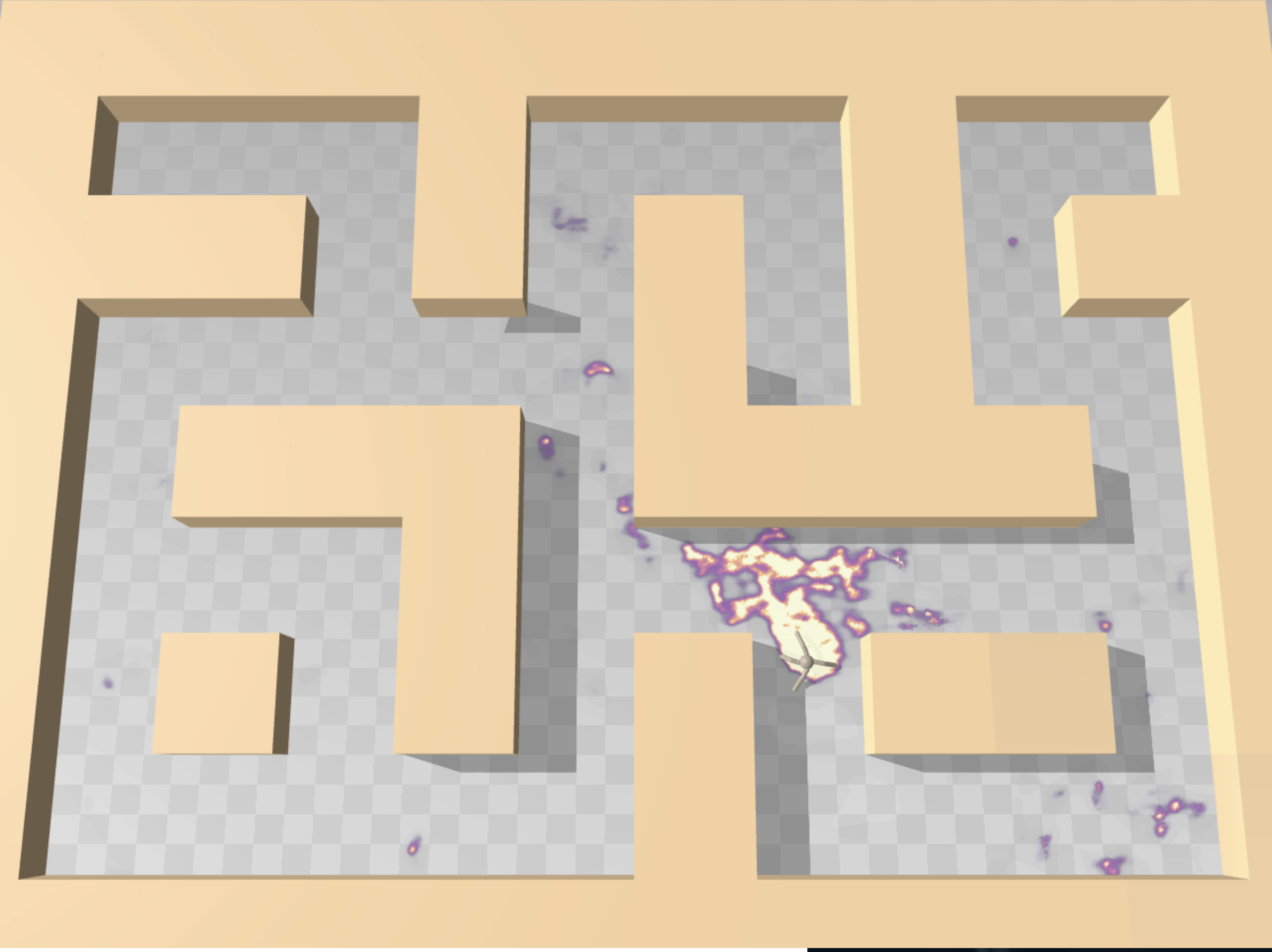}{4.3cm}{2.5cm} &
        \teaserimgtext{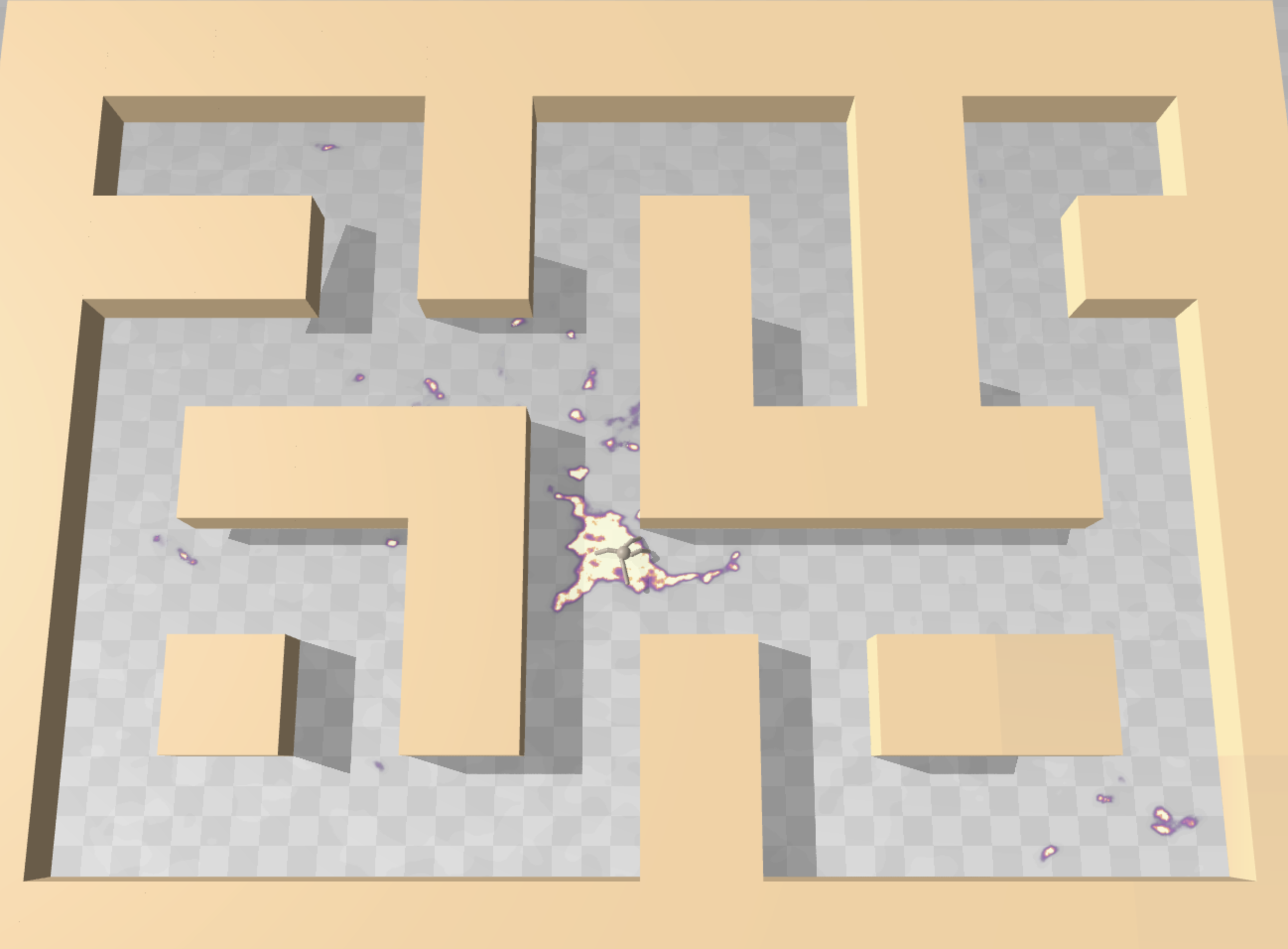}{4.3cm}{2.5cm}
    \end{tabular}%
    }
    \caption{\textbf{Goal distributions reconstructed from the learned embedding} (Alg.~\ref{alg:eg_rigde}).
    Top: 64 layers; bottom: 4 layers. First two columns: \texttt{ant-big-maze}; last two columns: \texttt{ant-hardest-maze}. Complements Fig.~\ref{fig:what_does_kerl_learn_ant}.}
    \label{fig:what_does_kerl_learn_appendix}
\end{figure}

\begin{figure}[h]
    \centering
    \resizebox{\linewidth}{!}{
    \begin{tabular}{@{}c@{\hspace{1.5pt}}c@{\hspace{1.5pt}}c@{\hspace{1.5pt}}c@{}}
        \teaserimgtext{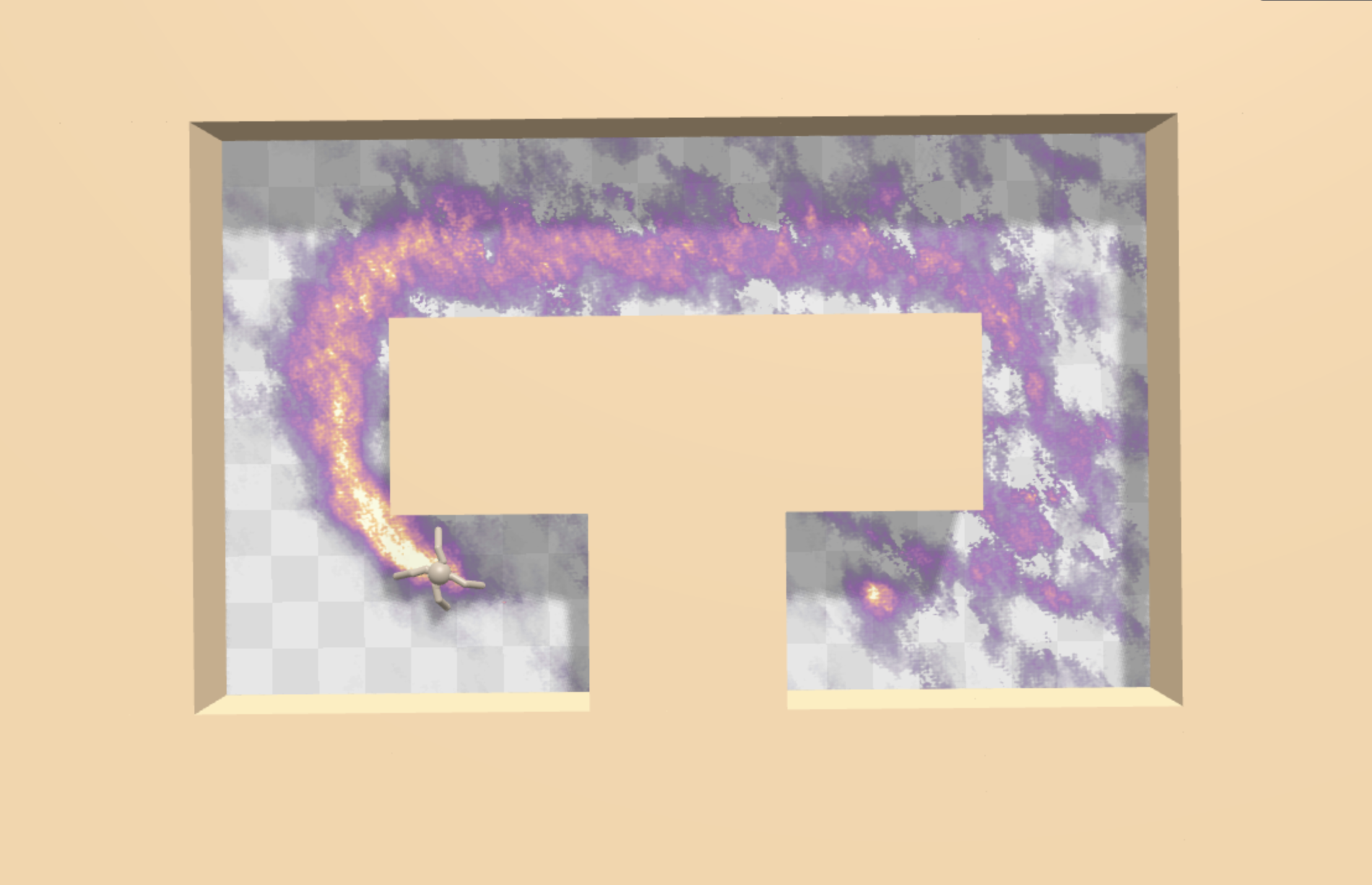}{4.3cm}{2.5cm} &
        \teaserimgtext{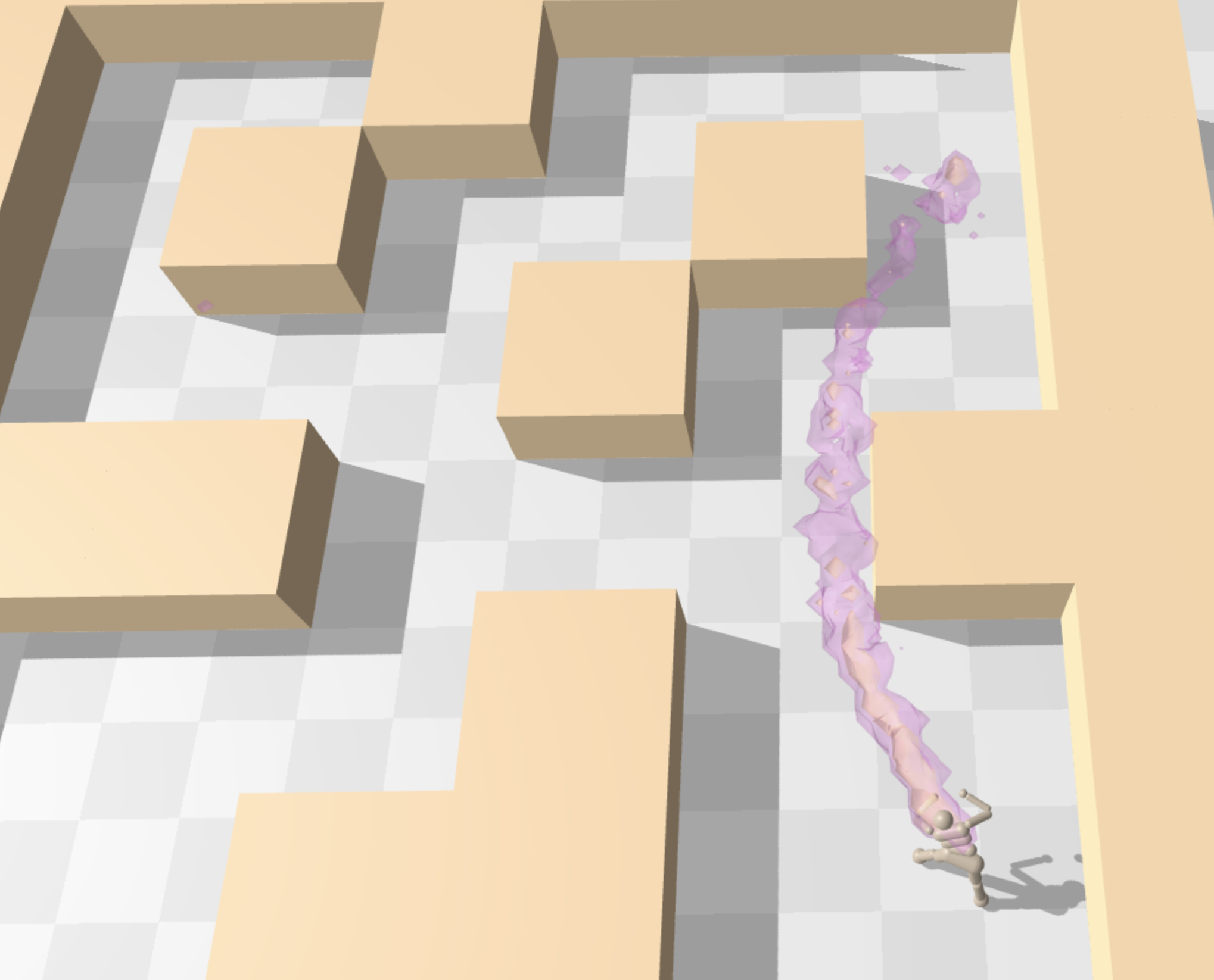}{4.3cm}{2.5cm} &
        \teaserimgtext{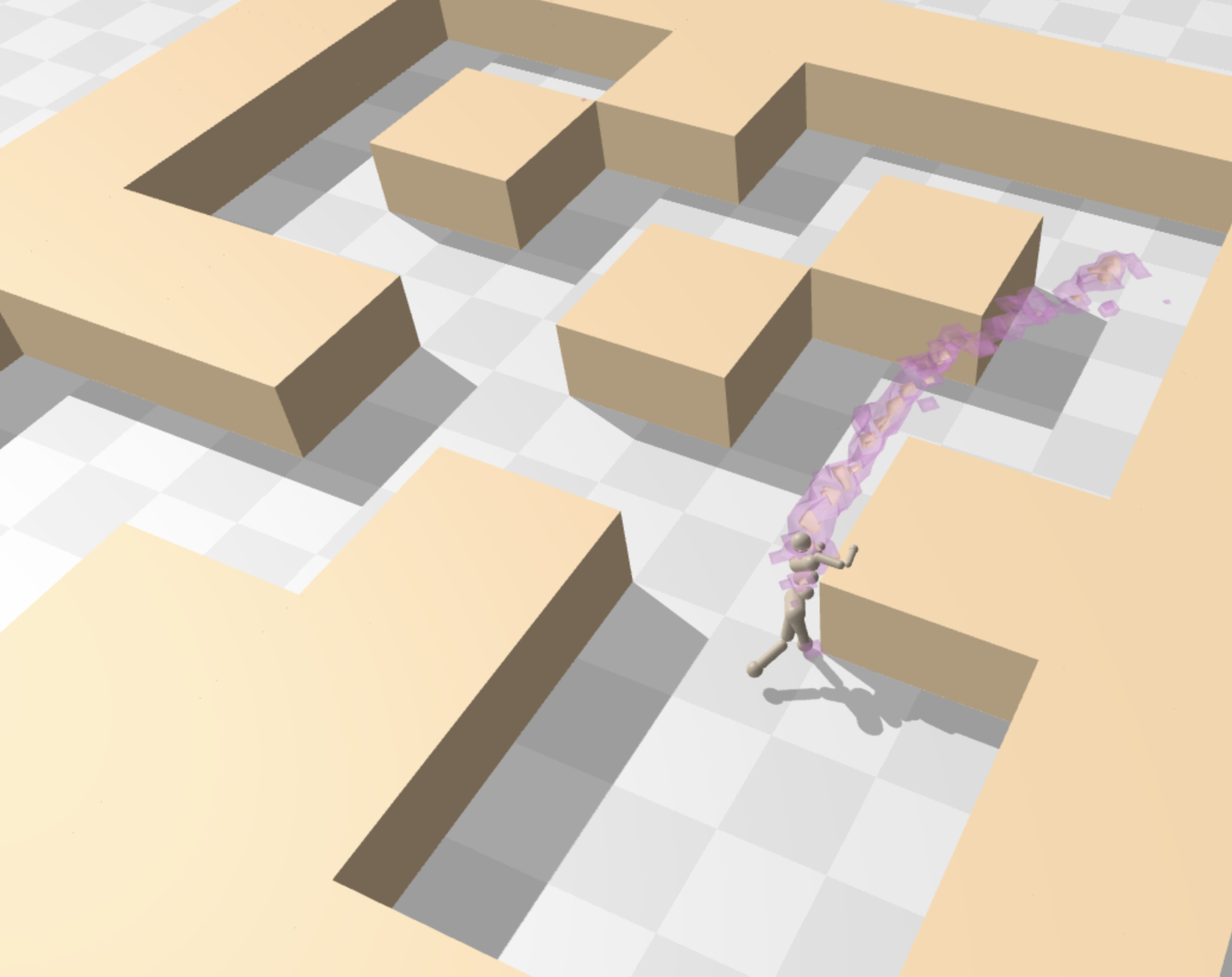}{4.3cm}{2.5cm} &
        \teaserimgtext{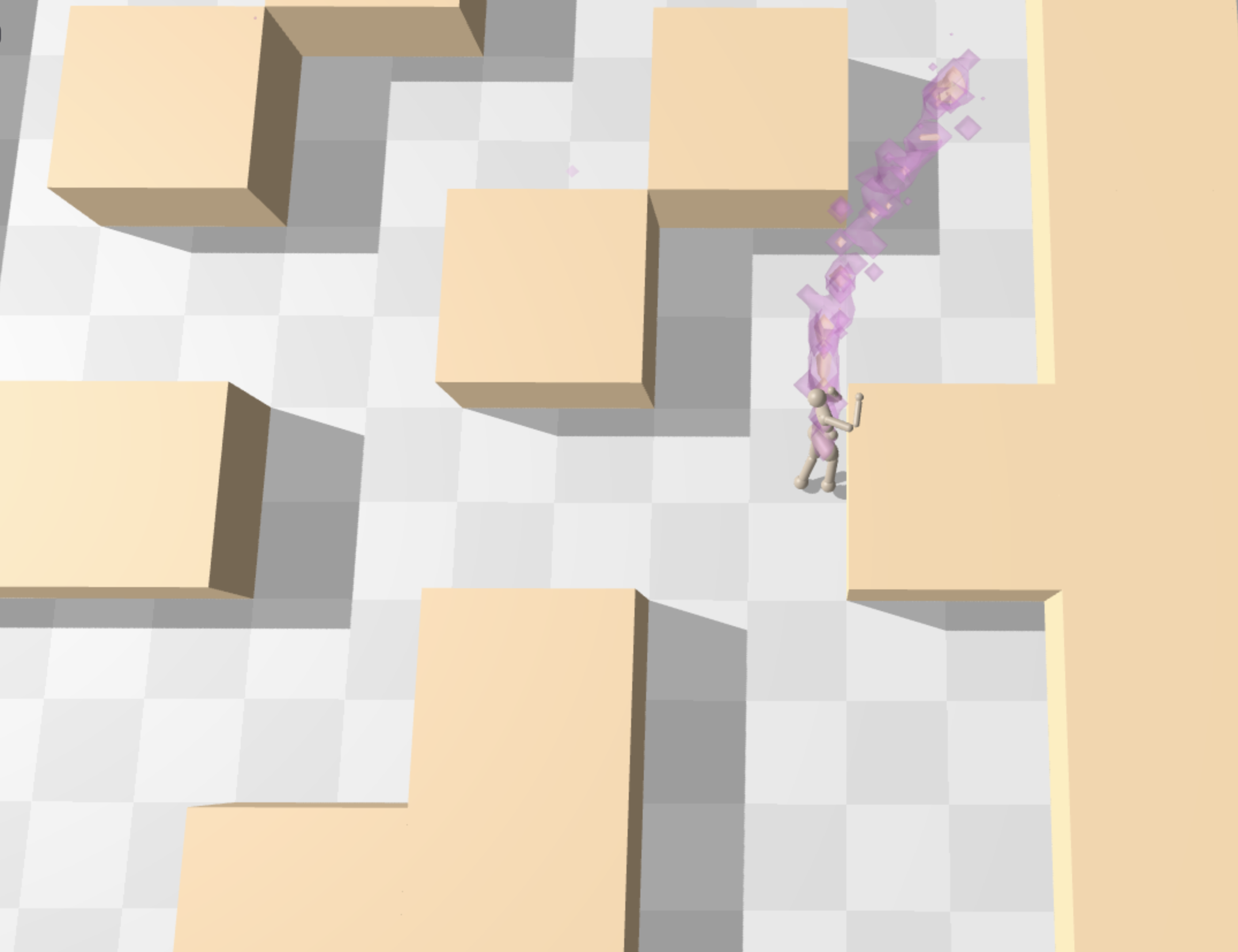}{4.3cm}{2.5cm} \\[2pt]
        \teaserimgtext{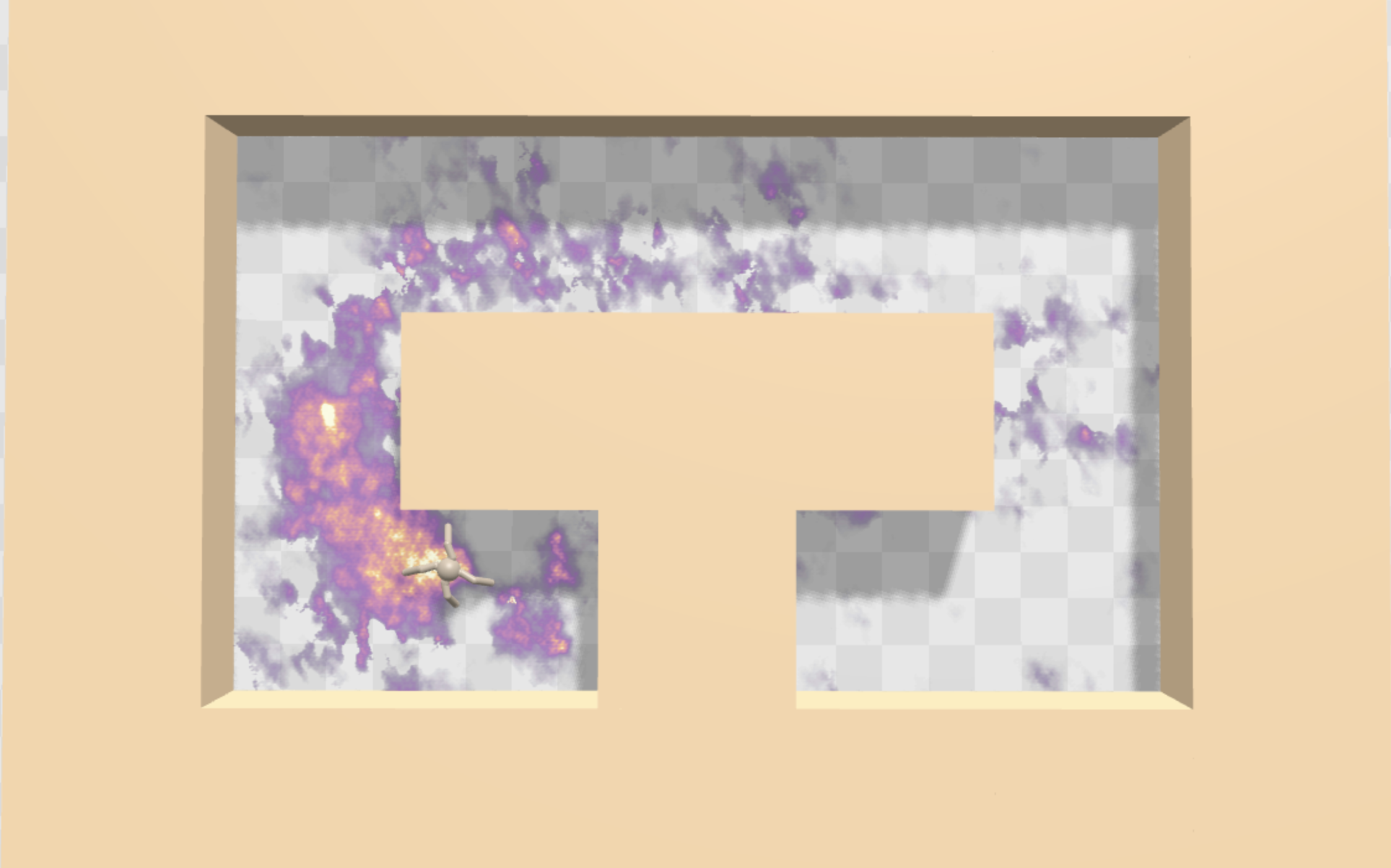}{4.3cm}{2.5cm} &
        \teaserimgtext{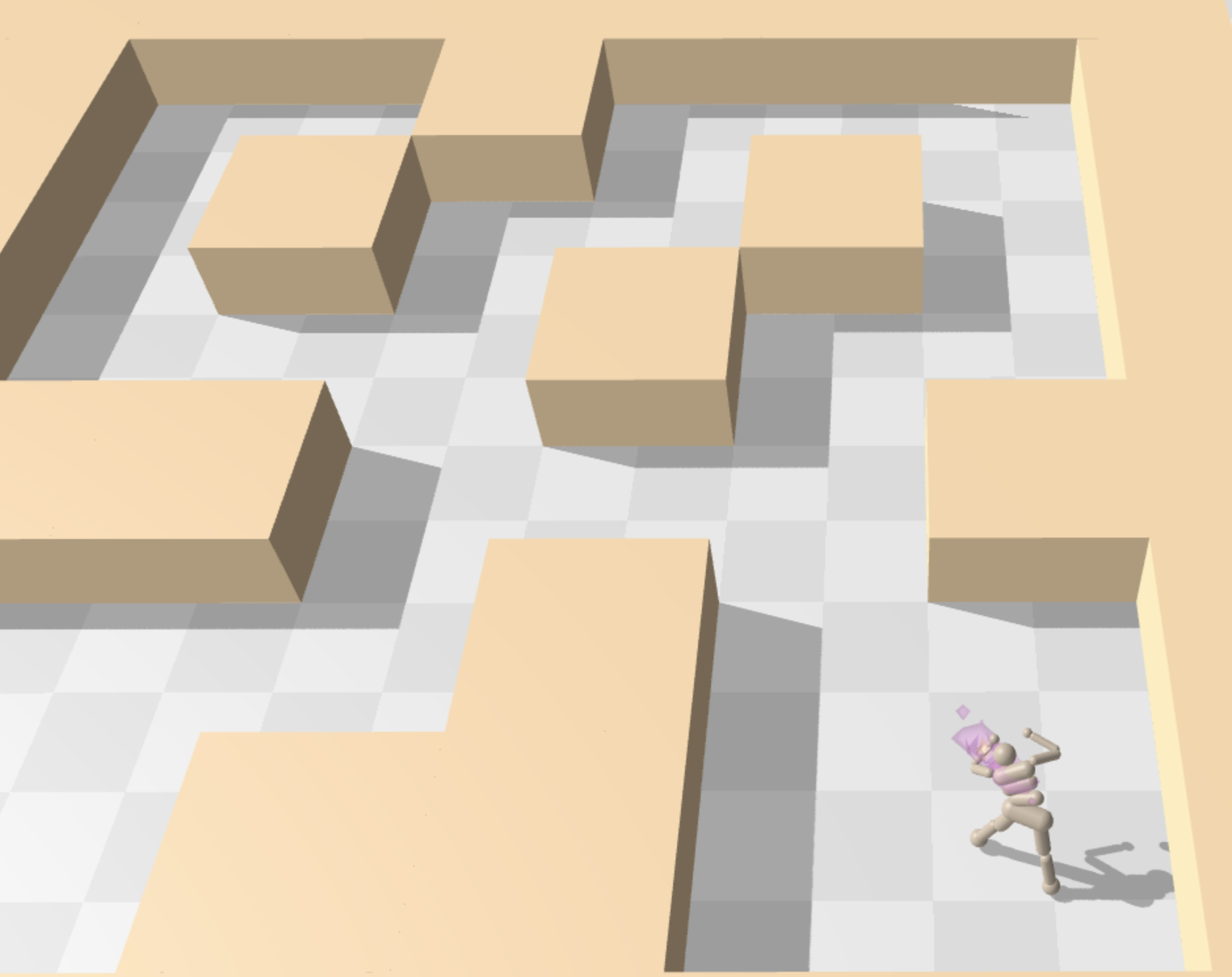}{4.3cm}{2.5cm} &
        \teaserimgtext{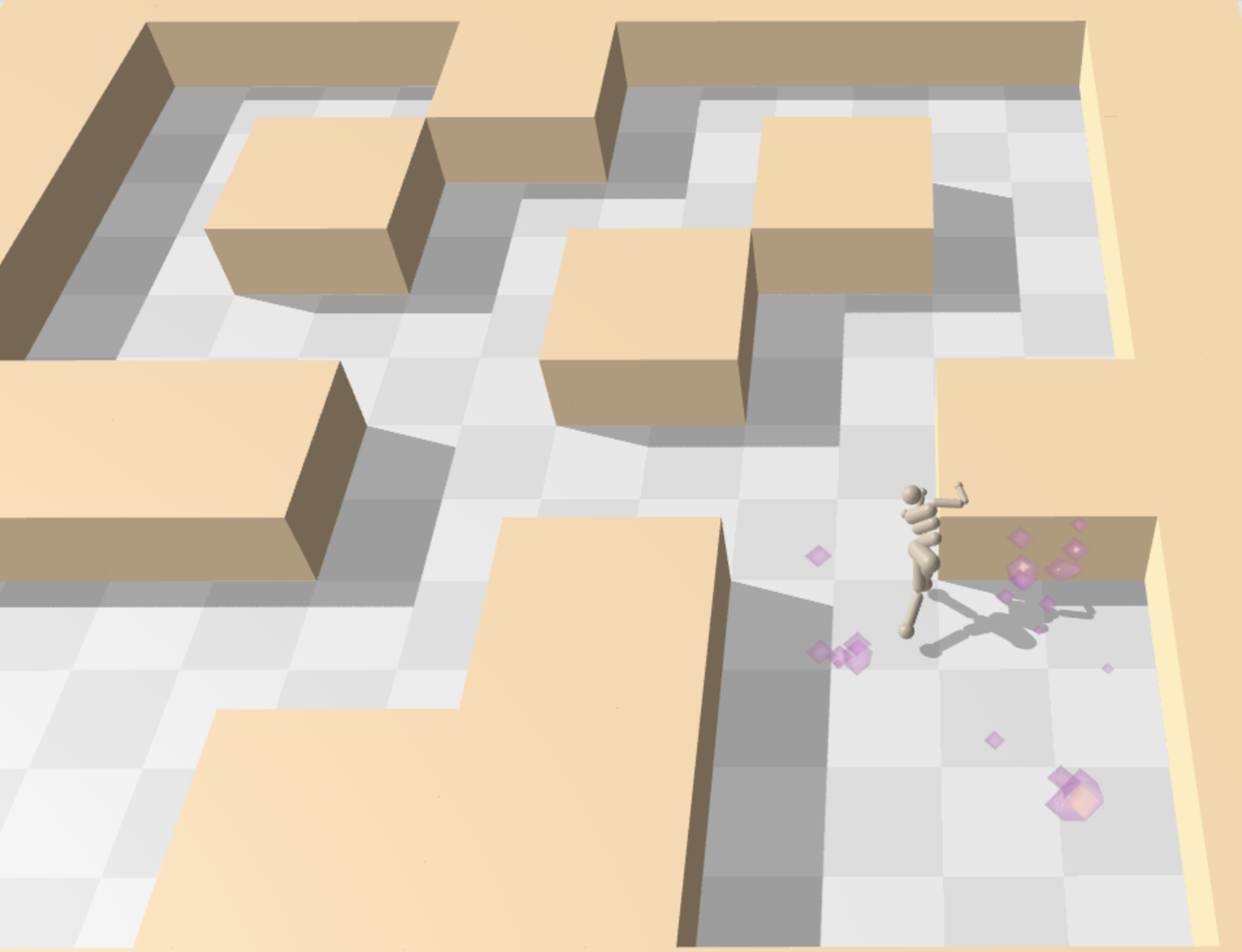}{4.3cm}{2.5cm} &
        \teaserimgtext{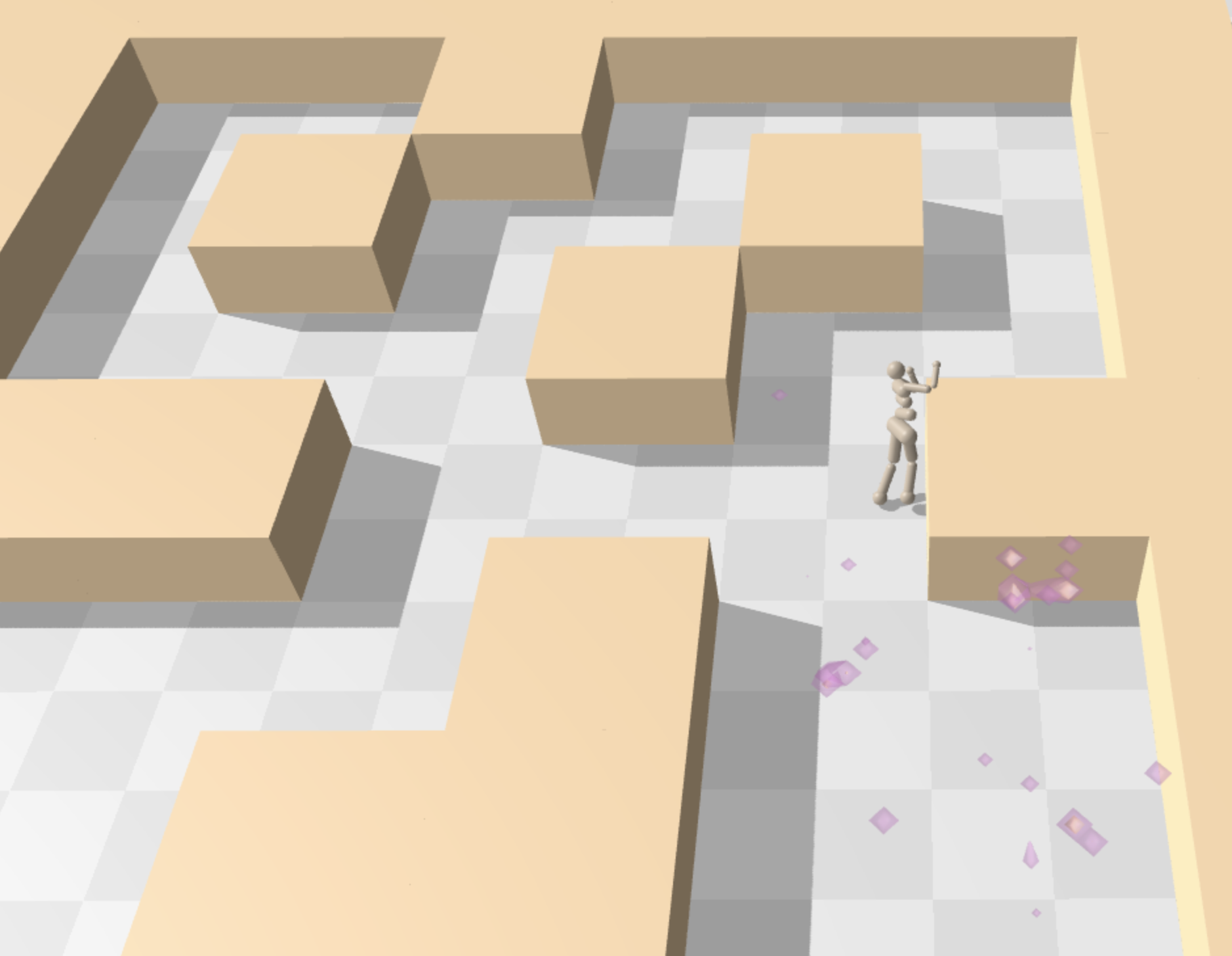}{4.3cm}{2.5cm}
    \end{tabular}%
    }
    \caption{\textbf{Goal distributions reconstructed from the learned embedding} (Alg.~\ref{alg:eg_rigde}).
    Top: 64 layers; bottom: 4 layers. First column: \texttt{ant-u4-maze}; remaining columns: \texttt{humanoid-big-maze}. Complements Fig.~\ref{fig:what_does_kerl_learn_ant}.}
    \label{fig:what_does_kerl_learn_ant_u_maze_huma}
\end{figure}

\begin{figure}[h]
    \centering
    \resizebox{\linewidth}{!}{
    \begin{tabular}{@{}c@{\hspace{1.5pt}}c@{\hspace{1.5pt}}c@{\hspace{1.5pt}}c@{}}
        \teaserimgtext{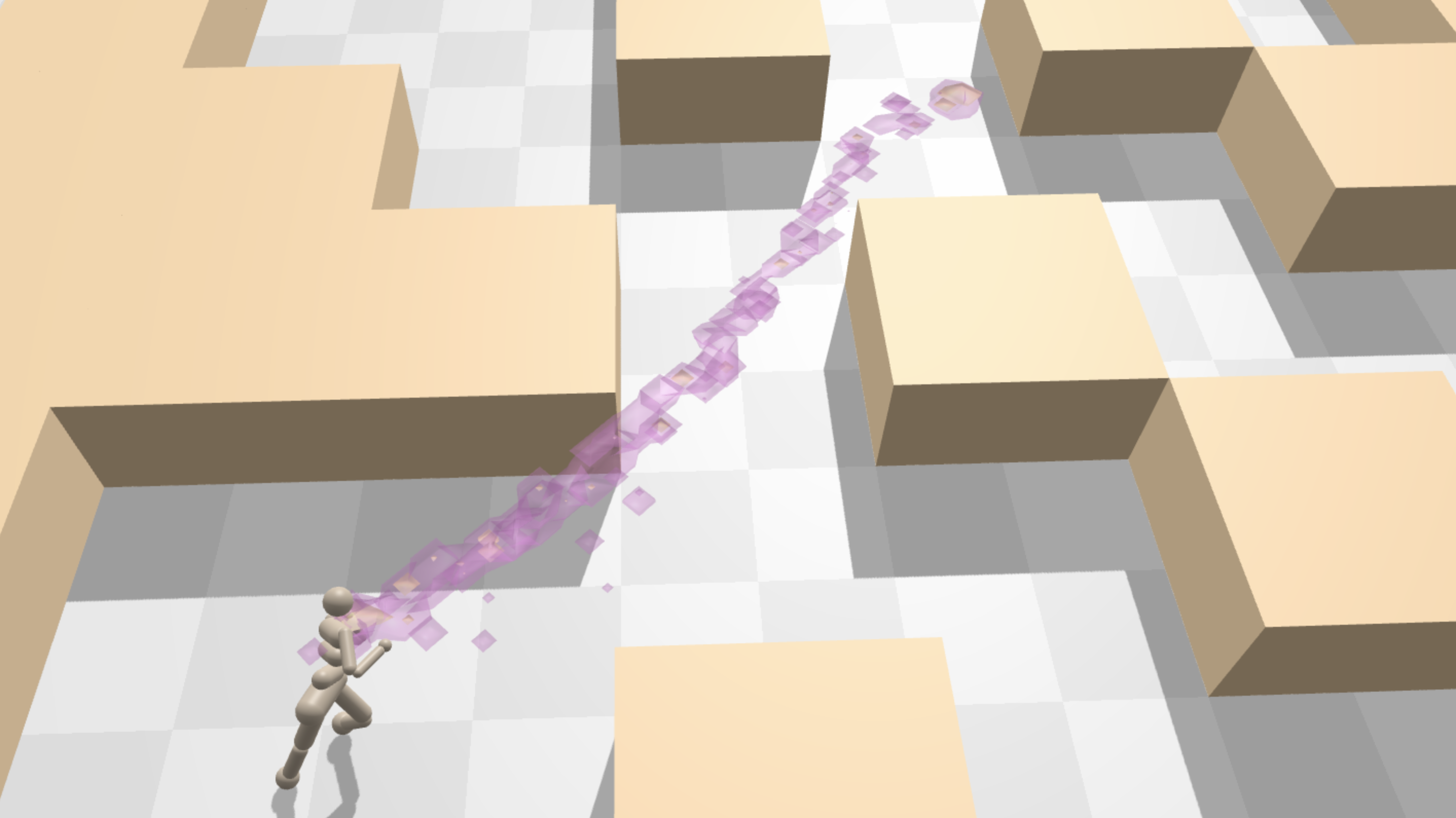}{4.3cm}{2.5cm} &
        \teaserimgtext{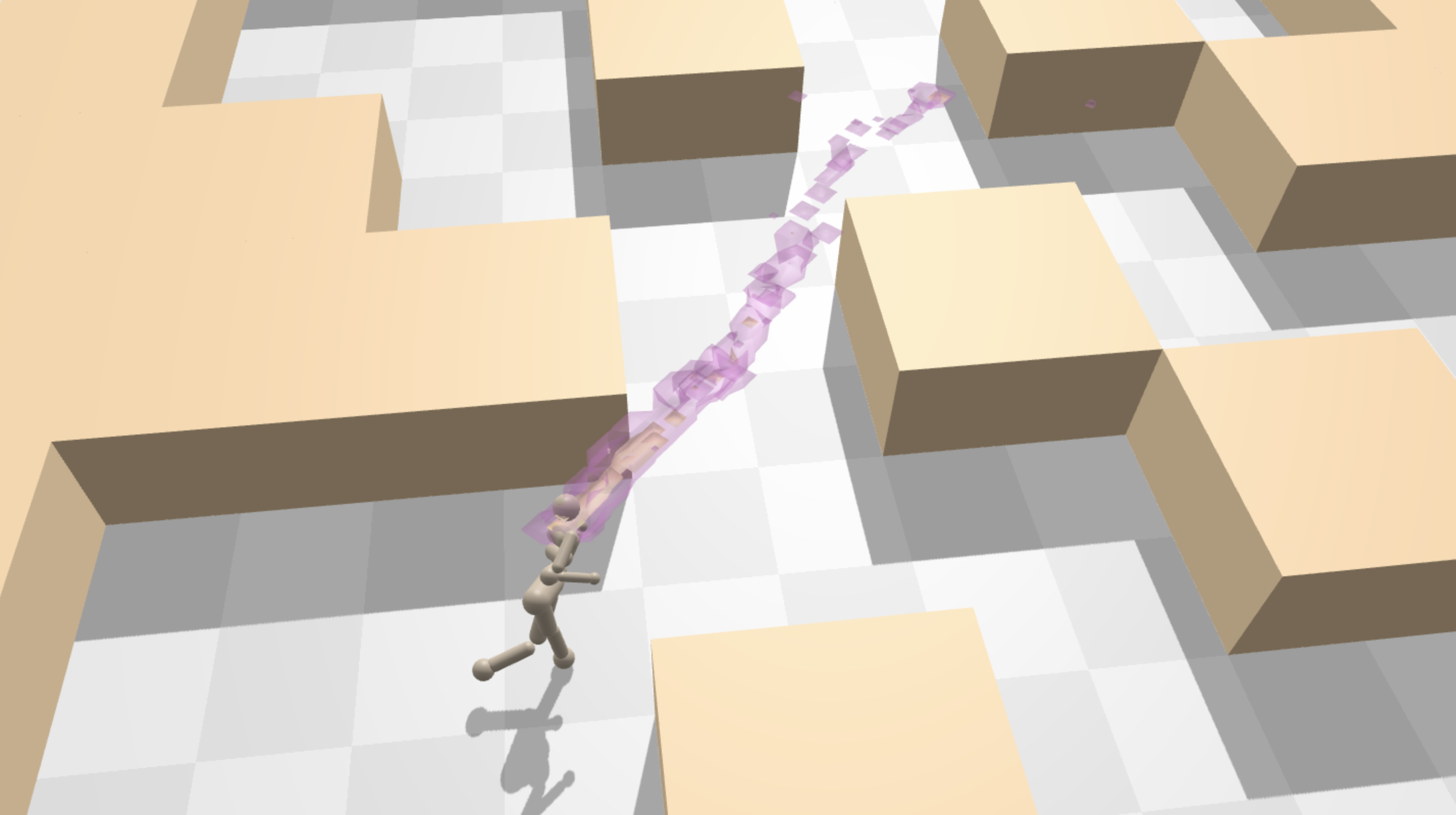}{4.3cm}{2.5cm} &
        \teaserimgtext{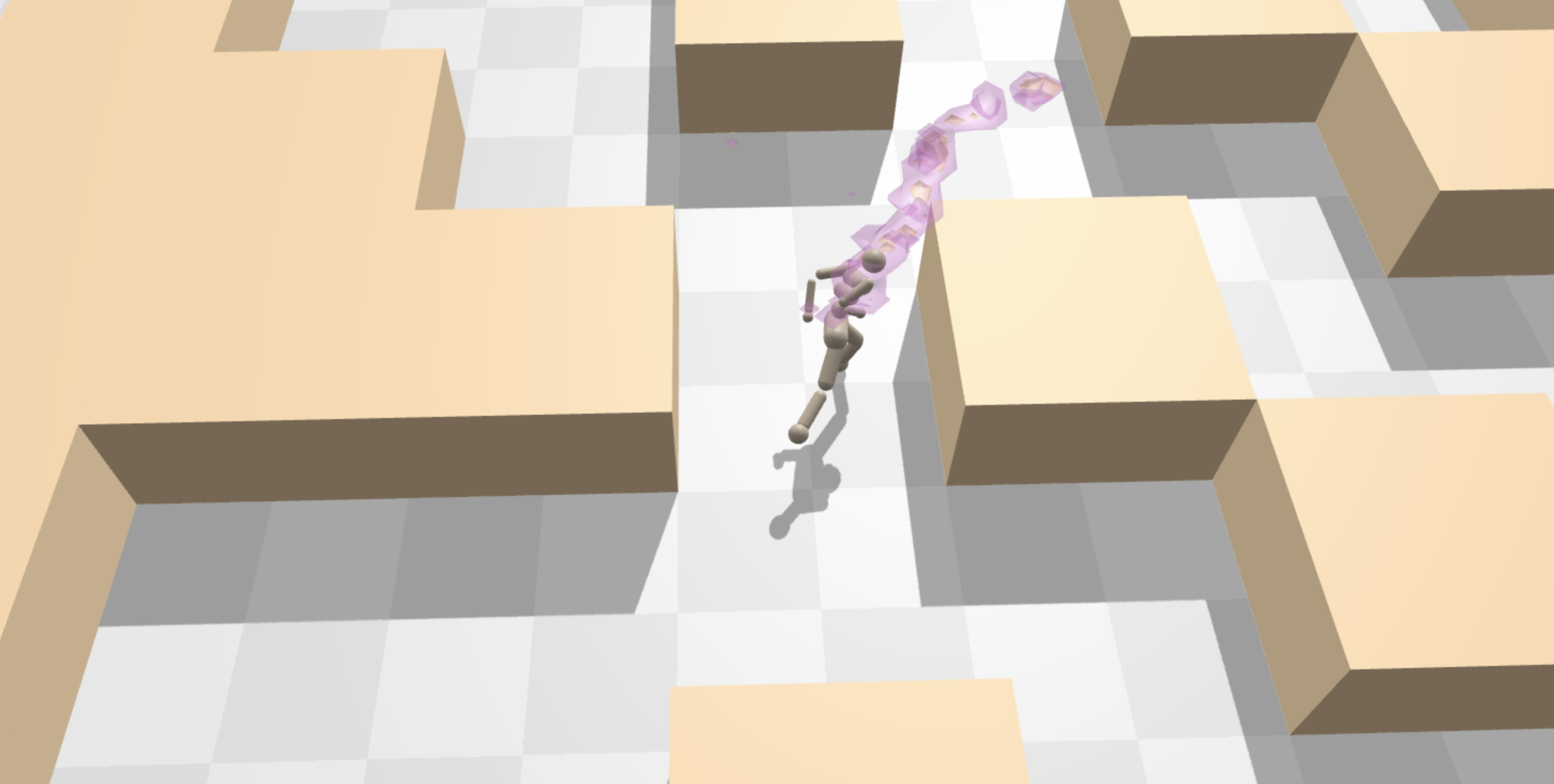}{4.3cm}{2.5cm} &
        \teaserimgtext{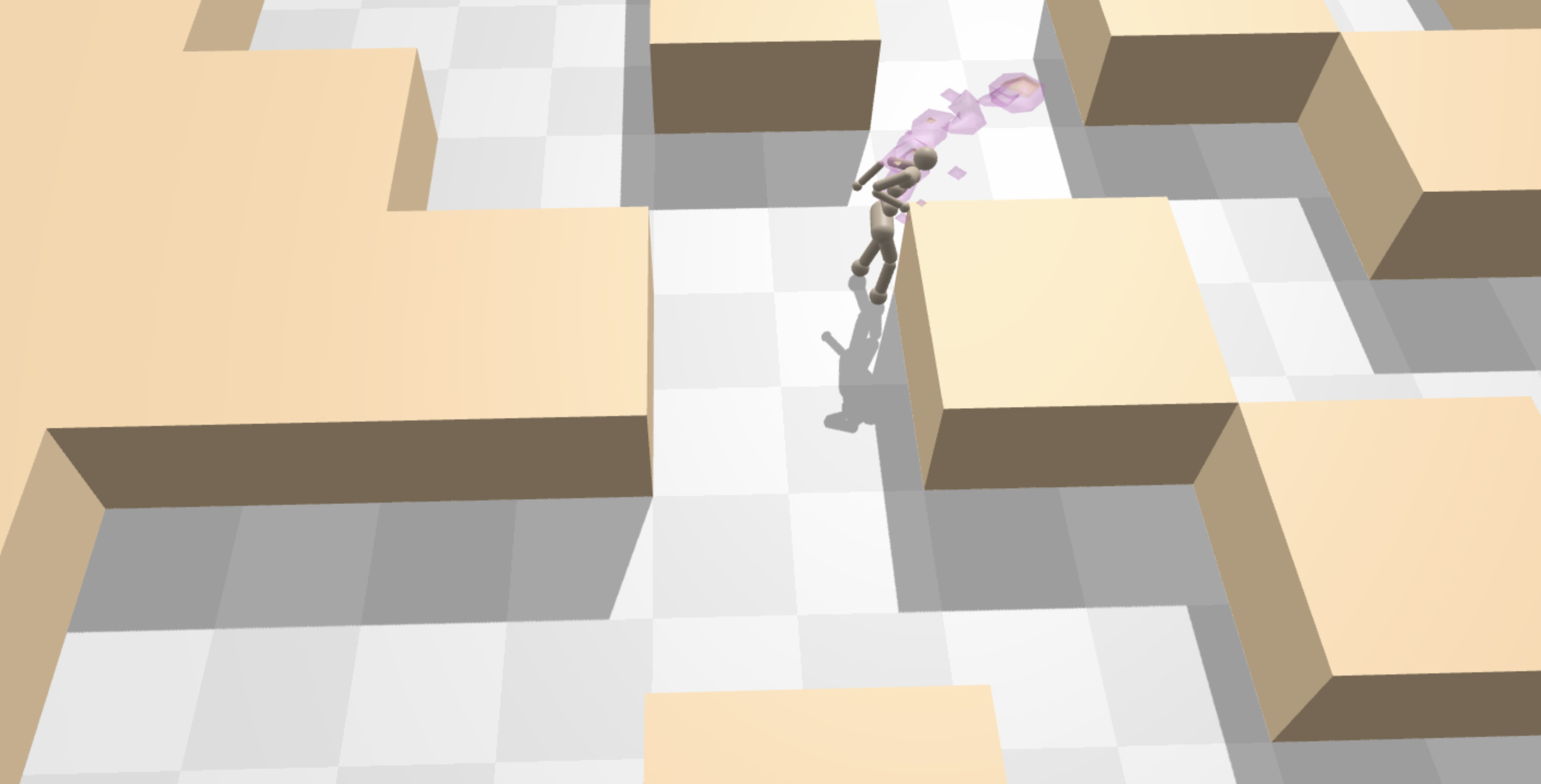}{4.3cm}{2.5cm} \\[2pt]
        \teaserimgtext{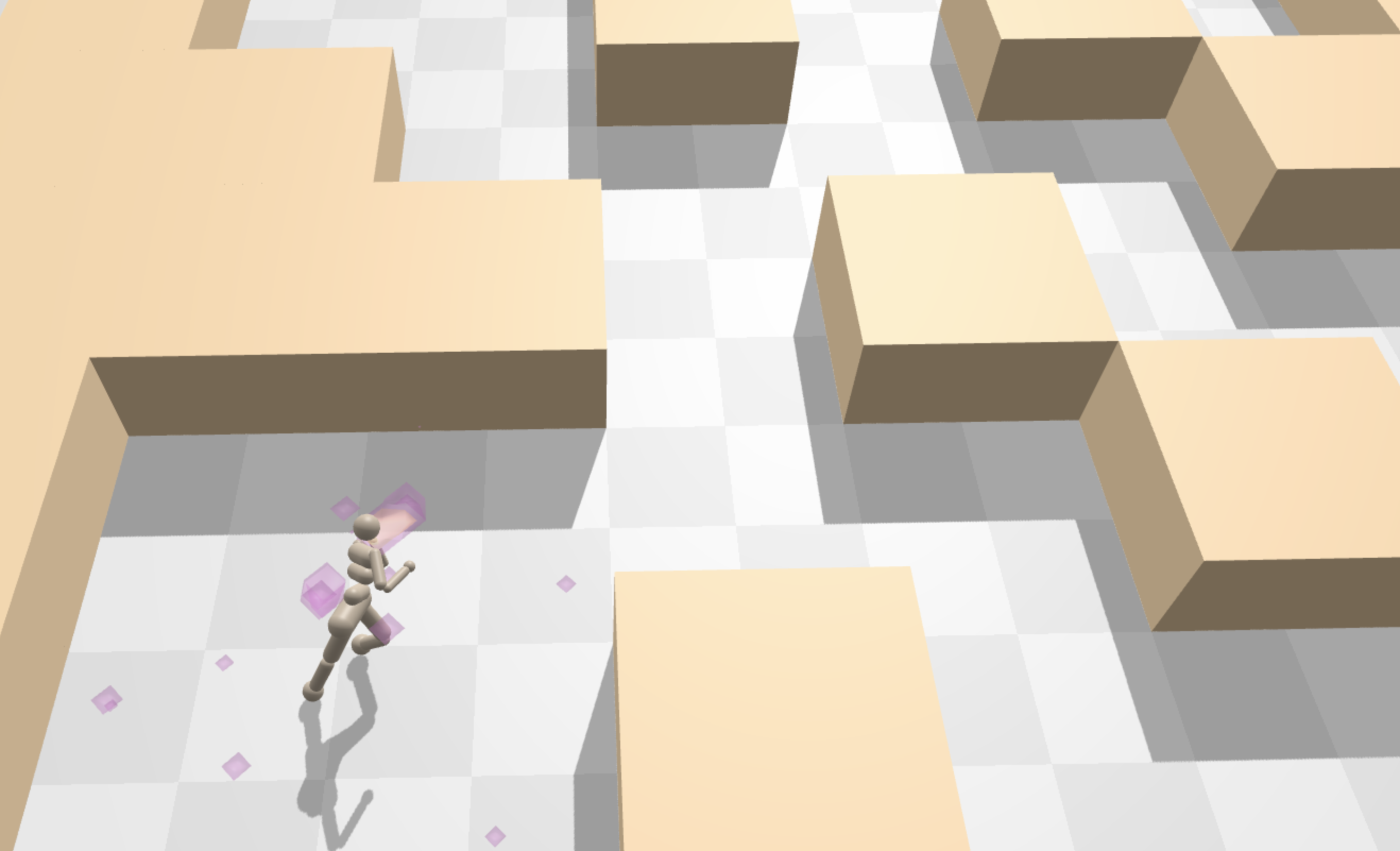}{4.3cm}{2.5cm} &
        \teaserimgtext{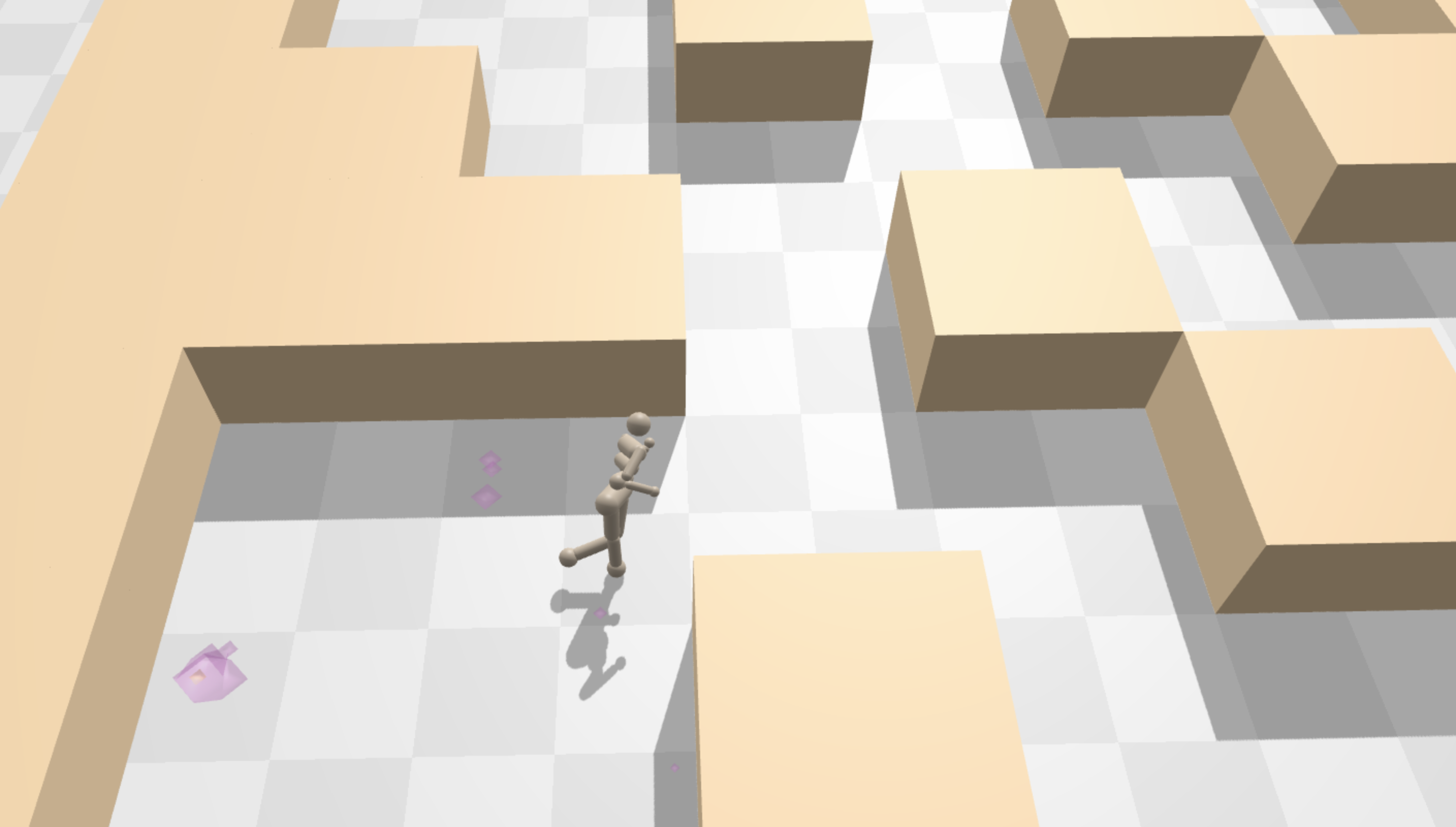}{4.3cm}{2.5cm} &
        \teaserimgtext{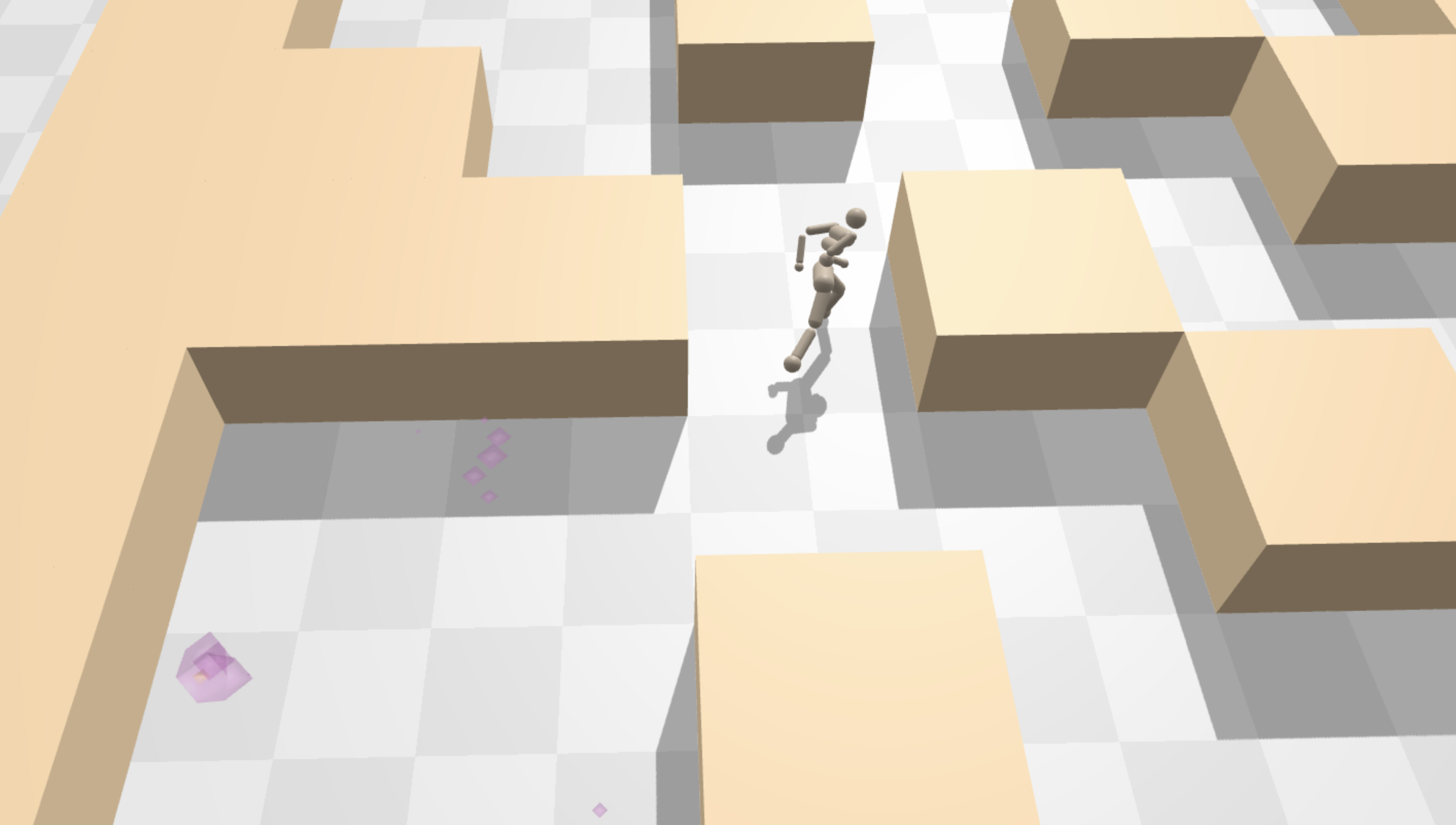}{4.3cm}{2.5cm} &
        \teaserimgtext{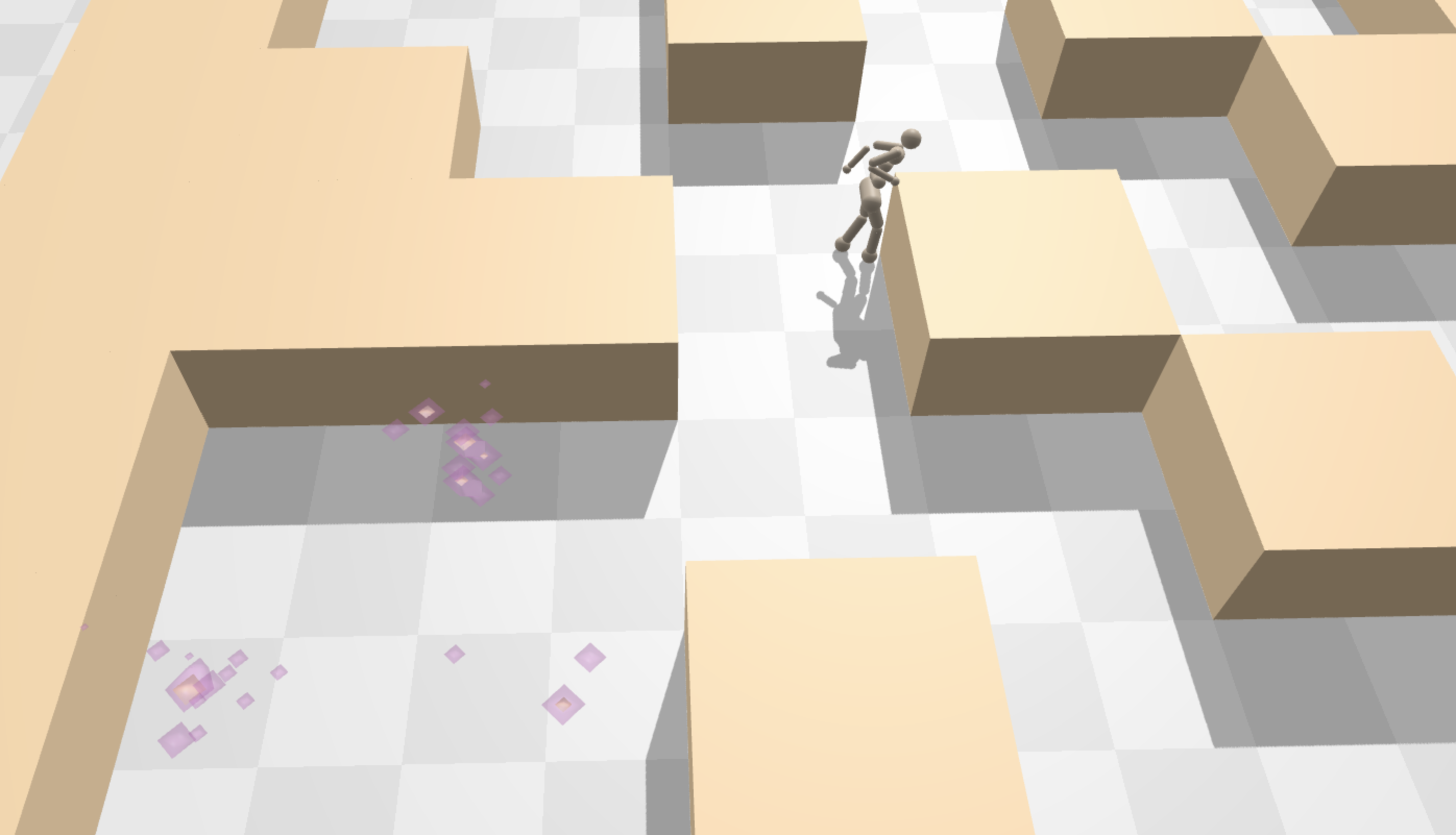}{4.3cm}{2.5cm}
    \end{tabular}%
    }
    \caption{\textbf{Goal distributions reconstructed from the learned embedding} (Alg.~\ref{alg:eg_rigde}).
    Top: 64 layers; bottom: 4 layers. Different state-action pairs on \texttt{humanoid-big-maze}. Complements Fig.~\ref{fig:what_does_kerl_learn_ant}.}
    \label{fig:what_does_kerl_learn_huma_zoom}
\end{figure}

Figs.~\ref{fig:what_does_kerl_learn_appendix}, \ref{fig:what_does_kerl_learn_ant_u_maze_huma} and~\ref{fig:what_does_kerl_learn_huma_zoom} complement Figs.~\ref{fig:teaser} and~\ref{fig:what_does_kerl_learn_ant} with additional environments and state-action pairs; in each figure, the top row uses 64 layers and the bottom row 4 layers.
Fig.~\ref{fig:what_does_kerl_learn_appendix} shows \texttt{ant-big-maze} and \texttt{ant-hardest-maze}, Fig.~\ref{fig:what_does_kerl_learn_ant_u_maze_huma} shows \texttt{ant-u4-maze} and \texttt{humanoid-big-maze}, and Fig.~\ref{fig:what_does_kerl_learn_huma_zoom} shows other state-action pairs on \texttt{humanoid-big-maze}.
The observations of Sec.~\ref{sec:what_does_kerl_learn} carry over: reconstructions from the 64-layer network extend far ahead along the corridors, whereas those from the 4-layer network stay close to the agent and, on the ant mazes, spread across walls.

\subsection{Additional views on \kerl's behaviors}
\label{app:sec:behaviors}
\begin{figure}[h]
    \centering
    {
    \includegraphics[height=6cm]{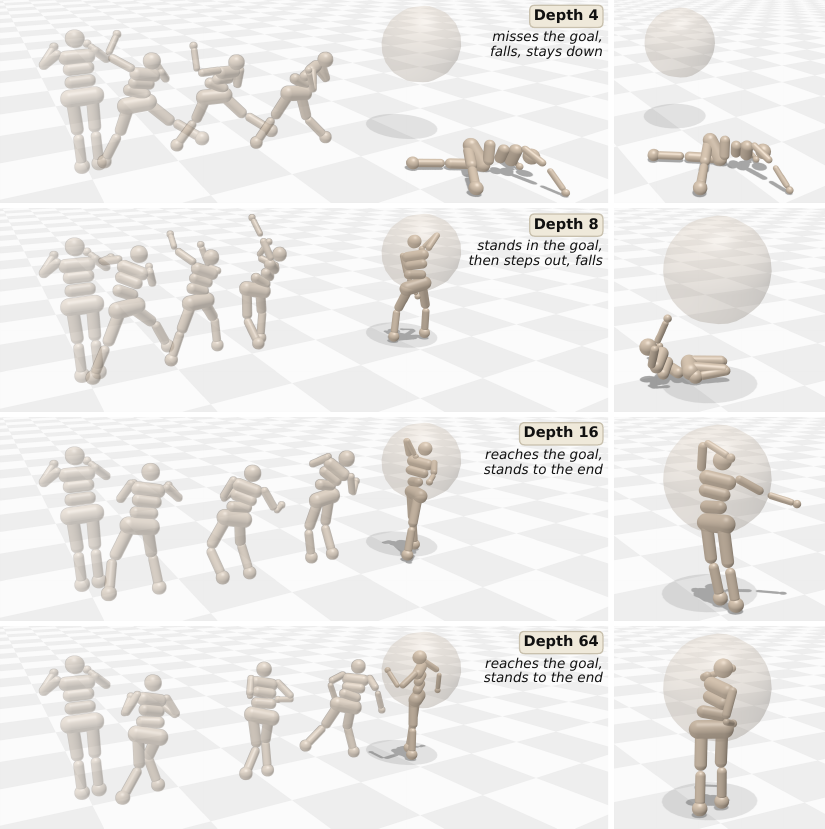}
    \hspace{1em}
    \includegraphics[height=6cm]{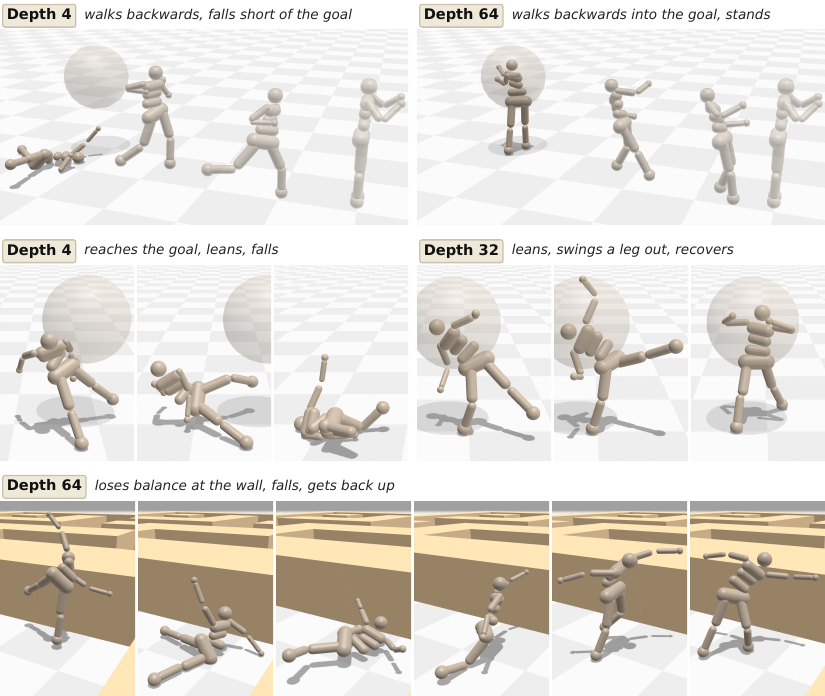}
    }
    \caption{\textbf{Evolution of \kerl's stabilization behaviors on the humanoid}.}
    \label{fig:app:behavior:huma}
\end{figure}

\begin{figure}[h]
    \centering
    {
    \includegraphics{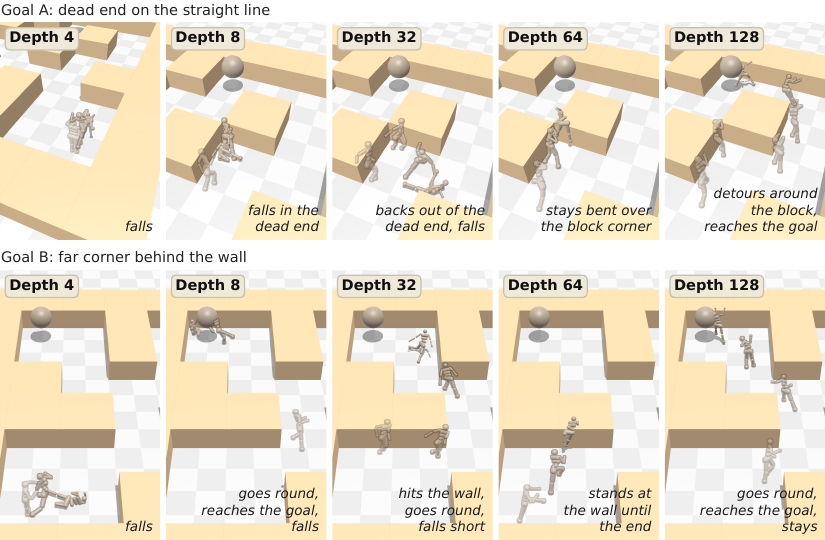}
    }
    \caption{\textbf{Evolution of \kerl's detour ability on \texttt{humanoid-big-maze}}.}
    \label{fig:app:behavior:huma-big}
\end{figure}

\begin{figure}[h]
    \centering
    {
    \includegraphics[height=5.5cm]{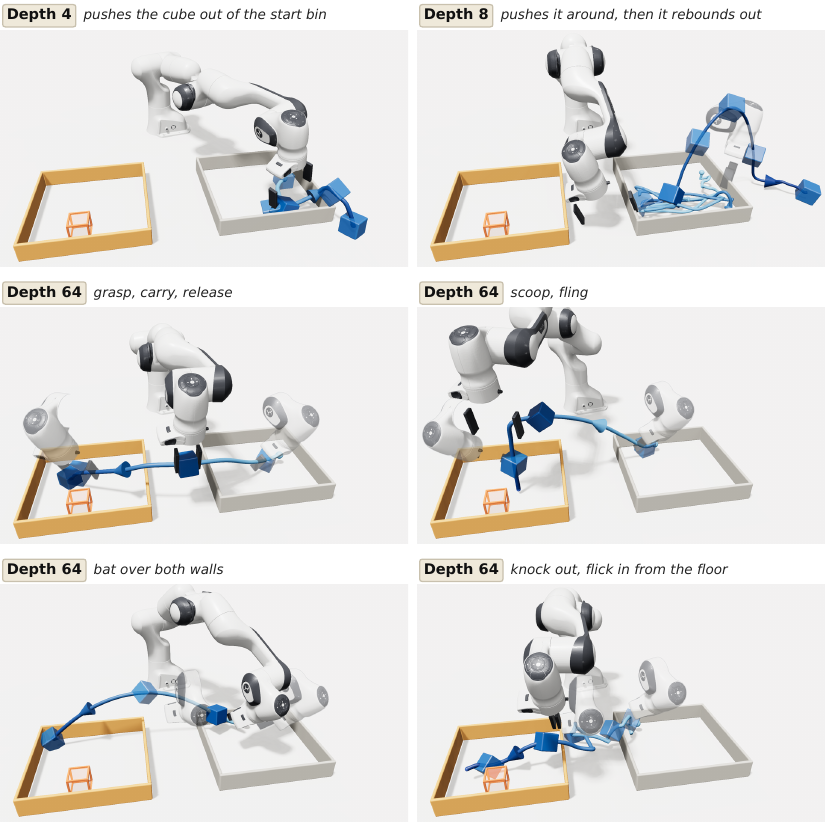}
    \hspace{1em}
    \includegraphics[height=5.5cm]{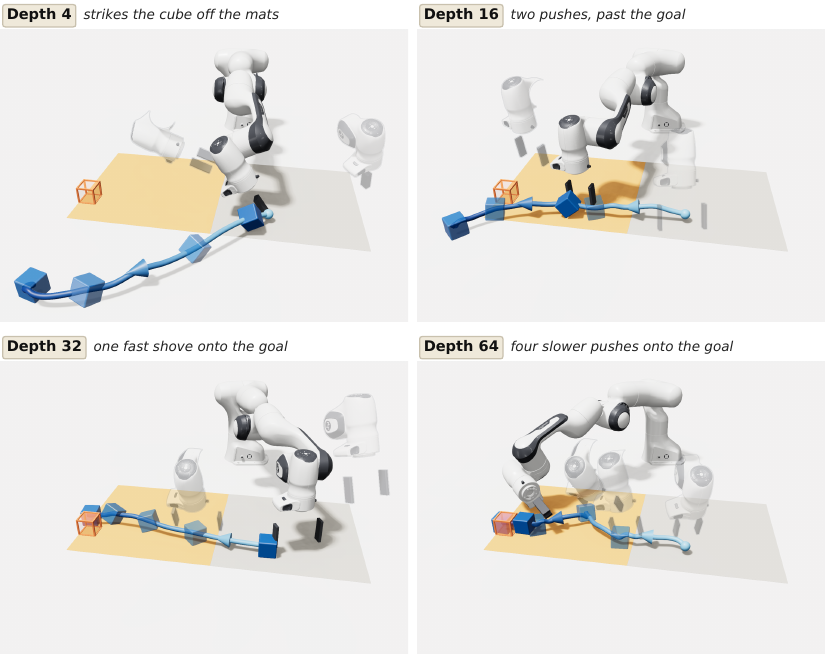}
    }%
    \caption{
    \textbf{Evolution of \kerl's behaviors on the manipulation environments}. {\small  \textbf{Left}: \texttt{arm-binpick-hard}, \textbf{right}: \texttt{arm-push-hard}, using a modified viewer to better see the trajectories. Complements Fig.~\ref{fig:emergent_behaviours}, showing how shallow policies struggle, and the different behaviors observed at depth-64.}}
    \label{fig:app:behavior:arm}
\end{figure}

To complement Sec.~\ref{sec:emergent} and Fig.~\ref{fig:emergent_behaviours}, we analyzed rollouts of \kerl policies under different depths. Fig.~\ref{fig:app:behavior:huma} shows how depth enables smoother stabilization at the goal and fall recovery of the humanoid. Fig.~\ref{fig:app:behavior:huma-big} focuses on the long-horizon rollouts in \texttt{humanoid-big-maze}: shallow policies are greedy and stay stuck behind walls or corners, while the depth-128 agent safely navigates around walls and rotates on itself to be faster.
Finally, for the manipulation environments, we modified the Brax visualizer to better see the trajectories. 
Fig.~\ref{fig:app:behavior:arm}: the left images show the different strategies deep \kerl policies found to solve the \texttt{arm-binpick-hard} task, and how depth-4 and 8 struggle.
For \texttt{arm-push-hard} (Fig.~\ref{fig:app:behavior:arm}, right): as depth increases, the policy becomes able to decelerate and directly finish at the goal location.

\subsection{Additional ablation studies}
\label{app:subsec:ablations}
\begin{figure}[h]
    \centering
    \includegraphics[width=0.99\textwidth]{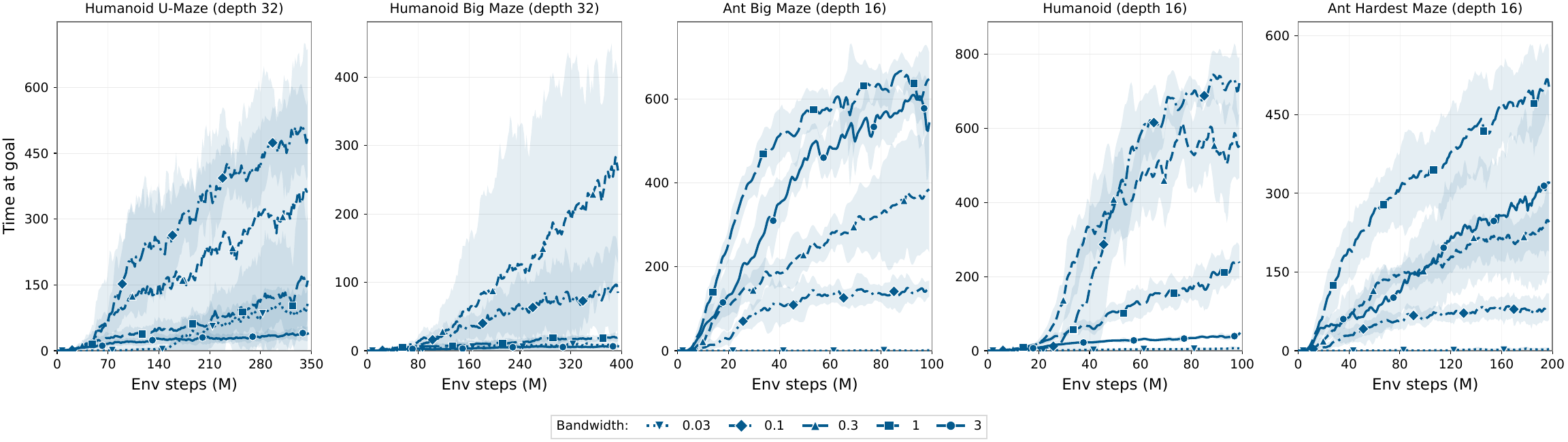}%
    \vspace{-0.5em}%
    \caption{\textbf{\kerl with a single kernel bandwidth $\sigma \in \{0.03, 0.1, 0.3, 1, 3\}$}.
    The best single bandwidth depends on the task: $0.1$ on \texttt{humanoid-u-maze} and \texttt{humanoid}, $0.3$ on \texttt{humanoid-big-maze}, and $1$ on \texttt{ant-big-maze} and \texttt{ant-hardest-maze}.
    The multi-bandwidth kernel outperforms the best single bandwidth on every task (Figs.~\ref{fig:bandwith_humanoid_main_text} and~\ref{fig:bandwidth_default_5_best}), which removes the need to tune $\sigma$ per task.}
    \label{fig:bandwidth_single}
\end{figure}

\begin{figure}[h]
    \centering
    \includegraphics[width=0.6\textwidth]{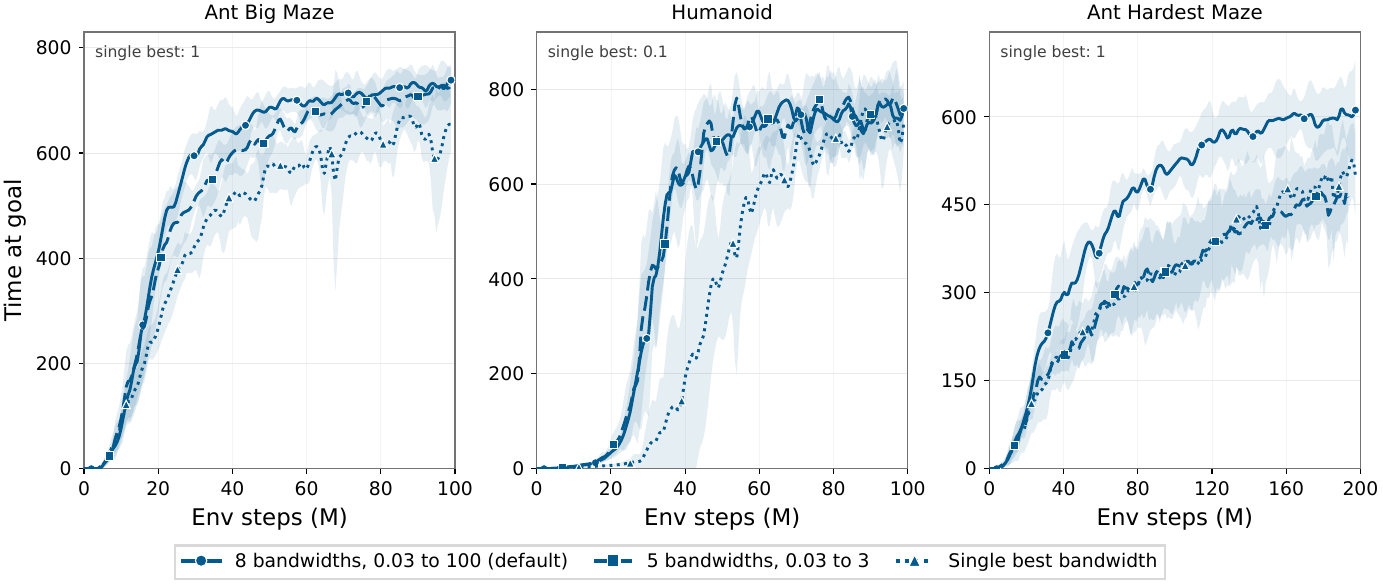}%
    \vspace{-0.5em}%
    \caption{\textbf{Bandwidth ablation (depth 16).}
    \kerl with the default 8 bandwidths, the 5 finer bandwidths $\{0.03, 0.1, 0.3, 1, 3\}$, and the best single bandwidth, selected per task and shown in each panel.
    The default multi-bandwidth kernel learns faster and reaches a higher time at goal than any single bandwidth. Complements Fig.~\ref{fig:bandwith_humanoid_main_text}.}
    \label{fig:bandwidth_default_5_best}
\end{figure}

\paragraph{Kernel bandwidths.} Table~\ref{tab:bandwidth} reports the final performance of the bandwidth ablation of Sec.~\ref{sec:ablations} on all five tasks, at depth 32 on the humanoid mazes and depth 16 elsewhere.
Dropping the coarse scales $\sigma\ge10$ matters only on \texttt{ant-hardest-maze}, the task with the longest detours, and slightly improves \texttt{humanoid-u-maze}.
No single bandwidth matches the default on any task, the best single bandwidth changes from task to task, and $\sigma=0.03$ fails everywhere (Figs.~\ref{fig:bandwidth_single} and~\ref{fig:bandwidth_default_5_best}).

\begin{table}[h]
    \centering
    \small
    \setlength{\tabcolsep}{4pt}
    \begin{tabular}{lccccc}
        \toprule
        Bandwidths
        & \shortstack{Humanoid\\U-Maze}
        & \shortstack{Humanoid\\Big Maze}
        & \shortstack{Ant\\Big Maze}
        & Humanoid
        & \shortstack{Ant\\Hardest Maze} \\
        \midrule
        8, $\{0.03,\dots,100\}$ (default) & 569 & \textbf{368} & \textbf{731} & \textbf{750} & \textbf{611} \\
        5, $\{0.03,\dots,3\}$             & \textbf{611} & 341 & 728 & 743 & 476 \\
        \midrule
        single $\sigma=0.03$ & 105 & 12 & 1 & 6 & 3 \\
        single $\sigma=0.1$  & \underline{496} & 98 & 142 & \underline{713} & 88 \\
        single $\sigma=0.3$  & 352 & \underline{271} & 374 & 571 & 249 \\
        single $\sigma=1$    & 146 & 20 & \underline{658} & 246 & \underline{517} \\
        single $\sigma=3$    & 32 & 6 & 560 & 44 & 310 \\
        \bottomrule
    \end{tabular}
    \caption{\textbf{Bandwidth ablation, time at goal}. Depth 32 on the humanoid mazes, depth 16 elsewhere. Bold: best variant per task; underlined: best single bandwidth.}
    \label{tab:bandwidth}
\end{table}

\begin{figure}[h]
    \centering
    \setlength{\tabcolsep}{2pt}
    \resizebox{1\textwidth}{!}{%
    \begin{tabular}{@{}cccc@{}}
        \ablplot[\ablwfirst]{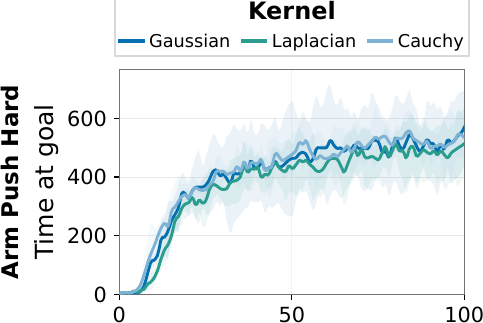} &
        \ablplot{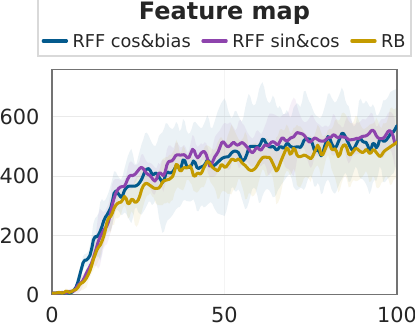} &
        \ablplot{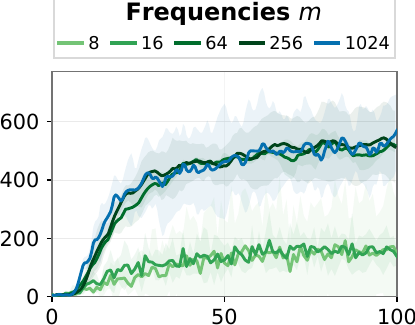} &
        \ablplot{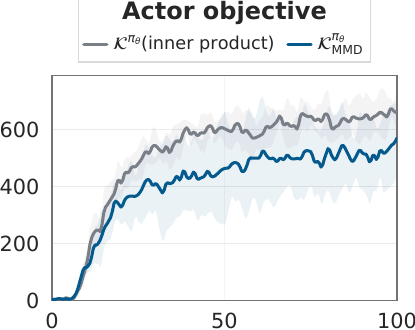} \\
        \ablplot[\ablwfirst]{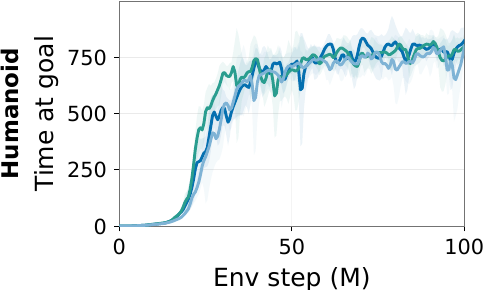} &
        \ablplot{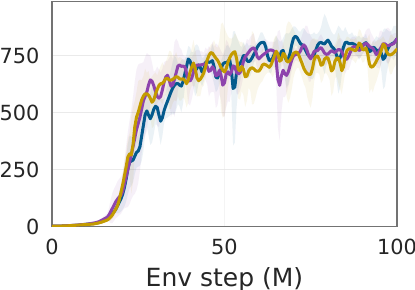} &
        \ablplot{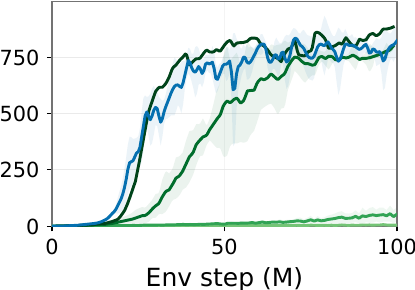} &
        \ablplot{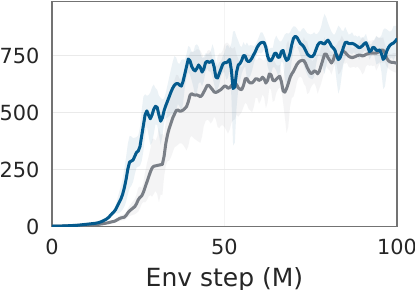} \\
        \ablplot[\ablwfirst]{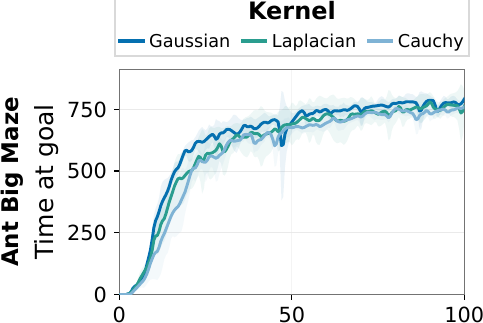} &
        \ablplot{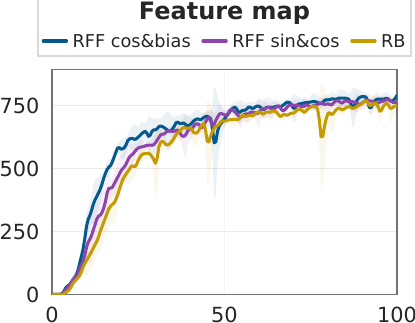} &
        \ablplot{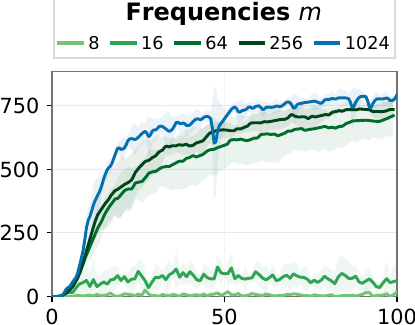} &
        \ablplot{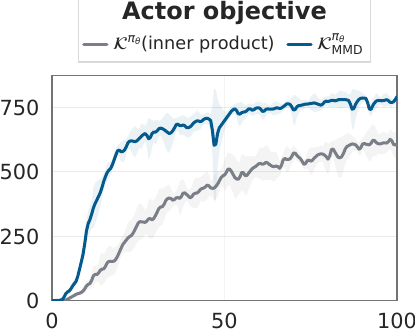}
    \end{tabular}%
    }%
    \caption{\textbf{Ablations.} Rows are environments (\texttt{arm-push-hard}, \texttt{humanoid}, \texttt{ant-big-maze}); columns are design choices (kernel family, feature map, number of frequencies $m$, actor metric). Mean over 5 seeds, shaded region one standard deviation.}
    \label{app:fig:ablations}
    \label{fig:ablations}
\end{figure}

\paragraph{Kernel family, feature map, number of frequencies and actor metric.} Fig.~\ref{app:fig:ablations} ablates these four design choices on \texttt{arm-push-hard}, \texttt{humanoid} and \texttt{ant-big-maze}: the kernel family and the feature map have little influence, and on \texttt{ant-big-maze} learning collapses for $m\in\{8,16\}$.
Fig.~\ref{fig:depth_vs_number_frequencies_all} crosses the number of random frequencies $m$ with network depth.

\begin{figure}[h]
  \centering
  \includegraphics[width=\linewidth]{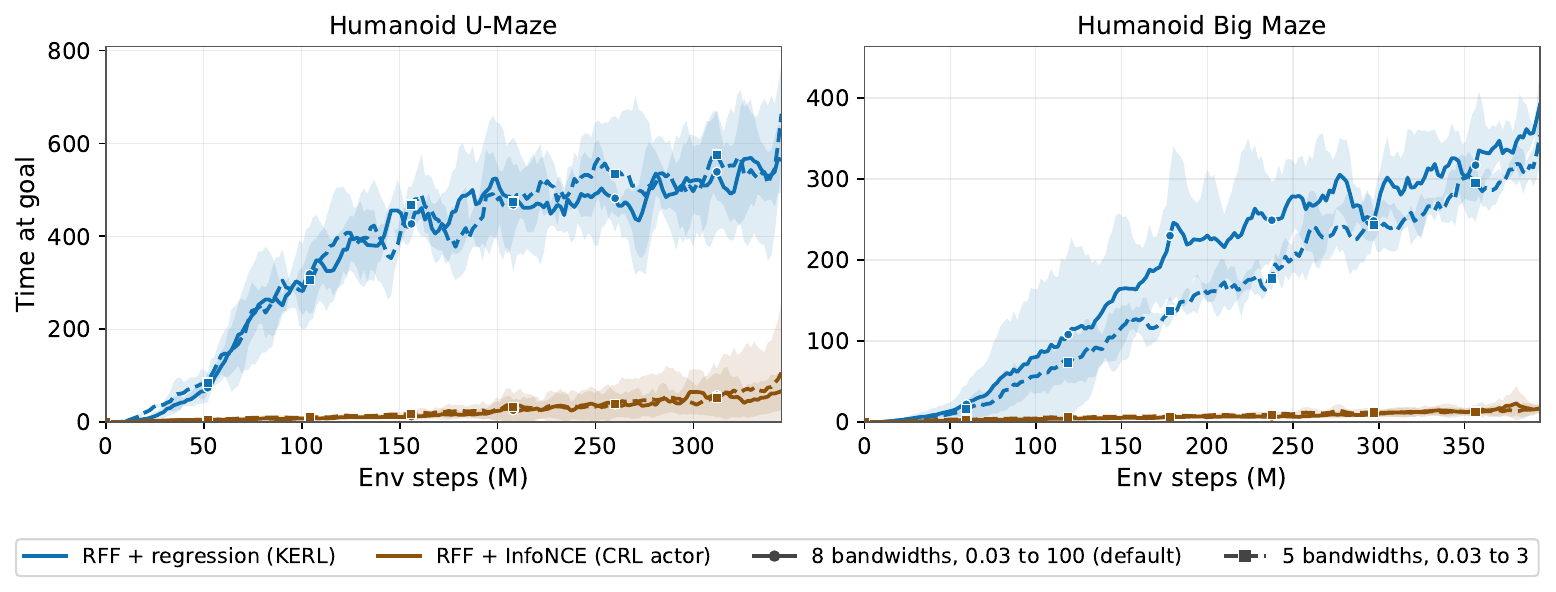}
  \caption{\textbf{Fixed RFF goal features alone do not explain KERL's gains on the humanoid mazes.} KERL (RFF + regression) vs.\ CRL with KERL's fixed RFF goal features (RFF + InfoNCE, CRL's actor score), depth 32. Line style: bandwidth set.}
  \label{fig:crl_rff_humanoid_mazes}
\end{figure}

\begin{figure}[h]
    \centering
    \includegraphics[width=\textwidth]{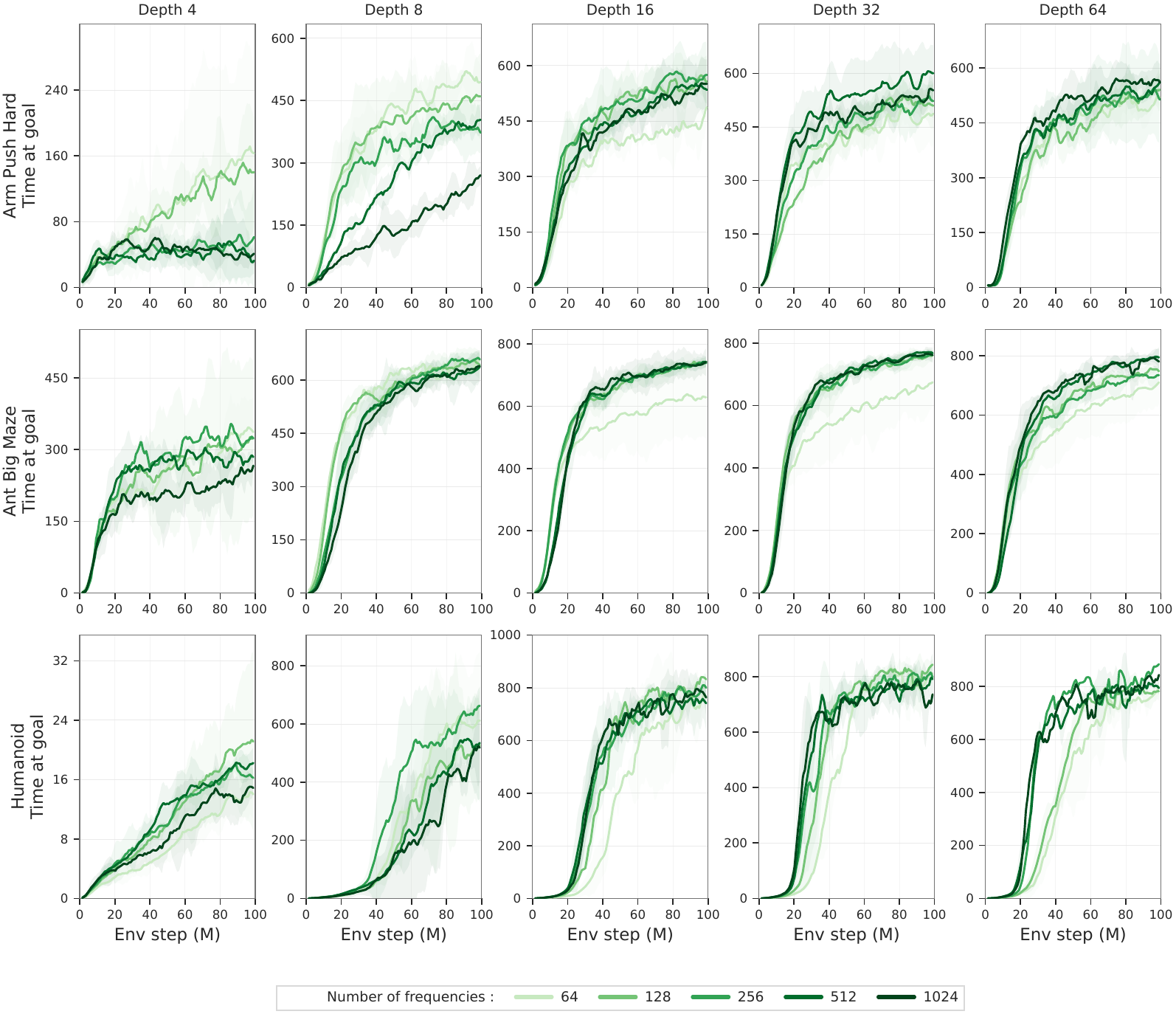}
    \caption{\textbf{Network depth vs.\ number of random frequencies $m$.} Rows are environments, columns depths. Shallow networks (4--8 layers) do as well or better with few frequencies, whereas from 16 layers on, larger $m$ matches or improves performance and speeds up learning, e.g.\ on \texttt{humanoid}. A richer goal representation only pays off once the kernel mean network is deep enough to fit it.}
    \label{fig:depth_vs_number_frequencies_all}
\end{figure}

\paragraph{CRL with fixed RFF goal features on the humanoid mazes.}
Fig.~\ref{fig:crl_rff_humanoid_mazes} and  replace CRL's learned goal encoder with KERL's fixed RFF goal features, keeping CRL's InfoNCE loss and actor score $-\|\mu_\omega(s,a)-z(g)\|_2$ (depth 32).  Removing the coarse scales $\sigma\geq 10$ changes neither method significantly. 

\begin{figure}[t]
  \centering
  \includegraphics[width=0.62\linewidth]{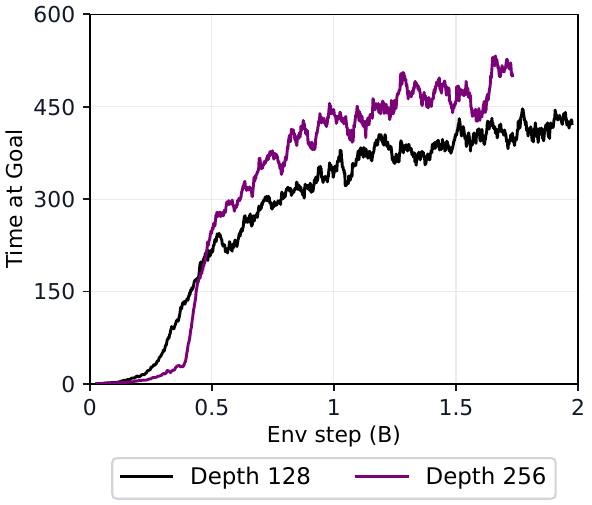}
  \caption{\textbf{Scaling depth and data on Humanoid Hardest Maze.} Kerl trained well beyond the
  800M environment steps of the main results, with 128 layers  and 256 layers. The 256-layer agent learns faster and keeps improving. 
  Curves show the mean of the last 30 evaluations.}
  \label{fig:hardest_maze_long_run}
\end{figure}

\begin{figure}[h]
    \centering
    \includegraphics[width=0.8\linewidth]{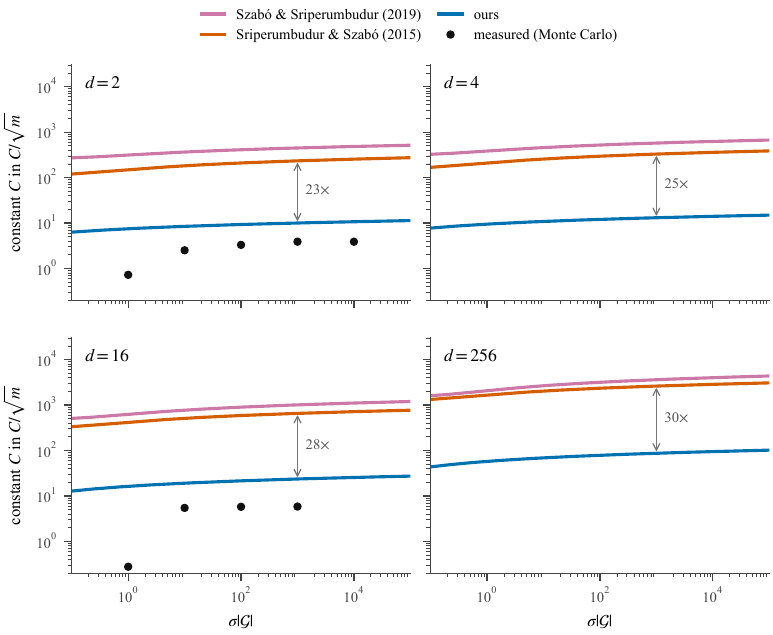}
    \caption{\textbf{Constants of uniform RFF bounds.} All bounds shown hold with probability at least $1-e^{-\tau}$ and read $\sup_{x,y\in\mathcal G}|\hat k(x,y)-k(x,y)|\le C/\sqrt m$, so they can be compared through the constant $C$ alone, for every number of features $m$. Each panel plots $C$ against $\sigma|\mathcal G|$ at $\tau=\log 20$ (95\% confidence), for input dimensions $d\in\{2,4,16,256\}$. We compare our bound (Theorem~\ref{lem:rff_bounds}) with \citet[Thm.~1]{sriperumbudur2015optimal}, taken at the split of $\sigma|\mathcal G|$ into $\sigma$ and $|\mathcal G|$ most favourable to it, and with the leading $m^{-1/2}$ term of \citet{szabo2019kernel}, its higher-order terms dropped. Both comparisons are therefore favourable to the prior bounds. Dots show the measured 95\% quantile of $\sqrt m\,\sup_{t}|e(t)|$ for the Gaussian kernel (Monte Carlo, median over $m\in\{64,\dots,16384\}$). At $\sigma|\mathcal G|=10^3$, our constant is $23$--$30\times$ smaller than the best prior one, and it is the smallest of the three over the whole range shown.}
    \label{fig:constants}
\end{figure}

\end{document}